\pdfoutput=1
\documentclass[11pt]{article}
\usepackage[letterpaper,left=1in,bottom=1in,top=1in,right=1in]{geometry}

\usepackage[utf8]{inputenc}
\usepackage[T1]{fontenc}
\usepackage[english]{babel}

\usepackage{microtype}
\usepackage{csquotes}

\usepackage{setspace}
\usepackage[en-GB]{datetime2}
\DTMlangsetup[en-GB]{showdayofmonth=false}

\usepackage{titlesec}
\usepackage{titletoc}
\usepackage{enumitem}

\usepackage{graphicx}
\usepackage{tikz}
\usepackage{caption}
\usepackage{subcaption}
\usepackage{float}

\usepackage{xcolor}
\definecolor{linkblue}{RGB}{0,0,139}

\usepackage{amsmath}
\allowdisplaybreaks[4]
\usepackage{amssymb}
\usepackage{mathtools}
\usepackage{amsthm}
\let\RTDPackageWarning\PackageWarning\def\PackageWarning#1#2{}
\usepackage{aliascnt}
\let\PackageWarning\RTDPackageWarning
\usepackage{etoolbox}
\usepackage{amsfonts}
\usepackage{mathrsfs}
\usepackage{dsfont}
\usepackage{bm}
\usepackage{relsize}
\usepackage{nicefrac}
\usepackage{centernot}
\usepackage{accents}

\newcommand{\newsiblingtheorem}[2]{%
  \newaliascnt{#1}{theorem}\newtheorem{#1}[#1]{#2}\aliascntresetthe{#1}}

\theoremstyle{plain}
\newtheorem{theorem}{Theorem}
\newsiblingtheorem{lemma}{Lemma}
\newsiblingtheorem{proposition}{Proposition}
\newsiblingtheorem{corollary}{Corollary}
\newsiblingtheorem{claim}{Claim}
\newsiblingtheorem{fact}{Fact}
\newsiblingtheorem{observation}{Observation}
\newsiblingtheorem{openquestion}{Open Question}

\theoremstyle{definition}
\newsiblingtheorem{definition}{Definition}
\newsiblingtheorem{assumption}{Assumption}

\theoremstyle{remark}
\newsiblingtheorem{remark}{Remark}

\newcommand{\cH}{\mathcal{H}}
\newcommand{\cX}{\mathcal{X}}
\newcommand{\cG}{\mathcal{G}}
\newcommand{\cK}{\mathcal{K}}

\newcommand{\F}{\mathbb{F}}
\newcommand{\VC}{\operatorname{VC}}
\newcommand{\TD}{\operatorname{TD}}
\newcommand{\RTD}{\operatorname{RTD}}
\newcommand{\NCTD}{\operatorname{NCTD}}
\newcommand{\NCTDp}{\operatorname{NCTD}^{+}}
\newcommand{\NCTDavg}{\operatorname{NCTD}_{\mathrm{avg}}}
\newcommand{\fTD}{\operatorname{fTD}}
\newcommand{\fRTD}{\operatorname{fRTD}}
\newcommand{\fNCTD}{\operatorname{fNCTD}}
\newcommand{\fNCTDavg}{\operatorname{fNCTD}_{\mathrm{avg}}}
\newcommand{\Ldim}{\operatorname{Ldim}}
\newcommand{\DIS}{\operatorname{DIS}}

\usepackage[numbers]{natbib}
\usepackage{hyperref}
\hypersetup{
    colorlinks=true,
    linkcolor=linkblue,
    citecolor=linkblue,
    urlcolor=linkblue,
    linktocpage=true,
    breaklinks=true,
    pdftitle={Refuting the RTD, NCTD, and Stable Sample Compression Conjectures}
}
\usepackage{xurl}
\usepackage[capitalize,noabbrev]{cleveref}
\crefname{claim}{Claim}{Claims}
\crefname{fact}{Fact}{Facts}
\crefname{observation}{Observation}{Observations}
\crefname{openquestion}{Open Question}{Open Questions}
\crefname{assumption}{Assumption}{Assumptions}
\crefname{remark}{Remark}{Remarks}

\newenvironment{keywords}{\vspace{-\baselineskip} \leftskip 30pt \rightskip 30pt \noindent \ignorespaces \small {\bfseries Keywords:}}{\par}

\title{Refuting the RTD, NCTD, and Stable Sample Compression Conjectures}

\author{
    Steve Hanneke\thanks{Department of Computer Science, Purdue University, USA. Email: \texttt{steve.hanneke@gmail.com}} \and
    Amirreza Shaeiri\thanks{Department of Computer Science, Purdue University, USA. Email: \texttt{amirreza.shaeiri@gmail.com}}
}

\date{\today}

\begin{document}

\maketitle

\thispagestyle{empty}

\begin{abstract}
For every sufficiently large integer $d$, we construct a finite binary concept class $\mathcal{H}$ of VC dimension $d$ whose recursive teaching dimension and non-clashing teaching dimension are both $\Omega(d^2)$; in fact, every concept in $\mathcal{H}$ has teaching dimension $\Omega(d^2)$. Moreover, every stable sample compression scheme for $\mathcal{H}$, even an improper one, must retain $\Omega(d^2)$ examples, whereas $\mathcal{H}$ admits a proper labeled sample compression scheme of total size $O(d)$ and an improper unlabeled sample compression scheme of size $O(d)$.

These results refute the conjectures of Simon and Zilles (2015), revisited by Compton et al.\ (2025), and of Kirkpatrick et al.\ (2019) and Simon (2023) that recursive teaching dimension and non-clashing teaching dimension, respectively, are bounded linearly by the VC dimension. In particular, they show that the quadratic upper bounds of Hu et al.\ (2017) and Kirkpatrick et al.\ (2019) are optimal up to universal constant factors. Our results also refute the stable variant of the sample compression conjecture and establish a quadratic separation between stable and unrestricted sample compression. Whether every binary concept class of VC dimension $d$ admits a stable sample compression scheme of size $O(d^2)$ remains open.\\
\end{abstract}

\begin{keywords}
Teaching Dimension, Recursive Teaching Dimension, Non-Clashing Teaching, Sample Compression Schemes, Stable Sample Compression Schemes, VC Dimension
\end{keywords}

\clearpage

\setcounter{page}{1}
\setcounter{tocdepth}{2}\tableofcontents

\clearpage

\section{Introduction}\label{sec:intro}

In most models of learning, the examples are drawn at random or chosen by an adversary. Suppose now that a teacher who knows the target concept is free to choose the examples. How many labeled examples suffice to single out the target in a given class? The answer, in the worst case over the target, is the \emph{teaching dimension} of the class \cite{GK95}.

To see how much a single concept can matter, consider the class of all singletons on a domain of $n\ge2$ points, together with the empty concept. Every singleton can be taught with its positive example, but the empty concept needs all $n$ negative examples. Indeed, if the teacher omits a point $x$, the singleton $\{x\}$ is still consistent with the examples. Thus, a class of VC dimension one has teaching dimension $n$, although only one of its concepts is hard to teach.

\paragraph{Recursive teaching.}
Zilles, Lange, Holte, and Zinkevich \cite{ZLHZ11} avoid this obstacle by teaching the concepts in rounds. In each round, we teach and remove all the concepts that are easiest to distinguish from the other concepts still present. The \emph{recursive teaching dimension} (RTD) is the size of the largest teaching set used along the way. In the example above, once the singletons are removed, the empty concept is taught with no examples at all, so the RTD is one, the same as the VC dimension.

In fact, the RTD is close to the VC dimension in many classes. Doliwa, Fan, Simon, and Zilles \cite{DFSZ14} showed that every class of VC dimension one has RTD one, and that the RTD of an intersection-closed class is at most its VC dimension. The RTD can exceed the VC dimension, but before this work it was not known to do so by more than a small constant factor. Kuhlmann \cite{Kuh99} found classes whose RTD is $3/2$ times their VC dimension, and Chen, Cheng, and Tang \cite{CCT16} raised this ratio to $5/3$.

Accordingly, Simon and Zilles \cite{SZ15} asked whether the RTD of every finite class is bounded by a constant times its VC dimension. As they note, following Doliwa et al.\ \cite{DFSZ14}, this is equivalent to asking whether every finite class of VC dimension $d$ contains a concept that can be taught with $O(d)$ examples, since a subclass never has larger VC dimension than the class. Moran et al.\ \cite{MSWY15} showed that a finite class $\cH$ of VC dimension $d$ has RTD $O(d\,2^d\log\log(4|\cH|))$. Chen et al.\ \cite{CCT16} gave the first general upper bound in terms of $d$ alone, namely $d\,2^{d+1}$. Hu, Wu, Li, and Wang \cite{HWLW17} improved this bound to $O(d^2)$. The lower bounds, however, remained linear in $d$. Furthermore, Compton, Pabbaraju, and Zhivotovskiy \cite{CPZ25} recently revisited the question and studied the limits of the greedy procedure behind these upper bounds (\cref{sec:related}).

\paragraph{Non-clashing teaching.}
Recursive teaching is cooperative in that the teacher and the learner both use the hierarchy of concepts determined by the class itself. A cooperative model should still exclude collusion, in which the teacher encodes the target in its choice of examples. Goldman and Mathias \cite{GM96} proposed a criterion for this purpose, namely that a learner who identifies the target from the teacher's examples must still identify it after further examples consistent with the target are added. Among batch teaching models satisfying this criterion, \emph{non-clashing teaching}, introduced by Kirkpatrick, Simon, and Zilles \cite{KSZ19}, requires the fewest examples in the worst case. Its only requirement is that, of any two distinct concepts, the examples given for at least one of them rule out the other.

The teaching sets used in recursive teaching meet this requirement, so the \emph{non-clashing teaching dimension} (NCTD) is at most the RTD, and hence $O(d^2)$ for every finite class of VC dimension $d$ \cite{KSZ19,HWLW17}. It can be much smaller. For example, Simon \cite{Sim23} found classes with NCTD one whose RTD grows logarithmically with the number of concepts.

The NCTD is at most the VC dimension for \emph{VC-maximum} classes, which have the largest possible number of concepts for their VC dimension and domain size \cite{FKSSZ23,CCMW22}. In fact, no class was known to have NCTD larger than its VC dimension \cite{KSZ19,FKSSZ23,Sim23}. Kirkpatrick et al.\ \cite{KSZ19} and Fallat et al.\ \cite{FKSSZ23} asked whether the NCTD is always at most the VC dimension. Simon \cite[Open Problem~3]{Sim23} restated the question of Simon and Zilles for the RTD, and noted that the same question for the NCTD is open as well. We refer to the assertions that the RTD and the NCTD of every finite class are bounded by a constant times its VC dimension as the \emph{RTD conjecture} and the \emph{NCTD conjecture}, respectively.

\paragraph{Sample compression.}
We now turn to sample compression schemes. A teacher may choose examples from the whole domain. In sample compression, introduced by Littlestone and Warmuth \cite{LW86}, the choice is restricted to a given labeled sample. A scheme retains a few examples, possibly together with a few bits of side information. From these alone, a fixed reconstruction function must produce a hypothesis that agrees with the whole sample. Littlestone and Warmuth showed that compression implies learnability, and asked whether, conversely, every class of finite VC dimension has a scheme whose total size depends only on its VC dimension. Moran and Yehudayoff \cite{MY16} answered this question positively, with schemes of total size exponential in the VC dimension $d$, and a recent preprint of Cai et al.\ \cite{CGJ+26} gives schemes with $O(d^2\log^2d)$ examples and $O(d\log^2d)$ bits. The \emph{sample compression conjecture} \cite{FW95,War03} asserts that every class of VC dimension $d$ has a scheme that retains $O(d)$ examples and uses no side information, and it is still open.

\paragraph{Stable compression.}
Unlike the examples of a teaching set, the retained examples need not rule out the other concepts of the class, since the reconstruction function knows how they were chosen and may read information from the choice itself. Stability limits this freedom. Once the retained examples have been chosen, any of the others may be deleted without changing the reconstructed function. The generalization bounds for compression schemes contain a logarithmic factor that cannot be removed in general \cite{FW95}, but stable schemes avoid it \cite{BHMZ20,HK21}. Bousquet et al.\ \cite{BHMZ20} used this to prove that support vector machines learn halfspaces with optimal PAC sample complexity, and Hanneke and Kontorovich \cite{HK21} used it to prove an optimal margin bound for Perceptron. VC-maximum classes have stable schemes of size equal to their VC dimension \cite{BHMZ20,CCMW22}. By the \emph{stable sample compression conjecture} we mean the assertion that every class of VC dimension $d$ admits a stable scheme of size $O(d)$, possibly with improper reconstruction.

\paragraph{The central question.}
To relate stable compression to teaching, apply a stable scheme to the full sample of each concept, that is, to its labeling of the whole domain. Assigning to each concept its retained set gives a non-clashing map (\cref{lem:stable-nonclashing}). Indeed, if two distinct concepts were consistent with the union of their retained sets, stability would force the scheme to reconstruct each of them from that same union. Thus the NCTD is a lower bound on both the RTD and the size of every stable scheme. A negative answer to the following question would therefore refute all three conjectures.
\begin{center}
\emph{Is the NCTD of every finite class bounded by a constant times its VC dimension?}
\end{center}

The answer is negative. For every sufficiently large $d$, we construct a finite class of VC dimension $d$ whose NCTD is of order $d^2$ and in which every concept has teaching dimension of the same order. Consequently, every stable compression scheme for this class retains $\Omega(d^2)$ examples on some sample, although the class has a proper compression scheme that retains $O(d)$ examples and uses $O(d)$ bits.

\subsection{Main Results}\label{sec:results}

We now give the definitions used in our results. Throughout, $\cX$ is a finite domain, and a \emph{concept class} is a nonempty set $\cH\subseteq\{0,1\}^{\cX}$, whose members are called \emph{concepts}. An \emph{example} is a pair $(x,y)\in\cX\times\{0,1\}$, which is \emph{positive} if $y=1$ and \emph{negative} if $y=0$. The \emph{full sample} of a function $h\colon\cX\to\{0,1\}$ is $S_h=\{(x,h(x)):x\in\cX\}$, and $h$ is \emph{consistent} with a set $S$ of examples if $S\subseteq S_h$. A \emph{sample} is a set $S\subseteq S_h$ for some $h\in\cH$. We use sets because repetitions impose no additional consistency constraints. A set of points is \emph{shattered} by $\cH$ if every labeling of these points agrees with some member of $\cH$, and the \emph{VC dimension} $\VC(\cH)$ is the largest size of a shattered set \cite{VC71}. Constants in asymptotic notation are universal unless stated otherwise.

A \emph{teaching set} for $h\in\cH$ is a subset of $S_h$ with which no other member of $\cH$ is consistent, and $\TD(h,\cH)$ denotes the smallest size of a teaching set for $h$. We define the recursive teaching dimension of $\cH$ by
\begin{equation}\label{eq:intro-rtd}
\RTD(\cH)=\max_{\varnothing\ne\cG\subseteq\cH}\ \min_{h\in\cG}\TD(h,\cG).
\end{equation}
In words, every nonempty subclass has a member that can be taught within the subclass with at most $\RTD(\cH)$ examples, and $\RTD(\cH)$ is the smallest number with this property. This agrees with the original definition \cite{ZLHZ11}, which repeatedly removes from the remaining class all of its concepts of minimum teaching dimension, and takes the largest of these minima. Indeed, every class that remains during this procedure is a nonempty subclass of $\cH$, so each of these minima is at most the right-hand side of \eqref{eq:intro-rtd}. Conversely, fix a nonempty subclass $\cG$ and consider the first step at which a member $h$ of $\cG$ is removed. Since the remaining class still contains $\cG$, a teaching set for $h$ in that class is also one in $\cG$. Hence $\min_{g\in\cG}\TD(g,\cG)$ is at most the minimum at that step.

A \emph{non-clashing map} on $\cH$ assigns to every $h\in\cH$ a set $T_h\subseteq S_h$ such that, for all distinct $h,g\in\cH$, at least one of $T_h$ and $T_g$ contains an example on which $h$ and $g$ disagree; equivalently, $h$ and $g$ are not both consistent with $T_h\cup T_g$. The non-clashing teaching dimension $\NCTD(\cH)$ is the smallest value of $\max_{h\in\cH}|T_h|$ over all non-clashing maps on $\cH$ \cite{KSZ19}. Requiring every $T_h$ to consist of positive examples defines the \emph{positive non-clashing teaching dimension} $\NCTDp(\cH)$ \cite{KSZ19}. Minimizing the average $\frac1{|\cH|}\sum_{h\in\cH}|T_h|$ over all non-clashing maps defines the \emph{average non-clashing teaching dimension} $\NCTDavg(\cH)$ \cite{FKSSZ23}. We always have
\begin{equation}\label{eq:nctd-rtd}
\NCTDavg(\cH)\le\NCTD(\cH)\le\RTD(\cH).
\end{equation}
The first inequality holds since an average is at most a maximum. For the second, give every concept a smallest teaching set in the class from which the recursive procedure removes it; this set has at most $\RTD(\cH)$ examples. Consider two distinct concepts $h$ and $g$, with $h$ removed no later than $g$. Then $g$ is still present when $h$ is removed, so the teaching set of $h$ rules out $g$.

A \emph{sample compression scheme} for $\cH$ \cite{LW86} is a pair $(\kappa,\rho)$ of functions. The \emph{compression function} $\kappa$ maps every sample $S$ to a record $\kappa(S)$ consisting of a set of \emph{retained} examples from $S$, possibly together with \emph{side information} in the form of a message from a fixed finite alphabet. The \emph{reconstruction function} $\rho$ maps the retained examples and the side information to a function $\rho(\kappa(S))\colon\cX\to\{0,1\}$, which must be consistent with $S$. When we use set notation for $\kappa(S)$, we mean only the retained examples. In particular, $|\kappa(S)|$ is the number of examples retained from $S$. The \emph{size} of the scheme is the largest value of $|\kappa(S)|$, and its \emph{total size} is the size plus the number of \emph{auxiliary bits}, that is, the number of bits needed to write a message of the alphabet in binary. The scheme is \emph{proper} if $\rho$ always returns a member of $\cH$; an \emph{improper} scheme is not required to do so.

Two restrictions of this definition appear in our results. In a \emph{pure unlabeled} scheme, the reconstruction function receives only the unordered set $\{x:(x,y)\in\kappa(S)\}$ of retained locations, with no labels, side information, ordering, or repetitions; to stress the difference, we call the general schemes \emph{labeled}. A scheme is \emph{stable} if deleting from a sample any examples that were not retained never changes the reconstructed function. This is the reconstruction stability of Hanneke and Kontorovich \cite[Definition~8]{HK21}, adapted here to sets of examples with side information. The stronger condition of Bousquet et al.\ \cite{BHMZ20} requires the retained examples themselves, and in our setting also the message, to stay the same. The formal condition, and the randomized schemes that appear in \cref{thm:compression}, are given in \cref{app:stable}.

Our first main result gives a class whose teaching dimensions are quadratic in its VC dimension.

\begin{theorem}\label{thm:main}
There is a universal constant $c>0$ such that, for every sufficiently large integer $d$, a deterministic finite procedure constructs a concept class $\cH_d$ on a finite domain with
\[
\VC(\cH_d)=d,\qquad\RTD(\cH_d)\ge cd^2,\qquad\NCTD(\cH_d)\ge cd^2.
\]
Moreover, $\TD(h,\cH_d)\ge cd^2$ for every $h\in\cH_d$.
\end{theorem}

In the singleton example, a recursive teacher could leave the empty concept for last. In $\cH_d$, even the easiest concept to teach requires $\Omega(d^2)$ examples at the very first step. Thus the last assertion of \cref{thm:main} already gives the RTD bound by taking $\cG=\cH_d$ in \eqref{eq:intro-rtd}. Our proof also gives $\NCTDavg(\cH_d)=\Omega(d^2)$, which is stronger than the bound on $\NCTD(\cH_d)$ by \eqref{eq:nctd-rtd}.

\Cref{thm:main} refutes the RTD conjecture and answers the question of Simon and Zilles \cite{SZ15} in the negative. By its last assertion, the equivalent form $\min_{h\in\cH}\TD(h,\cH)=O(d)$ studied by Compton et al.\ \cite{CPZ25} fails for the classes $\cH_d$ themselves, and not only for some of their subclasses. \Cref{thm:main} also refutes the NCTD conjecture: the bound $\NCTD(\cH)\le\VC(\cH)$ that Kirkpatrick et al.\ \cite{KSZ19} and Fallat et al.\ \cite{FKSSZ23} asked about fails by a factor of order $d$, so the constant-factor version raised by Simon \cite[Open Problem~3]{Sim23} fails as well.

In the other direction, Hu et al.\ \cite{HWLW17} proved that $\RTD(\cH)\le39.3752\,d^2-3.6330\,d$ for every finite class $\cH$ of VC dimension $d$, and by \eqref{eq:nctd-rtd} the same bound holds for $\NCTD(\cH)$, as observed by Kirkpatrick et al.\ \cite{KSZ19}. Hence, for large $d$, the largest RTD and the largest NCTD of a finite class of VC dimension $d$ are both of order $d^2$, and the quadratic upper bounds of Hu et al.\ and Kirkpatrick et al.\ are optimal up to universal constant factors.

Our second main result concerns sample compression. The construction behind \cref{thm:main}, which we sketch later in this section, depends on four finite tables, and every \emph{admissible} choice of them, in the sense of \cref{sec:admissible}, gives a class with the properties of \cref{thm:main}. The proper scheme below needs one further condition on the tables, which can be imposed together with admissibility, so our second result holds for a further admissible choice of the tables within the same family. The proofs are given in \cref{app:stable}.

\begin{theorem}\label{thm:compression}
The procedure of \cref{thm:main} can be chosen so that, for every sufficiently large $d$, the class $\cH_d$ it constructs also has the following properties.
\begin{enumerate}[label=(\roman*)]
\item Every stable sample compression scheme for $\cH_d$, even with improper reconstruction and with side information from any finite alphabet, satisfies
\[
\frac1{|\cH_d|}\sum_{h\in\cH_d}|\kappa(S_h)|=\Omega(d^2).
\]
In particular, it retains $\Omega(d^2)$ examples on some sample. Moreover, every randomized scheme that is consistent and stable for every fixed random seed satisfies
\[
\max_{h\in\cH_d}\mathbb{E}|\kappa(S_h)|=\Omega(d^2).
\]
\item The class $\cH_d$ has a proper labeled sample compression scheme that retains $O(d)$ examples and uses $O(d)$ bits of side information.
\item The class $\cH_d$ has an improper pure unlabeled sample compression scheme of size $O(d)$.
\end{enumerate}
\end{theorem}

\Cref{thm:compression} separates stable from unrestricted compression. By part (i), the classes $\cH_d$ refute the stable sample compression conjecture, even with improper reconstruction and side information. Without stability, however, they have schemes of linear size. Part (iii) gives schemes that retain $O(d)$ examples and use neither labels nor side information, so the bound of the sample compression conjecture holds for $\cH_d$, and part (ii) gives proper schemes of total size $O(d)$. The lower bound in (i) comes from the connection between stability and non-clashing teaching described above (\cref{lem:stable-nonclashing}), applied to the bound on $\NCTDavg(\cH_d)$.

We now describe the construction of \cref{sec:construction} informally. The concepts are the rows of an array that is built recursively in $k=\Theta(d^2)$ levels. Each level uses the incidence graph between the points and the non-vertical lines of an affine plane over a finite field. For each vertex $v$ of this graph, we make a copy of the columns of the previous level, which we call the \emph{child} of $v$. Each row at the new level has a vertex $u$ as its \emph{home}: it repeats a row of the previous level in the child of $u$, writes in the child of each neighbor $v$ of $u$ a modified copy of a row prescribed by $u$ and $v$, and is zero in all other children. The modifications are made by switches, which may turn a zero into a one but never a one into a zero. Whether a switch changes the label depends on its mode and on tests defined by the four tables.

For every set of fewer than $k$ examples of a concept, there is a level at which we can replace its home by a neighbor without changing any of the given labels. The resulting concept is different, so no such set is a teaching set. This gives the lower bounds on the teaching and recursive teaching dimensions. For the non-clashing bound we need the replacement to work in both directions. If too few examples are assigned on average, a mixing property of the incidence graphs gives two distinct concepts, each consistent with the examples assigned to the other.

The VC dimension is small for a different reason. On every sample, the effect of the switches on the labels has a short description. This gives a labeled compression scheme with $O(\sqrt k)$ examples and $O(\sqrt k)$ bits, and hence, by a counting argument, VC dimension $O(\sqrt k)$. Finally, adding at most $d$ new points, on which all labelings are allowed, makes the VC dimension exactly $d$.

The construction is explicit in a finite, algorithmic sense. The graphs and the prescribed copies are given by finite-field formulas, and the tables are found by an exhaustive search whose running time we do not bound (\cref{sec:admissible}).

Our construction uses a domain of $2^{2^{\Theta(d^2)}}$ points (\cref{app:littlestone}). A doubly exponential dependence on $d$ is unavoidable. Indeed, we show that $\RTD(\cH)=O(d\log(1+\Ldim(\cH)/d))$ for every finite class $\cH$ of VC dimension $d\ge1$ (\cref{thm:littlestone}), where $\Ldim$ denotes the Littlestone dimension \cite{Lit88}. Consequently, a finite class of VC dimension $d$ whose RTD or NCTD is $\Omega(d^2)$ has Littlestone dimension $2^{\Omega(d)}$ and a domain of at least $2^{2^{\Omega(d)}}$ points (\cref{cor:littlestone}).

\begin{remark}\label{rem:directed}
For every sufficiently large $d$, a directed variation of our construction, which we do not develop here, gives a finite class $\cG_d$ with
\[
\VC(\cG_d)=d,\qquad\RTD(\cG_d)=\Theta(d^2),\qquad\NCTDp(\cG_d)=1.
\]
It has a stable sample compression scheme of total size $O(d)$, so a quadratic RTD does not by itself force stable schemes to be large. It also has a proper labeled scheme of total size $O(d)$ and an improper pure unlabeled scheme of size $O(d)$. The classes of Simon \cite{Sim23} mentioned above already separate recursive from non-clashing teaching; what is new in $\cG_d$ is the quadratic rate in the VC dimension.
\end{remark}

\Cref{thm:compression} gives a quadratic lower bound for stable compression, but no matching upper bound for general classes. Lower bounds obtained from non-clashing teaching, like ours, cannot exceed order $d^2$, since the NCTD is at most quadratic in the VC dimension.

\begin{openquestion}\label{oq:stable}
Does every binary concept class of VC dimension $d$ admit a stable sample compression scheme of size $O(d^2)$, possibly with improper reconstruction?
\end{openquestion}

\subsection{Related Work}\label{sec:related}

As Compton et al.\ \cite{CPZ25} observe, the general upper bounds on the RTD \cite{MSWY15,CCT16,HWLW17} rely on variants of a greedy procedure that repeatedly fixes a few labels so as to leave the smallest possible nonempty class. They showed that when this procedure fixes one point at a time, it can produce teaching sets of size $\Omega(\log|\cH|)$, already for classes of axis-parallel rectangles in the plane. For every fixed $t\ge2$, they also constructed classes $\cH$ of VC dimension at most $4t+1$ on which the procedure uses $\Omega_t(\log\log|\cH|)$ examples even when it may fix up to $t$ labels at a time. Their classes still contain concepts with small teaching sets, whereas the lower bound of \cref{thm:main} holds for every concept of $\cH_d$ and every way of choosing its teaching set, greedy or not.

For non-clashing teaching, lower bounds have come from the one-inclusion graph, whose vertices are the concepts and whose edges join two concepts that differ at exactly one point. For each edge, a non-clashing map must include an example at this point in at least one of the two sets assigned to its endpoints. Since distinct edges at a concept correspond to distinct points, the sets have at least as many examples in total as the graph has edges, and hence both the NCTD and $\NCTDavg$ are at least half of the average degree of this graph \cite{KSZ19,FKSSZ23}. For the class of all $2^m$ functions on $m$ points, every vertex has degree $m$. Here $\NCTDavg=m/2$, and the corresponding lower bound $\NCTD\ge\lceil m/2\rceil$ is attained \cite{KSZ19,FKSSZ23}.

Other work studies classes of small NCTD. Simon \cite{Sim23} characterized the largest classes of NCTD one on $n$ points. These \emph{NC-maximum} classes have $2n$ concepts and are precisely the classes obtained by taking the out-neighborhoods of a tournament and their complements. Chalopin, Chepoi, Mc Inerney, and Ratel \cite{CCMR24} found non-clashing maps of size proportional to the VC dimension for the balls of trees, interval graphs, and cycles.

The relation between non-clashing teaching and sample compression goes back to Kirkpatrick et al.\ \cite{KSZ19}, who showed that the NCTD and the smallest size of a compression scheme without side information are incomparable. In $\cH_d$, the NCTD exceeds the size of the unlabeled scheme of \cref{thm:compression} by a factor of at least order $d$.

Unlabeled schemes of size equal to the VC dimension exist for every VC-maximum class \cite{CCMW22}. P\'alv\"olgyi and Tardos \cite{PT20} showed that the smallest size of an unlabeled scheme can exceed the VC dimension, even with improper reconstruction, refuting a conjecture of Kuzmin and Warmuth \cite{KW07}. Our unlabeled scheme is allowed to be improper, and \cref{thm:linear-functionals} gives a small class that has no proper pure unlabeled scheme of any size.

\subsection{Organization}\label{sec:organization}

\Cref{sec:short} gives a short and self-contained proof of a weaker bound: a class of VC dimension $d$ in which every concept needs $\Omega(d^{6/5})$ examples to be taught (\cref{thm:short}). The rest of the paper does not depend on it, but its proof shows, in a simple setting, two ideas of our main proof: moving the home of a concept at a level that the given examples do not detect, and following the points of a sample down the recursion. \Cref{sec:construction} defines the main construction, and \cref{sec:main-bounds} proves \cref{thm:main}: \cref{sec:td} bounds the teaching and recursive teaching dimensions, \cref{sec:nctd} bounds the non-clashing teaching dimension, and \cref{sec:vc} bounds the VC dimension through a labeled compression scheme and completes the proof.

\Cref{app:compression} is devoted to sample compression. \Cref{app:stable} proves \cref{thm:compression}. In \cref{app:orders} we consider reconstruction functions that return the first consistent concept in one of several fixed orders on the class. To recover every concept of $\cH_d$ from $O(d)$ of its examples in this way, one needs $2^{\Omega(d^2)}$ orders (\cref{thm:orders}). \Cref{app:proper-unlabeled} gives a class of VC dimension four with no proper pure unlabeled scheme. \Cref{app:littlestone} proves \cref{thm:littlestone,cor:littlestone}. \Cref{app:additional} gives fractional versions of our teaching bounds, which lose only a logarithmic factor (\cref{thm:variants}), and shows that for some universal constant $c>0$ the recursive and non-clashing teaching bounds persist in every subclass containing at least a $2^{-cd^2}$ fraction of the concepts (\cref{thm:dense}).

\section{A Short Disproof of the RTD Conjecture}\label{sec:short}

We begin with a short proof that the RTD of a finite class is not bounded by a constant times its VC dimension; non-clashing teaching is not considered here. The notation of this section is local, although several of its terms reappear in \cref{sec:construction,sec:main-bounds} with a more elaborate meaning.

\begin{theorem}\label{thm:short}
There is a universal constant $c>0$ such that, for every sufficiently large integer $d$, a deterministic finite procedure constructs a concept class $\cH$ on a finite domain with $\VC(\cH)=d$ and $\TD(h,\cH)\ge cd^{6/5}$ for every $h\in\cH$. In particular, $\RTD(\cH)\ge cd^{6/5}$.
\end{theorem}

Throughout this section, $n$ is a positive integer and $k=n^3$. We construct an array in $k$ levels and read its rows as the concepts of a class $\cH_n$. Each entry is a state, either a history (a set of levels), read as zero, or $\star$, read as one. The rows of each level contain copies of the rows of the previous level, modified by switches that may turn a history into $\star$ but never $\star$ into a history. Every history has a single forbidden level, at distance at most $n$ above its last level, and in the rows of the class, a switch turns a history into $\star$ only at its forbidden level.

For every choice of the forbidden levels, every concept of $\cH_n$ has teaching dimension at least $k/2$ (\cref{prop:sh-teaching}). To bound the VC dimension, we fix a set $Y$ of points and a concept that labels at least one of them zero. We show that a suitable pair of points of $Y$, possibly equal, determines a state for each point of $Y$, and that a single word of switches applied to these states recovers all the labels. For a random choice of the forbidden levels, the words of switches are likely to form a class of small VC dimension. Since there are at most $|Y|^2$ pairs, the Sauer--Shelah lemma then bounds the number of labelings of $Y$, and this gives $\VC(\cH_n)<n^{5/2}$ for large $n$ (\cref{prop:sh-vc}). Taking $n=\lfloor d^{2/5}\rfloor$, so that $n^{5/2}\le d$ and $k/2=n^3/2$ is of order $d^{6/5}$, we obtain \cref{thm:short} by adding new points on which all labelings are allowed.

\paragraph{Histories and switches.}
We call the elements of $[k]$ \emph{levels}. A \emph{history} is a set $\omega\subseteq[k]$ of levels, and its \emph{last level} is $m(\omega)=\max(\omega\cup\{0\})$. The \emph{states} are the histories and one additional state $\star$, and the \emph{binary reading} of a function whose values are states replaces every history by $0$ and $\star$ by $1$. Every history $\omega$ carries an \emph{alarm} $\theta_\omega\in[n]$, and $m(\omega)+\theta_\omega$ is its \emph{forbidden level}, which may exceed $k$. The alarms are arbitrary until \cref{lem:sh-words}. For a level $i$, the \emph{switch} $\sigma_i$ maps $\star$ to itself and a history $\omega$ to
\begin{equation}\label{eq:sh-switch}
\sigma_i(\omega)=
\begin{cases}
\omega, & i<m(\omega),\\
\star, & i=m(\omega)\ \text{or}\ i=m(\omega)+\theta_\omega,\\
\omega\cup\{i\}, & \text{otherwise}.
\end{cases}
\end{equation}

The switch \emph{erases} $\omega$ if $\sigma_i(\omega)=\star$, and it \emph{preserves} $\omega$ otherwise. In words, a switch at a level below the last level of a history fixes it, and the switch at the last level erases it. A switch at a level above the last level appends its level to the history, unless this level is the forbidden level, in which case it erases the history. In the class defined below, $\sigma_i$ is applied only to histories contained in $[i-1]$ (see \cref{fact:sh-rows}(i) below), so there it erases a history exactly when $i$ is the forbidden level of this history. The first case of \eqref{eq:sh-switch}, and the condition $i=m(\omega)$ in the second, matter only for the words defined next, which apply switches to arbitrary histories.

A \emph{word} is a set $P\subseteq[k]$ of levels. It acts on the states by applying its switches in increasing order of level, and we write $\sigma_P$ for the resulting map, $a_P$ for the binary reading of $\sigma_P$, and $P_{>b}$ for the set of levels of $P$ above an integer $b$. The word $P$ \emph{preserves} a history $\omega$ if $\sigma_P(\omega)\ne\star$. Since the switches of $P$ below $m(\omega)$ fix $\omega$, the state $\sigma_P(\omega)$ depends only on the levels of $P$ at or above $m(\omega)$, and $P$ does not preserve $\omega$ if it contains $m(\omega)$.

\paragraph{Recursive copies.}
We now define the class $\cH_n$. The rows of level $i$ are functions from a finite set $\cX_i$ to the states, and they are built level by level. Let $\cX_0$ be a one-point set, and let $\mathcal F_0$ consist of the single row on $\cX_0$, whose value is the empty history $\varnothing$. For $i=1,\ldots,k$, let $V_i=(\mathbb Z/3\mathbb Z)^{\mathcal F_{i-1}}$ be the vector space over $\mathbb Z/3\mathbb Z$ whose coordinates are indexed by the rows of $\mathcal F_{i-1}$, let $e_g\in V_i$ be the coordinate vector of $g\in\mathcal F_{i-1}$, and put $\cX_i=V_i\times\cX_{i-1}$. For $u\in V_i$ and $h\in\mathcal F_{i-1}$, the row $f_{u,h}$ on $\cX_i$ is
\begin{equation}\label{eq:sh-rows}
f_{u,h}(v,x)=
\begin{cases}
h(x), & v=u,\\
\sigma_i\bigl(g(x)\bigr), & v=u+e_g\ \text{for some}\ g\in\mathcal F_{i-1},\\
\star, & \text{otherwise}.
\end{cases}
\end{equation}
This is well defined, since the vectors $u+e_g$, $g\in\mathcal F_{i-1}$, are pairwise distinct and differ from $u$. Let $\mathcal F_i$ be the set of all these rows.

For $v\in V_i$, we call $\{v\}\times\cX_{i-1}$ the \emph{child} of $v$. The row $f_{u,h}$ repeats its \emph{lower row} $h$ in the child of its \emph{home} $u$, the \emph{home child}; we show below that the row determines $u$ and $h$. For every $g\in\mathcal F_{i-1}$, it writes the copy of $g$ modified by $\sigma_i$ in the child of $u+e_g$, an \emph{outgoing child}. In all other children, the \emph{blank children}, it is constantly $\star$. Blank entries thus read as one, whereas they read as zero in the main construction of \cref{sec:construction}. As a result, a row has no zeros in its blank children, and this is what will let us follow the zeros of a concept down the recursion when we bound the VC dimension. Only the home child depends on the lower row. The domain of our class is $\cX=\cX_k$, and $\cH_n\subseteq\{0,1\}^{\cX}$ consists of the binary readings of the rows of $\mathcal F_k$. We say that a row is consistent with a set of examples if its binary reading is.

We write a point of $\cX_i$ as $(v_i,\ldots,v_1)$, dropping its final coordinate, which is the point of $\cX_0$, and call $v_j$ its \emph{vector at level $j$}. For a row $g\in\mathcal F_j$ and a point $x$ of some $\cX_i$ with $i\ge j$, we write $g(x)$ for the value of $g$ at $(v_j,\ldots,v_1)$.

Every sequence $(u_j,\ldots,u_1)\in V_j\times\cdots\times V_1$ gives a row of $\mathcal F_j$: the row of $\mathcal F_0$ if $j=0$, and otherwise the row $f_{u_j,h}$, where $h$ is the row given by $(u_{j-1},\ldots,u_1)$. By induction on $j$, every row of $\mathcal F_j$ is given by some sequence.

\begin{fact}\label{fact:sh-rows}
Let $0\le j\le k$, and let $g\in\mathcal F_j$ be the row given by $(u_j,\ldots,u_1)$.
\begin{enumerate}[label=(\roman*)]
\item Every value of $g$ is $\star$ or a history contained in $[j]$.
\item We have $g(x)=\varnothing$ at every point $x$ whose vectors at the levels $j,\ldots,1$ are $u_j,\ldots,u_1$.
\item If $j\ge1$, then $g$ takes the value $\varnothing$ only in the child of $u_j$.
\end{enumerate}
\end{fact}

\begin{proof}
We use induction on $j$. For $j=0$, the only value of $g$ is $\varnothing$. Let $j\ge1$, and let $h$ be the row given by $(u_{j-1},\ldots,u_1)$, so that $g=f_{u_j,h}$. In the child of $u_j$, the row $g$ agrees with $h$, so there (i) and (ii) follow from the induction hypothesis. By \eqref{eq:sh-rows}, every other value of $g$ is $\star$ or the image under $\sigma_j$ of a value of a row of $\mathcal F_{j-1}$. By the induction hypothesis, such a value is $\star$ or a history contained in $[j-1]$, and $\sigma_j$ maps it to $\star$ or appends $j$ to it. This proves (i) and (iii).
\end{proof}

By \cref{fact:sh-rows}(ii) and (iii), the row $f_{u,h}$ determines its home $u$, the only vector whose child contains a point at which $f_{u,h}$ equals $\varnothing$, and then its lower row $h$, its restriction to this child. By induction, every row of $\mathcal F_j$ is therefore given by a single sequence $(u_j,\ldots,u_1)$, and we call $u_j,\ldots,u_1$ its \emph{homes}: its own home $u_j$, the home $u_{j-1}$ of its lower row, and so on. For a row $f\in\mathcal F_k$ with homes $u_k,\ldots,u_1$ and a level $i$, we call $u_i$ the home of $f$ at level $i$, and the row of $\mathcal F_{i-1}$ with homes $u_{i-1},\ldots,u_1$ the lower row of $f$ at level $i$.

For $u\in V_i$, let $N[u]=\{u\}\cup\{u+e_g:g\in\mathcal F_{i-1}\}$, so that a row with home $u$ is $\star$ in the children of all vectors outside $N[u]$. We use two properties of these sets. The first allows two outgoing children of a row to identify its home. The second is an asymmetry that we use for the teaching lower bound. The child of $u$ is outgoing for rows with home $u-e_g$, whereas the child of $u-e_g$ is blank for rows with home $u$.

\begin{observation}\label{obs:sh-sets}
Let $i\in[k]$ and $u\in V_i$.
\begin{enumerate}[label=(\roman*)]
\item For every $u'\in V_i$ with $u'\ne u$, the sets $N[u]$ and $N[u']$ have at most one common element.
\item For every $g\in\mathcal F_{i-1}$, we have $u-e_g\notin N[u]$.
\end{enumerate}
\end{observation}

\begin{proof}
Let $\Delta=\{0\}\cup\{e_g:g\in\mathcal F_{i-1}\}$, so that $N[u]=u+\Delta$. The differences of two distinct elements of $\Delta$ are the vectors $e_g$, $-e_g=2e_g$, and $e_g-e_{g'}=e_g+2e_{g'}$ with $g\ne g'$. They are pairwise distinct, since $e_g$ has one nonzero coordinate, equal to $1$; $2e_g$ has one nonzero coordinate, equal to $2$; and $e_g+2e_{g'}$ has two nonzero coordinates, equal to $1$ and $2$. In each case, the positions of these coordinates determine $g$ and $g'$. Therefore, such a difference determines the two elements of $\Delta$ and their order. (i) If $v=u+a=u'+a'$ with $a,a'\in\Delta$, then $a'-a=u-u'\ne0$, so $u-u'$ determines $a$, and hence $v$. (ii) The vector $-e_g=2e_g$ is nonzero and has a coordinate equal to $2$, so it does not lie in $\Delta$.
\end{proof}

Both properties fail over $\mathbb Z/2\mathbb Z$, where $u+e_g+e_g=u$, and this is why we work over $\mathbb Z/3\mathbb Z$.

\paragraph{The teaching lower bound.}
Given fewer than $k/2$ examples of a concept, we change the concept by moving one of its homes. If its row has home $u$ and lower row $h$ at level $i$, we move this home to $u-e_h$. Since $u=(u-e_h)+e_h$, the old home child becomes an outgoing child of the new home, in which the new row writes the copy of $h$ modified by $\sigma_i$. The labels in this child therefore change only at the points where the value of $h$ is a history whose forbidden level is $i$. The labels in the other children at level $i$ may also change. We therefore avoid two levels for each example: the level at which its point, read from the top down, first differs from the sequence of homes, and, if its label is zero, the forbidden level of the history that the row takes at this point.

\begin{proposition}\label{prop:sh-teaching}
For every choice of the alarms, every concept of $\cH_n$ has teaching dimension at least $k/2$ in $\cH_n$.
\end{proposition}

\begin{proof}
Let the given concept be the binary reading of a row $f\in\mathcal F_k$ with homes $u_k,\ldots,u_1$, and for $0\le j\le k$, let $f_j\in\mathcal F_j$ be the row with homes $u_j,\ldots,u_1$. Thus, $f_k=f$, and for $j\ge1$ the row $f_j$ has home $u_j$ and lower row $f_{j-1}$. If a point $x=(v_k,\ldots,v_1)$ agrees with the homes of $f$ above a level $j$, that is, $v_k=u_k,\ldots,v_{j+1}=u_{j+1}$, then the first case of \eqref{eq:sh-rows}, applied at the levels $k,k-1,\ldots,j+1$, gives
\begin{equation}\label{eq:sh-descent}
f(x)=f_j(x).
\end{equation}
The \emph{departure level} of $x$ is the largest level $j$ with $v_j\ne u_j$, or zero if there is no such level, and we say that $x$ \emph{departs} at this level. If $x$ departs at $j$, then by \eqref{eq:sh-descent} and \cref{fact:sh-rows}(i), $f(x)$ is $\star$ or a history contained in $[j]$.

Let $T$ be a set of fewer than $k/2$ examples with which $f$ is consistent. Every example $(x,y)\in T$ excludes the departure level of $x$ and, if $y=0$, the forbidden level of the history $f(x)$. Since $|T|<k/2$, fewer than $k$ levels are excluded, and some level $i\in[k]$ is not excluded. Put $u=u_i$ and $h=f_{i-1}$, and let $f'\in\mathcal F_k$ be the row with homes $u_k,\ldots,u_{i+1},u-e_h,u_{i-1},\ldots,u_1$. It has the same homes as $f$ at all levels except $i$, and its row of $\mathcal F_i$ with homes $u-e_h,u_{i-1},\ldots,u_1$ is $f_{u-e_h,h}$. We show that $f'$ is consistent with $T$ and that the binary readings of $f$ and $f'$ differ; hence $T$ is not a teaching set, which proves the proposition.

Let $(x,y)\in T$, write $x=(v_k,\ldots,v_1)$, and let $j$ be the departure level of $x$; then $j\ne i$. If $j>i$, then \eqref{eq:sh-descent}, applied to $f$ and to $f'$, shows that $f(x)$ and $f'(x)$ are the values at $x$ of two rows of $\mathcal F_j$ with the same home $u_j\ne v_j$. By \eqref{eq:sh-rows}, outside the home child these values do not depend on the lower row, so $f'(x)=f(x)$. If $j<i$, then $x$ agrees with the homes of $f$ and of $f'$ above level $i$, and $v_i=u=(u-e_h)+e_h$. Hence, by \eqref{eq:sh-descent} and \eqref{eq:sh-rows},
\[
f(x)=f_{u,h}(x)=h(x)\qquad\text{and}\qquad f'(x)=f_{u-e_h,h}(x)=\sigma_i\bigl(h(x)\bigr).
\]
If $y=1$, then $h(x)=\star$, and so $f'(x)=\star$. If $y=0$, then $h(x)=f(x)$ is a history contained in $[j]\subseteq[i-1]$, and $i$ is not its forbidden level, so $\sigma_i$ appends $i$ to it and $f'(x)$ is a history. Thus, $f'$ is consistent with $T$.

Finally, let $x^*$ be the point whose vectors are $u_k,\ldots,u_{i+1}$ above level $i$, $u-e_h$ at level $i$, and the homes $u_{i-1},\ldots,u_1$ of $h$ below level $i$. By \cref{obs:sh-sets}(ii), $u-e_h\notin N[u]$, so $f_{u,h}$ is $\star$ on the child of $u-e_h$, and $f(x^*)=f_{u,h}(x^*)=\star$ by \eqref{eq:sh-descent}. On the other hand, $f'(x^*)=f_{u-e_h,h}(x^*)=h(x^*)=\varnothing$ by \eqref{eq:sh-descent}, \eqref{eq:sh-rows} and \cref{fact:sh-rows}(ii). The binary readings of $f$ and $f'$ therefore differ at $x^*$.
\end{proof}

\paragraph{Paths and records.}
We now turn to the VC dimension, and describe the labels of a concept on a set of points by following its zeros down the recursion. Fix a set $Y\subseteq\cX$ and a row $f\in\mathcal F_k$ whose binary reading is not identically one on $Y$, and call the points $x\in Y$ with $f(x)\ne\star$ the \emph{zeros}.

For $0\le i\le k$, a \emph{node} at level $i$ is the set of all points of $\cX$ whose vectors at the levels above $i$ are prescribed. Thus, $\cX$ is the only node at level $k$, and a node at level zero is a single point. For $i\ge1$, a node at level $i$ is the union of its \emph{children}, the nodes at level $i-1$ obtained by also prescribing the vector at level $i$; the child of $v$ is the one in which this vector is $v$. Accordingly, we speak of the home, outgoing and blank children of a row of $\mathcal F_i$ in a node at level $i$.

The \emph{path} of $f$ on $Y$ consists of a node and a \emph{local row} $f_i\in\mathcal F_i$ at each level $i=k,k-1,\ldots,t$. We start at the node $\cX$ with local row $f$. Suppose that the path has reached a node at level $i\ge1$, and that the local row has home $u$ and lower row $g$. If the home child contains a zero, the path follows it, with the local row $g$; this is a \emph{home step}. Otherwise, if exactly one outgoing child contains a zero, say the child of $u+e_{g'}$, the path follows it, with the local row $g'$; this is a \emph{switched step}. In all other cases, and when $i=0$, the path stops. The level $t$ at which it stops is the \emph{terminal level}, and the node reached there is the \emph{terminal node}.

We write $P$ for the word consisting of the levels of the switched steps. By \eqref{eq:sh-rows}, on the child followed at level $i$, the local row $f_i$ agrees with $f_{i-1}$ after a home step and with $\sigma_i\circ f_{i-1}$ after a switched step. Hence, by induction on $k-i$,
\begin{equation}\label{eq:sh-path}
f(x)=\sigma_{P_{>i}}\bigl(f_i(x)\bigr)\qquad\text{for every point $x$ of the node at level $i$}.
\end{equation}
As switches fix $\star$, it follows that the blank children of the local rows contain no zeros. Since $\cX$ contains a zero, so does every node of the path. Therefore, if $t\ge1$, then the home child of $f_t$ contains no zero, and at least two outgoing children of $f_t$ contain zeros. If $t=0$, then the terminal node is a single point, which is a zero.

We say that a point \emph{leaves the path} at level $i>t$ if it lies in the node at level $i$ but not in the node at level $i-1$, and that the points of the terminal node leave the path at level $t$.

A \emph{record} of $f$ on $Y$ is a pair $(z,z')$ of zeros in the terminal node. If $t=0$, then $z=z'$ is the unique point of this node. If $t\ge1$, we choose $z$ and $z'$ in two distinct outgoing children of $f_t$. We fix a record. It determines the level $t$, which is zero if $z=z'$, and otherwise is the largest level at which $z$ and $z'$ have different vectors. For $i\ge t$, the node at level $i$ consists of the points that agree with $z$ above level $i$. Thus the record determines all the nodes of the path and hence the level at which each point of $Y$ leaves the path. Finally, if $t\ge1$, it determines the home $u$ of $f_t$: the vectors of $z$ and $z'$ at level $t$ are distinct elements of $N[u]$, and by \cref{obs:sh-sets}(i), they do not both lie in any other set $N[u']$.

\paragraph{Potential states.}
By \eqref{eq:sh-path}, the label that $f$ gives to a point leaving the path at level $i$ is determined by the value of the local row $f_i$ at this point and by the word $P$. The local rows depend on $f$, and we now replace their values by states that depend only on the record. Let $x\in Y$ leave the path at level $i$; we define its \emph{potential state} $\varphi(x)$ as follows. If $i=0$, then $x=z$, and we put $\varphi(x)=\varnothing$. If $i\ge1$, let $w$ be the vector of $z$ at level $i$ if $i>t$, and let $w=u$ if $i=t$. If the vector of $x$ at level $i$ is $w+e_g$ for some $g\in\mathcal F_{i-1}$, we put $\varphi(x)=\sigma_i(g(x))$; otherwise $\varphi(x)=\star$.

In other words, by \eqref{eq:sh-rows}, $\varphi(x)$ is the value at $x$ of any row of $\mathcal F_i$ with home $w$, except that $\varphi$ is $\star$ on the child of $w$. For $i>t$, it is thus computed as if the child followed at level $i$ were the home child of the local row. Since the record determines the level at which each point of $Y$ leaves the path and the vector $w$ at this level, $\varphi$ depends on $f$ only through its record. Every value of $\varphi$ other than $\star$ is a history whose last level is the level at which its point leaves the path, since $\sigma_i$ appends $i$ to every history contained in $[i-1]$ that it preserves, and by \cref{fact:sh-rows}(i), the values of the rows of $\mathcal F_{i-1}$ are $\star$ or such histories.

\begin{lemma}\label{lem:sh-potential}
Let $Y\subseteq\cX$, and let $f\in\mathcal F_k$ be a row whose binary reading is not identically one on $Y$. Let $P$ be the word of the switched steps of the path of $f$ on $Y$, and let $\varphi$ be the map of potential states given by a record of $f$ on $Y$. Then the binary reading of $f$ agrees with $a_P\circ\varphi$ on $Y$.
\end{lemma}

\begin{proof}
Let $x\in Y$ leave the path at level $i$. As $\varphi(x)$ is $\star$ or a history with last level $i$, the switches of $P$ below $i$ fix $\varphi(x)$. We show that $f(x)=\star$ if and only if $\sigma_P(\varphi(x))=\star$.

Suppose first that $i>t$. The child followed at level $i$ contains $z$, so it is the child of $w$, and $x$ lies outside it. If the step at level $i$ is a switched step, then this child is the only child of the node at level $i$ that contains a zero, so $f(x)=\star$. On the other hand, $i\in P$, and $\sigma_i$ erases $\varphi(x)$ if it is a history, since its last level is $i$; hence $\sigma_P(\varphi(x))=\star$. If the step at level $i$ is a home step, then $w$ is the home of $f_i$. As $x$ lies outside the child of $w$, \eqref{eq:sh-rows} gives $f_i(x)=\varphi(x)$, and since $i\notin P$, \eqref{eq:sh-path} gives $f(x)=\sigma_{P_{>i}}(\varphi(x))=\sigma_P(\varphi(x))$.

Suppose next that $i=t\ge1$, so that $w=u$ is the home of $f_t$. If $x$ lies in the home child of $f_t$, then $f(x)=\star$, as this child contains no zero, and $\varphi(x)=\star$, as $u$ is not of the form $u+e_g$. Otherwise $\varphi(x)=f_t(x)$ by \eqref{eq:sh-rows}, and since all levels of $P$ lie above $t$, \eqref{eq:sh-path} gives $f(x)=\sigma_P(\varphi(x))$. Finally, if $i=0$, then $x=z$ and $\varphi(z)=\varnothing=f_0(z)$, so $f(z)=\sigma_P(\varphi(z))$ by \eqref{eq:sh-path}.
\end{proof}

\paragraph{The word class.}
The \emph{word class} is the class $\mathcal A=\{a_P:P\subseteq[k]\}$ of functions on the states. By \cref{lem:sh-potential}, for every set $Y\subseteq\cX$, the restriction to $Y$ of every concept of $\cH_n$, unless it is constantly one, has the form $a_P\circ\varphi$, where $a_P\in\mathcal A$ and $\varphi$ is the map of potential states given by one of at most $|Y|^2$ records. We now show that $\mathcal A$ has small VC dimension for a suitable choice of the alarms.

Without the alarms, this would be false. If switches erased histories only at their last levels, then a word would erase the history $\{i\}$ exactly when it contains $i$, and $\mathcal A$ would shatter the $k$ histories $\{1\},\ldots,\{k\}$. With random alarms, a switch whose level lies at distance at most $n$ above the last level of the history it receives erases this history with probability $1/n$. If $\mathcal A$ shatters a large set of histories, we can find many words that preserve the same large subset of them. We can choose these words so that, above the last levels of the preserved histories, each word contains a level that none of the others contains. Above all these levels the words share many further levels. At these later levels the switches receive pairwise distinct histories, and for many of these inputs the gap to the switch is at most $n$. For any fixed choice of the words and histories, the alarms of these inputs are independent, so it is unlikely that all the switches preserve their inputs.

We use the Sauer--Shelah lemma \cite{Sau72,She72} in the following form: if $\mathcal C$ is a class of functions from a finite set $D$ to $\{0,1\}$ and $\VC(\mathcal C)\le s$, then
\begin{equation}\label{eq:sh-sauer}
|\mathcal C|\le\sum_{j=0}^{s}\binom{|D|}{j}\le(|D|+1)^{s}.
\end{equation}
The second inequality holds since $\binom{|D|}{j}\le|D|^j\le\binom sj|D|^j$ for $j\le s$, and $\sum_{j=0}^{s}\binom sj|D|^j=(|D|+1)^s$. Put
\[
p=2n^2\qquad\text{and}\qquad\ell=p+\bigl\lceil2p\log_2(k+1)\bigr\rceil,
\]
so that $2^{\ell-p}\ge(k+1)^{2p}$ and $\ell=O(n^2\log n)$. The choice of $k=n^3$ and $p=2n^2$ balances the union bound in the proof below, which uses $p$ histories, $p$ words and $p$ shared levels: for one history and one word, the gaps of the $p$ inputs add up to at most $k$, so at least half of them are at most $n$, and the resulting bound $e^{-4n^5}$ on the probability outweighs the roughly $2^{4n^5}$ choices of the histories and words.

\begin{lemma}\label{lem:sh-words}
If $n$ is sufficiently large, then some choice of the alarms gives $\VC(\mathcal A)<\ell$.
\end{lemma}

\begin{proof}
We choose the alarms independently and uniformly at random from $[n]$, and show that $\VC(\mathcal A)<\ell$ with probability tending to one as $n\to\infty$. The argument is a union bound over the following combinatorial objects, which do not depend on the alarms. A \emph{configuration} consists of a set $B$ of $p$ histories, two sets $E$ and $F$ of $p$ levels each, and a word $Q_i$ for every $i\in E$, with the following properties. Every level of $E$ is larger than the last level of every history in $B$ and smaller than every level of $F$. Every word $Q_i$ satisfies $Q_i\cap E=\{i\}$ and $F\subseteq Q_i$, and it contains no last level of a history in $B$. The configuration \emph{survives} if every word $Q_i$ preserves every history in $B$. We show that some configuration survives if $\VC(\mathcal A)\ge\ell$, and that each configuration survives with probability at most $e^{-4n^5}$.

Suppose that $\mathcal A$ shatters a set of $\ell$ states. These states are histories, since $a_P(\star)=1$ for every word $P$. Let $B$ consist of the $p$ shattered histories with the smallest last levels, with ties broken arbitrarily, and let $b$ be the largest last level of a history in $B$; thus every other shattered history has last level at least $b$. A word $P$ that preserves every history in $B$ contains no last level of such a history, so $b\notin P$. For every other shattered history $\omega$, the value $a_P(\omega)$ depends only on the levels of $P$ at or above $m(\omega)\ge b$, and hence, as $b\notin P$, only on $P_{>b}$.

Since $\mathcal A$ shatters the $\ell$ histories, the words that preserve every history in $B$ realize all $2^{\ell-p}$ labelings of the other $\ell-p$ histories, so their sets $P_{>b}$ take at least $2^{\ell-p}\ge(k+1)^{2p}$ distinct values. These sets are subsets of $\{b+1,\ldots,k\}$. By \eqref{eq:sh-sauer}, applied to their indicator functions, they shatter a set of $2p$ levels, since otherwise there would be at most $(k+1)^{2p-1}$ of them. Let $E$ consist of the $p$ smallest and $F$ of the $p$ largest of these levels. As $E\cup F$ lies above $b$, for every $i\in E$ some word $Q_i$ that preserves every history in $B$ satisfies $Q_i\cap(E\cup F)=\{i\}\cup F$. These sets and words form a configuration, and it survives.

Now fix a configuration, and let $\omega\in B$, $i\in E$ and $j\in F$. Without knowing the alarms, we can write down the inputs that the switches would receive if the configuration survived. The \emph{input} of $\omega$ at $j$ under $Q_i$ is the history
\[
\omega_{i,j}=\omega\cup\bigl(Q_i\cap\{m(\omega)+1,\ldots,j-1\}\bigr),
\]
and its \emph{gap} is $j-m(\omega_{i,j})\ge1$. Suppose that $Q_i$ preserves $\omega$. The switches of $Q_i$ below $m(\omega)$ fix $\omega$, and $m(\omega)\notin Q_i$ by the definition of a configuration. Each later switch of $Q_i$ receives a history whose last level is below its own level, so by \eqref{eq:sh-switch} it either erases this history or appends its level; as $\sigma_{Q_i}(\omega)\ne\star$ and switches fix $\star$, it appends its level. In particular, $\sigma_j$ receives $\omega_{i,j}$ and does not erase it. Since $j$ lies above $m(\omega_{i,j})$, this means that $j$ is not the forbidden level of $\omega_{i,j}$, that is, the alarm of $\omega_{i,j}$ differs from its gap. To use many of these events at once, we need the inputs to be distinct histories, so that their alarms are independent.

\begin{claim}\label{cl:sh-inputs}
The $p^3$ inputs $\omega_{i,j}$, for $\omega\in B$, $i\in E$ and $j\in F$, are pairwise distinct.
\end{claim}

\begin{proof}
Since the levels of $E$ lie above $m(\omega)$ and below $j$, we have $\omega_{i,j}\cap E=Q_i\cap E=\{i\}$, so inputs under different words are different. Fix $i\in E$, and let $\omega\ne\omega'$ be histories in $B$ with $m(\omega)\le m(\omega')$. If $m(\omega)=m(\omega')$, then the inputs of $\omega$ and of $\omega'$ agree with $\omega$ and with $\omega'$, respectively, at the levels up to $m(\omega)$, so they are different. If $m(\omega)<m(\omega')$, then every input of $\omega'$ contains $m(\omega')$, while no input of $\omega$ does, since $m(\omega')\notin\omega$ and $m(\omega')\notin Q_i$. Finally, for $j<j'$ in $F$, the level $j$ belongs to $\omega_{i,j'}$ but not to $\omega_{i,j}$.
\end{proof}

Fix $\omega\in B$ and $i\in E$. For $j<j'$ in $F$, the level $j$ belongs to $\omega_{i,j'}$, so $m(\omega_{i,j'})\ge j$. Hence the sets $\{m(\omega_{i,j})+1,\ldots,j\}$, $j\in F$, are pairwise disjoint subsets of $[k]$, and the $p$ gaps of the inputs of $\omega$ under $Q_i$ add up to at most $k=n^3$. Fewer than $n^2$ of these gaps exceed $n$, since $n^2$ such gaps would add up to more than $n^3$, so at least $p-n^2=n^2$ of them are at most $n$. Altogether, at least $p^2n^2=4n^6$ inputs have gap at most $n$.

If the configuration survives, then the alarm of each of these inputs differs from its gap, which lies in $[n]$, and each of these events has probability $1-1/n$. By \cref{cl:sh-inputs}, the events concern the alarms of distinct histories, so they are independent, and the configuration survives with probability at most $(1-1/n)^{4n^6}\le e^{-4n^5}$.

It remains to count the configurations. A configuration is determined by $B$, by its words, and by the set $E\cup F$, since $E$ consists of the $p$ smallest levels of $E\cup F$. There are thus at most $2^{kp}\cdot2^{kp}\cdot2^k=2^{4n^5+n^3}$ configurations, and by the union bound, some configuration survives with probability at most $2^{4n^5+n^3}e^{-4n^5}=2^{n^3}(2/e)^{4n^5}$. This tends to zero, so $\VC(\mathcal A)<\ell$ with probability tending to one, and for large $n$ some choice of the alarms has this property.
\end{proof}

We can now bound the VC dimension of $\cH_n$.

\begin{proposition}\label{prop:sh-vc}
Suppose that the alarms satisfy $\VC(\mathcal A)<\ell$. If $n$ is sufficiently large, then $\VC(\cH_n)<n^{5/2}$.
\end{proposition}

\begin{proof}
Let $Y\subseteq\cX$ be a set of $\lceil n^{5/2}\rceil$ points. For every pair $(z,z')\in Y\times Y$ that is a record on $Y$ of some row of $\mathcal F_k$, let $\varphi$ be the map of potential states given by this record, which does not depend on the row, and let $\mathcal C$ be the class of restrictions to $Y$ of the functions $a_P\circ\varphi$, $P\subseteq[k]$. If $\mathcal C$ shatters a set $Y'\subseteq Y$, then $\varphi$ is injective on $Y'$, since every function in $\mathcal C$ takes the same value at two points with the same image, and $\mathcal A$ shatters $\varphi(Y')$; hence $|Y'|<\ell$. By \eqref{eq:sh-sauer}, $|\mathcal C|\le(|Y|+1)^{\ell-1}$. By \cref{lem:sh-potential}, the restriction to $Y$ of every concept of $\cH_n$, except the function that is constantly one on $Y$, belongs to one of these classes, and there are at most $|Y|^2$ of them. Therefore, $\cH_n$ has at most
\[
1+|Y|^2(|Y|+1)^{\ell-1}\le(|Y|+1)^{\ell+1}
\]
distinct restrictions to $Y$. Since $\ell=O(n^2\log n)$ and $\log(|Y|+1)=O(\log n)$, the right-hand side is $2^{O(n^2\log^2n)}$, which is less than $2^{|Y|}$ when $n$ is large. Hence $\cH_n$ shatters no set of $\lceil n^{5/2}\rceil$ points, and $\VC(\cH_n)<n^{5/2}$.
\end{proof}

\paragraph{Prescribing the VC dimension.}
It remains to fix the alarms deterministically and to raise the VC dimension to exactly $d$.

\begin{proof}[Proof of \cref{thm:short}]
Let $d$ be sufficiently large, and put $n=\lfloor d^{2/5}\rfloor$. We fix an order on the choices of the alarms, and build $\cH_n$ with the first choice that satisfies $\VC(\mathcal A)<\ell$. It exists by \cref{lem:sh-words}, and it can be found by exhaustive search, since $\VC(\mathcal A)$ can be computed by enumeration. We also compute $d'=\VC(\cH_n)$ by enumeration; by \cref{prop:sh-vc}, $d'<n^{5/2}\le d$. Let $Z$ be a set of $d-d'$ new points, and let $\cH$ be the class on $\cX\cup Z$ consisting of the functions $(h,\chi)$ that agree with $h\in\cH_n$ on $\cX$ and with $\chi\in\{0,1\}^Z$ on $Z$. A set is shattered by $\cH$ if and only if its part in $\cX$ is shattered by $\cH_n$, so $\VC(\cH)=d'+(d-d')=d$.

Let $T$ be a teaching set for $(h,\chi)$ in $\cH$. Its examples on $\cX$ form a teaching set for $h$ in $\cH_n$, since a member $h'\ne h$ of $\cH_n$ that is consistent with them would make $(h',\chi)$ consistent with $T$. Hence, by \cref{prop:sh-teaching}, $\TD((h,\chi),\cH)\ge\TD(h,\cH_n)\ge n^3/2$, which is at least $d^{6/5}/16$, since $n\ge d^{2/5}/2$ for large $d$. This proves the first assertion of the theorem with $c=1/16$, and the second follows by taking $\cG=\cH$ in \eqref{eq:intro-rtd}.
\end{proof}

The counting in the proof of \cref{prop:sh-vc} in fact gives $\VC(\cH_n)=O(n^2\log^2n)$, so taking $n$ of order $\sqrt d/\log d$ would give a lower bound of order $d^{3/2}/\log^3d$; we keep the simpler exponent, since \cref{thm:main} gives the optimal order $d^2$.

\section{The Construction}\label{sec:construction}

This section defines the classes $\cH_r$, indexed by a sufficiently large power of two $r$. Their teaching dimensions will be of order $k=r^2$, while their VC dimension will be $O(r)$. In \cref{sec:vc-prescribe}, we take $r$ of order $d$ and add at most $d$ new points, on which all labelings are allowed, to obtain the classes $\cH_d$ of \cref{thm:main}. From \cref{sec:short} we keep the recursive copies and the switches, together with its two ideas: moving a home for the teaching bound, and following the points of a sample down the recursion for the VC bound. The geometry of the copies now comes from incidence graphs, which also give the non-clashing bound. The rule for turning a zero into a one depends on the mode of the switch and on tests defined by four finite tables. We first describe the construction informally, in more detail than in \cref{sec:results}. The formal definition is given in \cref{sec:parameters,sec:switches,sec:array}, and \cref{sec:admissible} explains how the finite tables used by the switches are chosen. The structural properties of the construction are proved in \cref{sec:main-bounds}, where they are used.

\paragraph{Recursive copies.}
Each concept of the class is given by a row of an array built in $k$ levels. The array of level $i$ has its rows and its columns indexed by the same set $\cX_i=V(G_i)\times\cX_{i-1}$, where $G_i$ is a bipartite graph. A row $(u,h)$ consists of a \emph{home} $u\in V(G_i)$ and a \emph{lower row} $h\in\cX_{i-1}$, which is a row of the array of level $i-1$. For each vertex $v$, we call the block of columns $\{v\}\times\cX_{i-1}$ the \emph{child} of $v$. In the child of $u$, the row $(u,h)$ repeats $h$. In the child of each neighbor $v$ of $u$, it writes a modified copy of a lower row prescribed by $u$ and $v$. In all other children the row is blank. Thus changing $h$ affects only the child of $u$. Here blank entries read as zero (in \cref{sec:short} they read as one). Unfolding the recursion, we may view a row of the final array as a sequence of homes, one at each level.

\paragraph{Reciprocal geometry.}
The graph $G_i$ is the incidence graph between the points and the non-vertical lines of the affine plane over a finite field of characteristic two. Two distinct neighbors of a vertex $u$ have no common neighbor other than $u$. Consequently, if the homes of two rows are distinct neighbors of $u$, then the child of $u$ is the only child in which both rows are nonblank.

What does a row with home $v$ write in the child of a neighbor $u$? Finite-field formulas give each vertex a tag and a palette. A palette assigns to each tag a triple consisting of a lower row, a color and a mode. We look up the tag of $u$ in the palette of $v$ and say that $v$ provides the resulting triple to $u$. If the lower row of this triple is $g$, then every row with home $v$ writes a copy of $g$ in the child of $u$, with the switch selected by the color and the mode. In the same child the row $(u,g)$ repeats $g$ without a switch. In the proofs of the lower bounds we use this fact to replace the home $u$ of a concept by a neighbor $v$. By the property of $G_i$ above, an example of the concept with label zero outside the child of $u$ rules out at most one such neighbor.

The formulas spread the triples evenly: for every vertex $u$ and every triple, the same number of neighbors of $u$ provide this triple to $u$. The teaching lower bound of \cref{sec:td} uses this even spread.

\paragraph{Switches.}
The entries of the array are states. A state is either a history, read as the label zero, or an absorbing state $\star$, read as the label one. A history is born as a blank entry at some level. It records this birth level and a word of letters, one for each switch applied to it since then; a letter consists of a level and a color. The copy in the child of a neighbor is produced by a switch, which either appends to a history the letter formed by the current level and the prescribed color, or turns the history into $\star$. Thus, a switch never changes the label one, and it may change the label zero to one.

In the ordinary mode, a switch appends its letter to a history unless a test fails. Each test reads a binary table, the mask, at a field element computed from the history and the column. The levels are grouped into batches of $r$ consecutive levels. The switch tests a history only if the history already has a letter in the batch of the switch. When the mask is chosen at random, the failure probability of each individual test decreases with the gap from the last such letter to the switch. The teaching bound relies on failures being rare. Given $s\le k$ histories, each at a specified column, all but at most $s$ levels admit a color whose switch preserves every listed history to which it applies (\cref{sec:td}). For the VC bound, failures must also be frequent enough that the examples with label zero leave little freedom in the choice of switches that preserve their histories. We use these restrictions to recover the labels from a few examples and bits (\cref{sec:vc}).

\paragraph{Modes and whitelists.}
Each copy in the child of a neighbor also has a \emph{mode}, which the palette specifies by a mode symbol. At least half of the mode symbols represent the ordinary mode, in which the switch acts as described above. Each of the other symbols represents a \emph{whitelist}, a set of fewer than $p=10^4r$ keys. The key of a history at a column records the birth level of the history and the sides and tags of the vertices of the column at the levels above this birth level, up to the level of the switch. In a whitelisted mode, the switch acts as in the ordinary mode on a history whose key lies in the whitelist, and it turns every other history into $\star$.

Whitelists are needed only for the proper compression scheme of \cref{app:stable}. Without them, its reconstruction could produce a concept that gives the label zero to some sampled points with label one. A whitelist at a single level, consisting of the keys of a few sampled points with label zero, corrects this: the switch of this level turns into $\star$ the histories of the sampled points with label one on which it acts, and it preserves those of the sampled points with label zero whenever the ordinary switch with the same letter preserves them. Since a proper scheme must return a member of the class, the palettes also assign whitelisted modes. The lower bounds use only ordinary copies, while the upper bound on the VC dimension in \cref{sec:vc} accounts for the whitelists as well.

\paragraph{Reciprocal edges.}
For the non-clashing lower bound of \cref{sec:nctd}, the move of a home must work in both directions. Choose an edge $uv$ of $G_i$ uniformly at random, with $u$ a point, and pair each endpoint with the triple it receives from the other. The resulting pairs, called ports, exhibit approximate independence in the quantitative mixing sense proved below (\cref{lem:port-mixing}). Now take two large sets of rows with homes on opposite sides of $G_i$, and give each row a color. We call an edge $uv$ \emph{reciprocal} if we can choose rows $(u,g)$ in the first set and $(v,h)$ in the second such that $v$ provides $g$ and the color of $(u,g)$ to $u$, and $u$ provides $h$ and the color of $(v,h)$ to $v$, both in the ordinary mode. Then there are many reciprocal edges (\cref{obs:reciprocal}). In the proof, $i$ is a good level for the examples assigned to each row (\cref{sec:td}). No positive example departs at $i$, and the color of each row preserves the histories of its negative examples that depart below $i$. At a reciprocal edge, the examples assigned to one of the two rows must then rule out the home of the other. Otherwise each concept would be consistent with the examples assigned to the other, contrary to the non-clashing property.

\subsection{Parameters, Histories, and Keys}\label{sec:parameters}

Fix a sufficiently large power of two $r$, and put
\begin{equation}\label{eq:parameters}
\begin{gathered}
k=r^2,\qquad M=r^{12},\qquad p=10^4r,\qquad \delta=10\log_2r,\\
W=420\log_2^2r,\qquad \varepsilon=2^{-3k},\qquad q_0=\left(\frac{8M}{\varepsilon}\right)^2.
\end{gathered}
\end{equation}
Here $k$ is the number of levels, $M$ is the number of colors, and $q_0$ is the size of the field of tags. The parameter $\varepsilon$ is the density above which two sets of rows have many reciprocal edges (\cref{sec:nctd}). We take it this small so that the results on dense subclasses (\cref{app:dense}) hold for the same class. Since $r$ is a power of two, $\delta$ and $W$ are integers, and $M$ and $q_0$ are powers of two. Let $\F$ be the field with $r^{256}$ elements.

The elements of $[k]$ are called \emph{levels}. We partition $[k]$ into $r$ consecutive \emph{batches} of $r$ levels each, and we partition the batches into consecutive \emph{windows}, each consisting of $W$ batches, except possibly the last window, which may be shorter. For a window $I$, we write $e_I$ for its final level. The alphabet of \emph{letters} is $\Sigma=[k]\times[M]$, of size $|\Sigma|=kM=r^{14}$; the letter $(j,c)$ has \emph{level} $j$ and \emph{color} $c$. For a batch $i$, we write $\Sigma_i$ for the set of letters whose levels belong to $i$.

\paragraph{Histories.}
A \emph{history} consists of a \emph{birth level} $a\in\{0,1,\ldots,k\}$ and a word of letters whose levels are strictly increasing and larger than $a$. We write $\beta_a$ for the empty history born at $a$. In addition, there is an absorbing state $\star$. Histories and $\star$ are the \emph{states}; a history is read as the label zero, and $\star$ as the label one.

A batch is \emph{dense} in a history if it contains at least two letters of the history. To form the \emph{retained word} of the history in a window, take its letters in that window in order and omit the last letter of each nonempty batch. Thus only dense batches contribute letters to the retained word.

\paragraph{Residues and keys.}
Each element $x$ of the sets $\cX_i$ defined in \cref{sec:array} will supply a \emph{residue} $\gamma_j(x)\in\{0,1\}\times\F_{q_0}$ at each level $j\le i$, which records the side and the tag of the vertex of $x$ at level $j$. For a history born at $a\le i$, its \emph{key} through level $i$ at $x$ is
\begin{equation}\label{eq:key}
K_x(i)=\bigl(a,\gamma_{a+1}(x),\ldots,\gamma_i(x)\bigr).
\end{equation}
Thus, residues at or below the birth level are omitted. The history will always be clear from the context. The switches of \cref{sec:switches} depend on $x$ only through the keys of the history to which they are applied.

\paragraph{Tables.}
The tests of a switch read the mask at elements of $\F$, which three further tables compute from the keys and the letters of the history. A \emph{table tuple} consists of these four finite tables:
\begin{enumerate}[label=(\roman*)]
\item an injection $\xi:\Sigma\to\F$, the \emph{embedding} of the letters;
\item a binary \emph{mask} $\mu\bigl((m,j,c),y\bigr)\in\{0,1\}$, defined for every \emph{query} $(m,j,c)$, where $m<j$ are levels in the same batch and $c\in[M]$, and for every $y\in\F$; the value one means failure;
\item a \emph{hash} $\psi(K,R)\in\F$, defined for every key $K$ through a level $m$ and every nonempty retained word $R$ whose last letter has level $m$;
\item for every key $K$ through the final level of a window, a polynomial
\[
F_K(v_1,\ldots,v_W)=\sum_{\substack{U\subseteq[W]\\|U|\le\delta}}a_{K,U}\prod_{\ell\in U}v_\ell,\qquad a_{K,U}\in\F,
\]
which has degree at most one in each variable and total degree at most $\delta$.
\end{enumerate}
The \emph{gap} of a query $(m,j,c)$ is $j-m$, which lies in $\{1,\ldots,r-1\}$, since $m$ and $j$ belong to one batch. In the random choice of the tables (\cref{sec:admissible}), each value of the mask at a query of gap $g$ is one with probability $1-e^{-\nu(g)}$, where we set
\begin{equation}\label{eq:gap-rates}
\nu(g)=\frac{\log r}{\sqrt{rg}}\quad(1\le g<r),\qquad\lambda=\frac{\log r}{r}.
\end{equation}
Here and throughout, $\log$ is the natural logarithm. Since every gap is less than $r$, we have $\lambda\le\nu(g)$ for every gap $g$; \cref{sec:vc} uses $\lambda$ as a lower bound for all these rates.

\subsection{Switches and Modes}\label{sec:switches}

For each letter $(j,c)$, the \emph{switch} $\sigma_{j,c}$ acts on $\star$ and on histories whose birth level and letters all lie below $j$. Its output $\sigma_{j,c}(\omega;x)$ depends on the state $\omega$ and on the residues $\gamma_1(x),\ldots,\gamma_j(x)$ of a point $x\in\cX_i$ with $i\ge j$. The switch fixes $\star$. On a history $\omega$, it either appends $(j,c)$ to $\omega$ or outputs $\star$, according to the tests described next. In the first case, we say that the switch \emph{preserves} $\omega$.

If $\omega$ has no letter in the batch of $j$, then $(j,c)$ becomes the first letter of its batch, and there is no test. Otherwise, let $m$ be the level of the last letter of $\omega$ in this batch. Then $(m,j,c)$ is a query, and the switch performs one or two tests at this query.

\paragraph{The immediate test.}
Call the window containing $j$ the \emph{current window}. Append $(j,c)$ to $\omega$ provisionally, and let $R$ be the retained word of this \emph{extended history} in the current window. The new letter $(j,c)$ is omitted, but the letter at level $m$ now has a successor in its batch and becomes the last letter of $R$. The \emph{immediate test} is the value
\begin{equation}\label{eq:immediate-test}
\mu\bigl((m,j,c),\psi(K_x(m),R)\bigr).
\end{equation}
Thus every letter that is not the last of its batch enters the hash read by the test at the next letter of its batch, so the immediate tests restrict the retained words of the histories that pass them (\cref{lem:retained}).

\paragraph{The delayed test.}
The retained word omits the last letter of each nonempty batch. For a dense batch, this last letter is restricted instead by the delayed tests. We combine the last letters of all dense batches of a window into a single field element, which is tested at dense batches of later windows (\cref{lem:query-order}). When it is tested at enough distinct queries, few choices of these last letters pass the tests on many distinct keys (\cref{lem:vectors}).

For each window $I$, let $D(I)$ be the number of dense batches of $\omega$ in $I$. Let $V(I)\in\F^W$ be the vector whose $\ell$-th coordinate is the embedding under $\xi$ of the last letter of $\omega$ in the $\ell$-th batch of $I$ if this batch is dense, and zero otherwise. If the last window has fewer than $W$ batches, we set the remaining coordinates to zero. Since $\xi$ may map a letter to zero, $V(I)$ alone need not show which batches of $I$ are dense; we always read them from the history. For $D(I)\ge1$ and a point $x$ with residues through level $e_I$, we define the \emph{window scalar} of $I$ by
\begin{equation}\label{eq:window-scalar}
Y_x(I)=F_{K_x(e_I)}\bigl(V(I)\bigr).
\end{equation}
Since $I$ then contains a letter of the history, $e_I$ lies above the birth level and the key $K_x(e_I)$ exists. We call $I$ \emph{completed} if it lies entirely below the current window. Only completed windows supply scalars for delayed tests, so the scalar of the last window is never read.

A delayed test is possible only when $(j,c)$ is the second letter of its batch. In this case, let $t$ be the number of dense batches in the current window after the provisional append. Look back to the most recent completed window $I$ with at least $t$ dense batches. If there is such a window, the \emph{delayed test} is $\mu\bigl((m,j,c),Y_x(I)\bigr)$. Otherwise there is no delayed test.

If one of the tests takes the value one, the switch outputs $\star$; otherwise it appends $(j,c)$. All words and counts in these tests are those of the history being processed; in particular, for a history born inside the current window, they are formed only from the letters that it has received since its birth. In the analysis we sometimes want to know which tests would be made even after a failure. In this \emph{formal replay}, we record the tests at each letter and append the letter regardless of their outcomes. Thus the birth level, the letters and the residues alone determine the inputs to all the tests.

For example, suppose that in a formal replay the first three windows $I_1,I_2,I_3$ have two, one and two dense batches, respectively. In $I_3$, the second letter of the first dense batch tests $Y_x(I_2)$. The second letter of the next dense batch tests $Y_x(I_1)$, since $I_2$ has only one dense batch. More generally, among the windows with at least $t$ dense batches, each after the first checks its predecessor at its $t$-th dense batch. Only the last goes unchecked in this way.

\paragraph{Modes.}
Let $\cK_j$ be the set of all tuples $(a,\gamma_{a+1},\ldots,\gamma_j)$ with $0\le a<j$ and $\gamma_l\in\{0,1\}\times\F_{q_0}$ for $a<l\le j$, that is, of all possible keys through level $j$ of histories born below $j$. For a set $A\subseteq\cK_j$ with $|A|<p$, the \emph{whitelisted switch} is
\begin{equation}\label{eq:whitelist}
\sigma^A_{j,c}(\omega;x)=
\begin{cases}
\sigma_{j,c}(\omega;x), & \omega\ne\star\ \text{and}\ K_x(j)\in A,\\
\star, & \text{otherwise}.
\end{cases}
\end{equation}
We call $\sigma_{j,c}$ itself the switch in the \emph{ordinary mode}. Let $s_j$ be the least power of two that is at least twice the number of sets $A\subseteq\cK_j$ with $|A|<p$. Following a fixed order of these sets, we assign to them distinct \emph{mode symbols} of $[s_j]$, one to each set, and we interpret every remaining symbol as the ordinary mode. Thus, every mode fixes $\star$, and at least half of the mode symbols are ordinary. For a mode symbol $\alpha\in[s_j]$, we write $\sigma^{\alpha}_{j,c}$ for the switch in the mode that $\alpha$ represents.

\subsection{The Graph and the Recursive Array}\label{sec:array}

For a prime power $Q$, let $G(Q)$ be the bipartite graph whose two sides, the \emph{point side} and the \emph{line side}, are both indexed by $\F_Q^2$; the point $(s,t)$ is adjacent to the line $(a,b)$ when $t=as+b$. We write $N(u)$ for the set of neighbors of a vertex $u$, and $N[u]=\{u\}\cup N(u)$.

Let $\cX_0=\{*\}$ and $A_0(*,*)=\star$. For $i=1,\ldots,k$, put
\[
\Omega_i=\cX_{i-1}\times[M]\times[s_i],\qquad Q_i=|\Omega_i|,\qquad C_i=\frac{128kq_0MQ_i}{\varepsilon},
\]
let $q_i$ be the least power of $q_0$ that is at least $C_i^4$, and let $G_i=G(q_i)$ and $\cX_i=V(G_i)\times\cX_{i-1}$. The elements of $\Omega_i$ are \emph{triples}: a lower row, a color, and a mode symbol. Note that $Q_i=|\cX_{i-1}|Ms_i$ and $|\cX_i|=2q_i^2|\cX_{i-1}|$, since $G_i$ has $q_i^2$ vertices on each side. Since $q_0$, $M$ and $s_i$ are powers of two, induction on $i$ shows that $|\cX_{i-1}|$ and $Q_i$ are powers of two as well.

We use two linear maps, one to assign tags to vertices and the other to fill their palettes. The field $\F_{q_0}$ is a subfield of $\F_{q_i}$, since $q_i$ is a power of $q_0$. Fix an $\F_{q_0}$-linear map $\phi_i:\F_{q_i}\to\F_{q_0}$ that is the identity on $\F_{q_0}$. Identify $\Omega_i$ with the vector space over $\F_2$ of dimension $\log_2Q_i$, and fix a surjective $\F_2$-linear map $\pi_i:\F_{q_i}\to\Omega_i$ that vanishes on $\F_{q_0}$. The map $\phi_i$ exists since $\F_{q_0}$ is a subspace of the vector space $\F_{q_i}$ over $\F_{q_0}$. The map $\pi_i$ exists since, over $\F_2$, the subspace $\F_{q_0}$ of $\F_{q_i}$ has codimension $\log_2(q_i/q_0)$, and $q_i/q_0\ge C_i/q_0\ge Q_i$. To make the construction deterministic, we fix representations of all fields and identifications of all finite sets, and we take the first such maps in a fixed order.

\paragraph{Tags and palettes.}
A vertex $u$ of $G_i$ with coordinates $(s,t)\in\F_{q_i}^2$, on either side, receives the \emph{tag} and the \emph{palette}
\begin{equation}\label{eq:palette}
\tau_u=\phi_i(s)+1\in\F_{q_0},\qquad Z_u(\tau)=\pi_i(s\tau+t)\in\Omega_i\quad(\tau\in\F_{q_0}).
\end{equation}
We write $Z_u(\tau)=\bigl(g_u(\tau),c_u(\tau),\alpha_u(\tau)\bigr)$ for its lower row, color and mode symbol. The shift by one ensures that $\tau_u\ne s$, a fact we use in \cref{lem:graph}(ii) to show that the neighbors of $u$ provide every triple equally often.

For an element $x=(v_i,\ldots,v_1,*)$ of $\cX_i$ and a level $j\le i$, the residue $\gamma_j(x)=(\operatorname{side}(v_j),\tau_{v_j})$ records the side of $v_j$, which is zero on the point side and one on the line side, and the tag of $v_j$.

\paragraph{The recursive array.}
For a row $(u,h)$ and a column $(v,x)$ in $\cX_i=V(G_i)\times\cX_{i-1}$, define
\begin{equation}\label{eq:array}
A_i\bigl((u,h),(v,x)\bigr)=
\begin{cases}
A_{i-1}(h,x), & v=u,\\[2pt]
\sigma^{\,\alpha_u(\tau_v)}_{i,\,c_u(\tau_v)}\bigl(A_{i-1}(g_u(\tau_v),x);\,(v,x)\bigr), & v\in N(u),\\[2pt]
\beta_i, & v\notin N[u].
\end{cases}
\end{equation}
Here the second argument of the switch, the column $(v,x)$, supplies the residues. By induction on $i$, every entry of $A_i$ is $\star$ or a history whose birth level and letters are at most $i$. Indeed, the first case of \eqref{eq:array} copies an entry of $A_{i-1}$, and the third gives $\beta_i$. In the second case, the entry of $A_{i-1}$ is $\star$ or a history whose birth level and letters are below $i$, so the switch of level $i$ is defined on it, and it outputs $\star$ or appends a letter of level $i$.

We call the child of $u$ the \emph{home child} of the row $(u,h)$, the children of the neighbors of $u$ its \emph{outgoing children}, and its other children its \emph{blank children}. Dropping the final coordinate $*$, we write a row of $A_k$ as the sequence $(u_k,\ldots,u_1)$ of its homes, one at each level.

The domain of our class is $\cX=\cX_k$, and $\cH_r\subseteq\{0,1\}^{\cX}$ consists of the binary readings of the rows of $A_k$: the row $w\in\cX$ gives the concept that takes the value one at $x$ if and only if $A_k(w,x)=\star$.

\paragraph{Providers.}
In \cref{sec:main-bounds} we often fix a vertex $u$ and ask which rows write a given copy in the child of $u$. Let $u$ and $v$ be adjacent vertices of $G_i$. The triple that $v$ provides to $u$ is $Z_v(\tau_u)$, and we call $v$ a \emph{provider} of $u$. By \eqref{eq:array}, every row with home $v$ writes in the child of $u$ the copy prescribed by this triple. The provider is \emph{ordinary} if the mode symbol of this triple is ordinary.

\subsection{Admissible Tables and Constructibility}\label{sec:admissible}

The definition above produces a class $\cH_r$ for every table tuple. Our bounds require the tables to satisfy five conditions, which are stated in \cref{sec:main-bounds}, where they are used: short-list preservation (\cref{lem:preservation}), coverage by the mask (\cref{lem:coverage}), positive candidate lists (\cref{lem:positive-candidates}), retained words (\cref{lem:retained}), and final-letter vectors (\cref{lem:vectors}). We call a table tuple \emph{admissible} if it satisfies all of them. All the results of \cref{sec:main-bounds} hold for every admissible tuple.

To show that admissible tuples exist, we choose the four tables independently at random, in the following order. The embedding $\xi$ is a uniformly random injection, and the values of the mask are independent, with the probabilities of \eqref{eq:gap-rates}. Then the values of the hash and, finally, the coefficients of the polynomials are chosen independently and uniformly in $\F$.

\begin{proposition}\label{prop:admissible}
With probability tending to one as $r\to\infty$, the table tuple chosen in this way is admissible. In particular, admissible tuples exist for all sufficiently large $r$.
\end{proposition}

\begin{proof}
With probability tending to one, the mask gives short-list preservation and coverage (\cref{lem:preservation,lem:coverage}), and the embedding and the mask together give the bound on positive candidate lists (\cref{lem:positive-candidates}). Now fix any such embedding and mask. The only property of the mask needed for the remaining two bounds is coverage. With probability tending to one, uniformly over the tables chosen before, the random hash gives the bound on retained words and the random polynomials give the bound on final-letter vectors (\cref{lem:retained,lem:vectors}). Hence all five conditions hold simultaneously with probability tending to one.
\end{proof}

Every condition is a finite statement about formal histories, keys, letters and field elements: points of $\cX$ enter it only through their keys, on which the switches depend (\cref{sec:parameters}), so no vertex of the graphs enters it. The coverage condition has irrational thresholds, and we replace them by the slightly stronger rational thresholds fixed after \cref{lem:coverage}, to which the same probability estimates apply. Hence, admissibility can be checked by exhaustive enumeration. Fixing an order on all table tuples and taking the first admissible one gives a deterministic construction of $\cH_r$, in which the graphs, the tags and the palettes are given by the finite-field formulas above. We make no claim about the running time of this procedure.

The appendices restrict the choice of the tables further, within the admissible family. \Cref{app:stable} imposes a condition on predecessor lists (\cref{lem:predecessor}), and \cref{app:variants} a uniform load estimate (\cref{lem:load}). Each of them is a finitely checkable condition on the embedding and the mask, and each holds with probability tending to one for the same random choice. Hence, for all sufficiently large $r$, some tuple satisfies all seven conditions, and the same search finds the first such tuple. For \cref{thm:main} we use the first admissible tuple (\cref{sec:vc-prescribe}), while the appendices use the first tuple that satisfies all seven conditions. The latter tuple is admissible, so its class satisfies every result of \cref{sec:main-bounds}, and \cref{thm:main} holds for the class $\cH_d$ built from it. Thus all our results about the classes $\cH_r$, and about the classes $\cH_d$ obtained from them in \cref{sec:vc-prescribe}, hold for this single choice of the tables.

\section{Main Combinatorial Bounds}\label{sec:main-bounds}

In this section we bound the teaching dimensions and the VC dimension of the classes $\cH_r$ of \cref{sec:construction}. \Cref{sec:td} shows that every concept of $\cH_r$ has teaching dimension between $k$ and $2k$, which gives the same bounds for the recursive teaching dimension, and \cref{sec:nctd} shows that the average non-clashing teaching dimension of $\cH_r$ is at least $(1-\varepsilon)k/2$. Finally, \cref{sec:vc} proves that $\VC(\cH_r)=O(r)$ and completes the proof of \cref{thm:main}. Throughout, the table tuple is admissible (\cref{sec:admissible}), and no argument of this section uses the appendices.

\subsection{Teaching Dimension and Recursive Teaching Dimension}\label{sec:td}

We begin with the teaching dimension of the individual concepts of $\cH_r$.

\begin{proposition}\label{prop:td}
For every $f\in\cH_r$, we have
\[
k\le\TD(f,\cH_r)\le2k,
\]
and $f$ has a teaching set in $\cH_r$ of at most $2k$ positive examples. Consequently, $k\le\RTD(\cH_r)\le2k$.
\end{proposition}

To teach $f$, we use two positive examples at each level, both obtained from diagonal entries (\cref{lem:sec3a-diagonals}). For the lower bound, we move one home of $f$ without changing any of the given labels. Both arguments use the following properties of the graphs $G_i$.

\paragraph{The incidence graphs.}
The graph $G(Q)$ has $Q^2$ vertices on each side, and every vertex has exactly $Q$ neighbors: the point $(s,t)$ is adjacent to the lines $(a,t-as)$, $a\in\F_Q$, and the line $(a,b)$ is adjacent to the points $(s,as+b)$, $s\in\F_Q$. For adjacent vertices $u$ and $v$ of $G_i$, we call $N[v]\setminus\{u\}$ the \emph{exterior} of $v$ at $u$. By \eqref{eq:array}, a row with home $v$ is blank in every child outside $N[v]$, so its nonblank children other than $u$ lie in the exterior of $v$ at $u$. For a lower row $g\in\cX_{i-1}$ and a color $c$, we say that $v$ is an \emph{ordinary provider} of $(g,c)$ to $u$ if $v$ provides to $u$ a triple $(g,c,\alpha)$ whose mode symbol $\alpha$ is ordinary. In the lower bounds, part (i) of the next lemma ensures that each example rules out at most one provider of a home, while part (iii) leaves many ordinary providers of every lower row and color.

\begin{lemma}\label{lem:graph}
Let $i\in[k]$, and let $u$ be a vertex of $G_i$.
\begin{enumerate}[label=(\roman*)]
\item Two distinct vertices of $G_i$ on the same side have at most one common neighbor. Consequently, the exteriors at $u$ of the neighbors of $u$ are pairwise disjoint.
\item For every triple $z\in\Omega_i$, exactly $R_i=q_i/Q_i$ neighbors $v$ of $u$ satisfy $Z_v(\tau_u)=z$.
\item $R_i\ge k$. In particular, for every lower row $g\in\cX_{i-1}$ and every color $c$, the vertex $u$ has at least $k$ ordinary providers of $(g,c)$.
\end{enumerate}
\end{lemma}

\begin{proof}
(i) If two distinct points $(s,t)$ and $(s',t')$ lie on a common line $(a,b)$, then $t-t'=a(s-s')$. Hence they have no common neighbor if $s=s'$, since then $t\ne t'$, and exactly one if $s\ne s'$, namely the line with $a=(t-t')/(s-s')$ and $b=t-as$. Similarly, a common point $(s,t)$ of two distinct lines $(a,b)$ and $(a',b')$ satisfies $(a-a')s=b'-b$, so the two lines have exactly one common point if $a\ne a'$ and none if $a=a'$. Now let $v\ne v'$ be neighbors of $u$. They lie on the side opposite to $u$, so they are not adjacent, and $u$ is their only common neighbor. Hence their exteriors $\{v\}\cup(N(v)\setminus\{u\})$ and $\{v'\}\cup(N(v')\setminus\{u\})$ are disjoint.

(ii) We first note that $\phi_i(s)+1\ne s$ for every $s\in\F_{q_i}$. Indeed, equality would give $s\in\F_{q_0}$, hence $\phi_i(s)=s$ and $1=0$. Let $u=(s,t)$ be a point. Its neighbors are the lines $v=(a,t-as)$, $a\in\F_{q_i}$, and by \eqref{eq:palette},
\[
Z_v(\tau_u)=\pi_i\bigl(a\tau_u+t-as\bigr)=\pi_i\bigl(t+a(\tau_u-s)\bigr).
\]
Since $\tau_u-s\ne0$, the map $a\mapsto t+a(\tau_u-s)$ is a bijection of $\F_{q_i}$. As $\pi_i$ is linear over $\F_2$ and surjective, every $z\in\Omega_i$ has exactly $q_i/Q_i$ preimages under $\pi_i$, and hence exactly $q_i/Q_i$ neighbors $v$ of $u$ satisfy $Z_v(\tau_u)=z$. If $u=(a,b)$ is a line, its neighbors are the points $v=(s,as+b)$, $s\in\F_{q_i}$, and $Z_v(\tau_u)=\pi_i(b+s(\tau_u+a))$. Here $\tau_u+a\ne0$, since $\tau_u\ne a$ and the characteristic is two, and the same argument applies.

(iii) Since $C_i\ge Q_i$, we have $q_i\ge C_i^4\ge C_iQ_i$, and thus $R_i\ge C_i\ge k$. For the second assertion, fix an ordinary mode symbol $\alpha\in[s_i]$, which exists since at least half of these symbols are ordinary. By (ii) with $z=(g,c,\alpha)$, at least $k$ neighbors of $u$ provide the triple $(g,c,\alpha)$ to $u$.
\end{proof}

\paragraph{Rows and points.}
As in \cref{sec:array}, we write a row of $A_k$ as the sequence $(u_k,\ldots,u_1)$ of its homes, and we write a point of $\cX$ in the same way as a sequence $(v_k,\ldots,v_1)$, dropping the final coordinate $*$; we call $v_i$ the \emph{vertex} of the point at level $i$. For a row $f=(u_k,\ldots,u_1)$ and a level $i$, we call $u_i$ the \emph{home} of $f$ at level $i$ and $(u_{i-1},\ldots,u_1)\in\cX_{i-1}$ its \emph{lower row} at level $i$ (for $i=1$, the lower row is $*$). Thus $(u_i,\ldots,u_1)$ is the row of $A_i$ with this home and this lower row. A point $x=(v_k,\ldots,v_1)$ \emph{agrees with $f$ above level $i$} if $v_m=u_m$ for all $m>i$. In this case, the first case of \eqref{eq:array}, applied at the levels $k,k-1,\ldots,i+1$, gives
\begin{equation}\label{eq:sec3a-descent}
A_k(f,x)=A_i\bigl((u_i,\ldots,u_1),(v_i,\ldots,v_1)\bigr).
\end{equation}
The first case of \eqref{eq:array} also gives $A_i((u,h),(u,h))=A_{i-1}(h,h)$, so every diagonal entry of every array $A_i$ equals $A_0(*,*)=\star$. Since every switch fixes $\star$ in every mode, the second case of \eqref{eq:array} shows that a row of $A_i$ with home $u$ also equals $\star$ at the column $(v,g_u(\tau_v))$ of each outgoing child $v$, where it writes the switched diagonal entry $A_{i-1}(g_u(\tau_v),g_u(\tau_v))$. The next lemma shows that two such columns at each level separate a row of $A_k$ from all other rows.

\begin{lemma}\label{lem:sec3a-diagonals}
For every row $f$ of $A_k$, there is a set $P_f$ of at most $2k$ points such that $A_k(f,x)=\star$ for every $x\in P_f$, while every other row $f'$ of $A_k$ satisfies $A_k(f',x)\ne\star$ for some $x\in P_f$.
\end{lemma}

\begin{proof}
Let $f=(u_k,\ldots,u_1)$. For every level $i$, choose two distinct neighbors $v$ and $v'$ of $u_i$, which exist since $u_i$ has $q_i\ge2$ neighbors. Let $x$ be the point that agrees with $f$ above level $i$ and whose vertices at the levels $i,\ldots,1$ form the column $(v,g)$ of $A_i$, where $g=g_{u_i}(\tau_v)$ is the lower row of the triple that $u_i$ provides to $v$. Define $x'$ from $v'$ in the same way. By \eqref{eq:sec3a-descent}, $A_k(f,x)$ is the entry of the row $(u_i,\ldots,u_1)$ of $A_i$ at the column $(v,g)$, so $A_k(f,x)=\star$ by the observation before the lemma, and likewise $A_k(f,x')=\star$. Let $P_f$ consist of the points chosen in this way at the $k$ levels.

Now let $f'=(u'_k,\ldots,u'_1)$ be another row, and let $i$ be the largest level with $u'_i\ne u_i$. The points $x$ and $x'$ chosen at level $i$ agree with $f'$ above $i$, so by \eqref{eq:sec3a-descent} and the third case of \eqref{eq:array}, $A_k(f',x)=\beta_i$ unless $v\in N[u'_i]$, and $A_k(f',x')=\beta_i$ unless $v'\in N[u'_i]$. It remains to show that $N[u'_i]$ does not contain both $v$ and $v'$. If $u'_i$ lies on the side opposite to $u_i$, then $u'_i$, $v$ and $v'$ lie on the same side, and the only vertex of this side in $N[u'_i]$ is $u'_i$ itself, so $N[u'_i]$ contains at most one of $v$ and $v'$. If $u'_i$ lies on the side of $u_i$, then $v$ and $v'$ differ from $u'_i$, and they cannot both be neighbors of $u'_i$, since they would then be two common neighbors of the distinct vertices $u_i$ and $u'_i$, contradicting \cref{lem:graph}(i).
\end{proof}

Consequently, distinct rows of $A_k$ give distinct concepts, and since the rows of $A_k$ are indexed by $\cX$,
\begin{equation}\label{eq:class-size}
|\cH_r|=|\cX|.
\end{equation}
From now on, we identify every concept of $\cH_r$ with its row, so that $f(x)=1$ if and only if $A_k(f,x)=\star$. \Cref{lem:sec3a-diagonals} also shows that, for every $f\in\cH_r$, the examples $(x,1)$ with $x\in P_f$ form a teaching set for $f$ in $\cH_r$ of at most $2k$ positive examples.

\paragraph{Departure levels.}
Fix a concept $f=(u_k,\ldots,u_1)\in\cH_r$. The \emph{departure level} of a point $x=(v_k,\ldots,v_1)$ with respect to $f$ is the largest level $j$ with $v_j\ne u_j$, or zero if there is no such level, and we say that $x$, and every example $(x,y)$, \emph{departs} at this level. The only point that departs at level zero is $(u_k,\ldots,u_1)$, at which $f$ takes the value one, since diagonal entries are $\star$. If $x$ departs at a level $j\ge1$, then $x$ agrees with $f$ above $j$, so $A_k(f,x)$ is an entry of $A_j$ by \eqref{eq:sec3a-descent}. Recall from \cref{sec:array} that every entry of $A_i$ is either $\star$ or a history whose birth level and letters are at most $i$. Hence, if $f(x)=0$, then $A_k(f,x)$ is a history whose birth level and letters are at most the departure level of $x$.

\paragraph{The idea of the lower bound.}
Let $T$ be a set of fewer than $k$ examples of $f$. As in \cref{sec:short}, we find another concept consistent with $T$ by moving a single home of $f$. At a level $i$ to be chosen, we replace the home $u_i$ by a vertex $v$ and keep the homes above $i$ fixed. We require that $v$ provide to $u_i$ the lower row of $f$ at level $i$ in the ordinary mode. Examples of $T$ that depart above $i$ are unaffected. Those departing below $i$ lie in the child $u_i$, where the new concept writes a switched copy of the lower row. The switch at level $i$ preserves every positive label but may turn the history of a negative example into $\star$. Examples departing at $i$ lie in other children, where the new concept is blank, and hence zero, unless their vertex at level $i$ lies in $N[v]$.

We need two conditions at level $i$. No positive example may depart at $i$, and some switch at level $i$ must preserve the histories of all negative examples departing below $i$. A count using \cref{lem:preservation} gives such a level. We then use the geometry of $G_i$ to choose a provider $v$ so that every example departing at $i$ has its level-$i$ vertex outside $N[v]$.

\paragraph{Short-list preservation.}
The choice of the level uses only one property of the mask: for every short list of histories, all but a few levels have a color whose switch preserves every history of the list. We show that a random mask has this property when a test at a query $(m,j,c)$ fails with a probability that decreases with the gap $j-m$.

\begin{lemma}[Short-list preservation]\label{lem:preservation}
Suppose that the values of the mask are independent, with
\[
\Pr\bigl\{\mu((m,j,c),y)=0\bigr\}=e^{-\nu(j-m)}
\]
for every query $(m,j,c)$ and every $y\in\F$. Then, with probability tending to one as $r\to\infty$, the following holds for every choice of the embedding, the hash and the polynomials. For every $s\le k$, all histories $\omega_1,\ldots,\omega_s$ and all points $x_1,\ldots,x_s\in\cX$, all but at most $s$ levels $j$ admit a color $c$ such that $\sigma_{j,c}(\omega_l;x_l)\ne\star$ for every $l$ for which the birth level and the letters of $\omega_l$ are below $j$.
\end{lemma}

\begin{proof}
Fix a history $\omega$ and a point $x\in\cX$. If $\omega$ is empty, no switch tests it. Otherwise let $m$ be the level of its last letter. A switch at a level $j>m$ makes a test precisely when $j$ lies in the batch of $m$. For all such $j$ and all colors $c$, the switch reads the mask at the same one or two field elements.

Appending $(j,c)$ provisionally adds the letter at $m$ to the retained word in the window of $m$ and makes no other change to this word. Thus the immediate test reads the mask at the query $(m,j,c)$ and the field element $\psi(K_x(m),R)$, where $R$ is the same for every such $j$ and $c$.

A delayed test is possible only if the letter at $m$ is alone in its batch in $\omega$. The provisional append then increases the number of dense batches in the window by one, whatever $j$ and $c$ are. Thus $\omega$ alone determines which earlier window $I$, if any, supplies the scalar $Y_x(I)$. Consequently, there is a set $B_{\omega,x}\subseteq\F$ of at most two elements, determined by $\omega$, $x$ and the tables other than the mask, such that for every level $j>m$ in the batch of $m$ and every color $c$,
\[
\sigma_{j,c}(\omega;x)=\star\quad\Longleftrightarrow\quad\mu\bigl((m,j,c),y\bigr)=1\ \text{for some}\ y\in B_{\omega,x}.
\]

We may therefore replace each nonempty history $\omega_l$ and its point $x_l$ by the pair $(m_l,B_l)$ consisting of its last level and the set $B_l=B_{\omega_l,x_l}$. Empty histories require no test. At level $j$ the indices that require a test are
\[
L_j=\{l:m_l<j\text{ and }m_l\text{ lies in the batch of }j\}.
\]
It suffices to show that, with probability tending to one, for every list of $s\le k$ such pairs, all but at most $s$ levels $j$ admit a color $c$ for which $\mu((m_l,j,c),y)=0$ for every $l\in L_j$ and $y\in B_l$. We prove this for arbitrary levels $m_l$ and sets $B_l\subseteq\F$ of size at most two.

Fix $s$, the levels $m_l$ and the sets $B_l$. At level $j$ the sum of the rates, counted with multiplicity, is $w(j)=\sum_{l\in L_j}|B_l|\,\nu(j-m_l)$. Since $\sum_{g=1}^{r-1}g^{-1/2}\le2\sqrt r$, we have
\[
\sum_{g=1}^{r-1}\nu(g)=\frac{\log r}{\sqrt r}\sum_{g=1}^{r-1}\frac{1}{\sqrt g}\le2\log r.
\]
The levels $j$ with $l\in L_j$ have distinct gaps $j-m_l<r$, and $|B_l|\le2$, so each index $l$ contributes at most $4\log r$ to $\sum_jw(j)$. Hence at most $s$ levels $j$ satisfy $w(j)>4\log r$. Now fix a level $j$ with $w(j)\le4\log r$ and a color $c$. The distinct entries among $\mu((m_l,j,c),y)$, $l\in L_j$, $y\in B_l$, are independent, and each of them is zero with probability $e^{-\nu(j-m_l)}$. Since $w(j)$ counts every such entry at least once, all of them are zero with probability at least $e^{-w(j)}\ge r^{-4}$. Entries at different colors belong to different queries and are therefore independent, so the probability that no color $c\in[M]$ makes all these entries zero is at most
\[
(1-r^{-4})^M\le\exp\bigl(-r^{-4}M\bigr)=e^{-r^8}.
\]
Finally, each pair $(m_l,B_l)$ has at most $k(|\F|+1)^2\le r^{515}$ possible values, and $j$ has $k$ values, so for large $r$ there are at most $r^{520k}$ choices of $s\le k$, of the pairs $(m_l,B_l)$ and of $j$. By the union bound, with probability at least $1-r^{520k}e^{-r^8}$, which tends to one since $k=r^2$, every level $j$ with $w(j)\le4\log r$ admits a suitable color, for all these choices at once. As at most $s$ levels have $w(j)>4\log r$, the property holds with this probability.
\end{proof}

Since the table tuple is admissible, it has the property of \cref{lem:preservation}, and this is the only property of the tables used in \cref{sec:td,sec:nctd}.

\paragraph{Good levels.}
Let $T\subseteq S_f$. A level $i$ is \emph{good} for $T$ if no positive example of $T$ departs at $i$, and some color $c$ satisfies $\sigma_{i,c}(A_k(f,x);x)\ne\star$ for every negative example $(x,0)\in T$ that departs below $i$; such a color is called \emph{preserving}. If $|T|\le k$, then
\begin{equation}\label{eq:good-levels}
\bigl|\{i\in[k]:i\text{ is not good for }T\}\bigr|\le|T|.
\end{equation}
Indeed, let $s$ be the number of negative examples in $T$. Each of the other $|T|-s$ examples is positive and rules out only its own departure level. If a negative example $(x,0)\in T$ departs below a level $i$, then $A_k(f,x)$ is a history whose birth level and letters are below $i$. Hence \cref{lem:preservation}, applied to the histories $A_k(f,x)$ and the points $x$ of the $s\le k$ negative examples $(x,0)\in T$, shows that all but at most $s$ levels admit a preserving color. Altogether, at most $(|T|-s)+s=|T|$ levels are not good for $T$.

\paragraph{Provider replacement.}
Let $T\subseteq S_f$ and $i\in[k]$, and put $u=u_i$. A neighbor $v$ of $u$ is \emph{forbidden} for $T$ if some example of $T$ that departs at $i$ has its vertex at level $i$ in the exterior $N[v]\setminus\{u\}$. As the exteriors at $u$ are pairwise disjoint (\cref{lem:graph}(i)), each example of $T$ makes at most one neighbor of $u$ forbidden, so at most $|T|$ neighbors of $u$ are forbidden for $T$. The next observation describes the concepts obtained from $f$ by moving its home at level $i$ to an ordinary provider $v$ of $(g,c)$ to $u$, where $g$ is the lower row of $f$ at level $i$ and $c$ is a color.

\begin{observation}[Provider replacement]\label{obs:replacement}
Let $f=(u_k,\ldots,u_1)\in\cH_r$ and $i\in[k]$, let $u=u_i$ and $g=(u_{i-1},\ldots,u_1)$ be the home and the lower row of $f$ at level $i$, and let $v$ be an ordinary provider of $(g,c)$ to $u$ for some color $c$. Let $f'\in\cH_r$ have home $v$ at level $i$ and the same homes as $f$ above $i$, with an arbitrary lower row at level $i$. Then $f'\ne f$, and every point $x\in\cX$ whose departure level with respect to $f$ is $j$ satisfies the following.
\begin{enumerate}[label=(\alph*)]
\item If $j>i$, then $A_k(f',x)=A_k(f,x)$.
\item If $j<i$, then $A_k(f',x)=\sigma_{i,c}(A_k(f,x);x)$.
\item If $j=i$ and the vertex of $x$ at level $i$ is not in $N[v]$, then $A_k(f',x)=\beta_i$, so that $f'(x)=0$.
\end{enumerate}
In particular, if $T\subseteq S_f$, the level $i$ is good for $T$, the color $c$ is preserving, and $v$ is not forbidden for $T$, then $f'$ is consistent with $T$.
\end{observation}

\begin{proof}
The rows $f$ and $f'$ have different homes at level $i$, so $f'\ne f$, since distinct rows give distinct concepts (\cref{lem:sec3a-diagonals}). Let $h'$ be the lower row of $f'$ at level $i$, and let $x=(w_k,\ldots,w_1)$ depart at $j$. Then $x$ agrees with both $f$ and $f'$ above the level $\max\{i,j\}$.

(a) Since $j>i$, both rows have the home $u_j$ at level $j$. By \eqref{eq:sec3a-descent}, $A_k(f,x)$ and $A_k(f',x)$ are the entries at the column $(w_j,\ldots,w_1)$ of two rows of $A_j$ with home $u_j$. Since $w_j\ne u_j$, the second and third cases of \eqref{eq:array} show that these entries do not depend on the lower rows, so they are equal.

(b) Since $j<i$, we have $w_i=u_i=u$. Put $x'=(w_{i-1},\ldots,w_1)$. By \eqref{eq:sec3a-descent} and the first case of \eqref{eq:array}, $A_k(f,x)=A_i((u,g),(u,x'))=A_{i-1}(g,x')$. Since $u\in N(v)$ and $v$ provides to $u$ a triple $(g,c,\alpha)$ with $\alpha$ ordinary, the second case of \eqref{eq:array} gives
\[
A_k(f',x)=A_i\bigl((v,h'),(u,x')\bigr)=\sigma_{i,c}\bigl(A_{i-1}(g,x');(u,x')\bigr)=\sigma_{i,c}\bigl(A_k(f,x);x\bigr).
\]
In the last step we used that a switch of level $i$ reads only the residues at the levels up to $i$, which are the same for $(u,x')$ and $x$.

(c) Since $w_i\notin N[v]$, \eqref{eq:sec3a-descent} and the third case of \eqref{eq:array} give $A_k(f',x)=A_i((v,h'),(w_i,\ldots,w_1))=\beta_i$.

For the last assertion, let $(x,y)\in T$ depart at $j$. If $j>i$, then $f'(x)=f(x)=y$ by (a). If $j<i$ and $y=1$, then $A_k(f,x)=\star$, which every switch fixes, so $f'(x)=1$ by (b). If $j<i$ and $y=0$, then $f'(x)=0$ by (b), since $c$ is preserving. Finally, let $j=i$. Then $y=0$, since $i$ is good for $T$. The vertex of $x$ at level $i$ differs from $u$, by the definition of the departure level, and it does not lie in $N[v]\setminus\{u\}$, since $v$ is not forbidden. Hence it is not in $N[v]$, and $f'(x)=0$ by (c).
\end{proof}

We can now prove the bounds on the teaching dimension and the recursive teaching dimension.

\begin{proof}[Proof of \cref{prop:td}]
We have seen after \cref{lem:sec3a-diagonals} that every $f\in\cH_r$ has a teaching set in $\cH_r$ of at most $2k$ positive examples. A teaching set for $f$ in $\cH_r$ is also a teaching set for $f$ in every subclass $\cG\subseteq\cH_r$ that contains $f$. Hence $\TD(f,\cG)\le2k$ for every such $\cG$, and $\RTD(\cH_r)\le2k$ by \eqref{eq:intro-rtd}.

For the lower bound, let $f\in\cH_r$, and let $T\subseteq S_f$ with $|T|<k$. By \eqref{eq:good-levels}, fewer than $k$ levels are not good for $T$, so some level $i$ is good for $T$. Let $c$ be a preserving color, and let $u$ and $g$ be the home and the lower row of $f$ at level $i$. By \cref{lem:graph}(iii), $u$ has at least $k$ ordinary providers of $(g,c)$, while fewer than $k$ neighbors of $u$ are forbidden for $T$. Hence some ordinary provider $v$ of $(g,c)$ to $u$ is not forbidden for $T$. Let $f'\in\cH_r$ have home $v$ at level $i$ and the same homes as $f$ above $i$. By \cref{obs:replacement}, $f'\ne f$ and $f'$ is consistent with $T$. Thus $T$ is not a teaching set for $f$, and $\TD(f,\cH_r)\ge k$. Finally, taking $\cG=\cH_r$ in \eqref{eq:intro-rtd} gives $\RTD(\cH_r)\ge\min_{f\in\cH_r}\TD(f,\cH_r)\ge k$.
\end{proof}

\subsection{Non-Clashing Teaching Dimension}\label{sec:nctd}

We now show that the non-clashing teaching dimension of $\cH_r$ is also of order $k$. We prove the lower bound for the average non-clashing teaching dimension, since this is the form needed for randomized stable compression in \cref{app:stable}.

\begin{theorem}\label{thm:nctd}
The class $\cH_r$ satisfies
\[
\NCTDavg(\cH_r)\ge\frac{(1-\varepsilon)k}{2}\qquad\text{and}\qquad\NCTDavg(\cH_r)\le\NCTD(\cH_r)\le\NCTDp(\cH_r)\le2k.
\]
\end{theorem}

\begin{proof}[Proof of the upper bounds in \cref{thm:nctd}]
By \eqref{eq:nctd-rtd}, $\NCTDavg(\cH_r)\le\NCTD(\cH_r)$, and $\NCTD(\cH_r)\le\NCTDp(\cH_r)$, since a non-clashing map with positive examples only is, in particular, a non-clashing map. For the last inequality, give every $f\in\cH_r$ a teaching set $T_f$ in $\cH_r$ of at most $2k$ positive examples, which exists by \cref{prop:td}. For distinct $f$ and $f'$, the concept $f'$ is not consistent with $T_f$, so $T_f$ contains an example on which $f$ and $f'$ disagree. Hence $f\mapsto T_f$ is a non-clashing map with positive examples only, and $\NCTDp(\cH_r)\le2k$.
\end{proof}

For the lower bound, we apply the provider replacement of \cref{sec:td} twice, in opposite directions, to two concepts whose homes at some level are adjacent. Let $f\mapsto T_f$ be a non-clashing map on $\cH_r$. By \eqref{eq:good-levels}, every set $T_f$ with at most $k$ examples has at least as many examples as there are levels that are not good for it. It therefore suffices to show that, at each level $i$, fewer than $(1+\varepsilon)|\cH_r|/2$ concepts $f$ satisfy $|T_f|\le k$ and have $i$ as a good level for $T_f$.

Fix a level $i$ and the homes above $i$. Consider the concepts $f$ with these homes and $|T_f|\le k$ for which $i$ is good for $T_f$. Suppose that many have a point as their home at level $i$ and many have a line. We find two such concepts $f$ and $f'$ with adjacent homes $u$ and $v$ at level $i$ for which \cref{obs:replacement} applies in both directions. Then $f'$ is consistent with $T_f$ and $f$ is consistent with $T_{f'}$, which a non-clashing map does not allow. Hence, for every level $i$ and every choice of the homes above $i$, such concepts are rare on at least one of the two sides. This is why the lower bound of \cref{thm:nctd} has the factor $1/2$.

We choose $uv$ among the reciprocal edges, and the next lemma shows that there are more of them than the examples of the sets $T_f$ can rule out. Its proof combines the mixing of the incidence graphs with the pairwise independence of the palette entries, and we give it at the end of this subsection.

\begin{lemma}[Reciprocal edges]\label{obs:reciprocal}
Let $i\in[k]$, and let $\mathcal{P}$ and $\mathcal{L}$ be sets of rows of $A_i$ whose homes are points and lines, respectively, each containing at least $\varepsilon|\cX_i|/2$ rows. Assign a color $c_{(u,g)}$ to every row $(u,g)\in\mathcal{P}\cup\mathcal{L}$. Call an edge $uv$ of $G_i$, with $u$ a point, \emph{reciprocal} if
\[
Z_v(\tau_u)=\bigl(g,c_{(u,g)},\alpha\bigr)\qquad\text{and}\qquad Z_u(\tau_v)=\bigl(h,c_{(v,h)},\alpha'\bigr)
\]
for some rows $(u,g)\in\mathcal{P}$ and $(v,h)\in\mathcal{L}$ and some ordinary mode symbols $\alpha$ and $\alpha'$; that is, $v$ is an ordinary provider of $(g,c_{(u,g)})$ to $u$, and $u$ is an ordinary provider of $(h,c_{(v,h)})$ to $v$. Then more than $k|\cX_i|$ edges of $G_i$ are reciprocal.
\end{lemma}

\paragraph{Local rows.}
Fix a level $i$. The \emph{higher home prefix} of a concept $f=(u_k,\ldots,u_1)$ at level $i$ is $(u_k,\ldots,u_{i+1})$. The map $f\mapsto(u_i,\ldots,u_1)$ is a bijection from the concepts with a given higher home prefix onto the rows of $A_i$. We call these rows the \emph{local rows} at level $i$, and we identify each such concept with its local row. Thus every higher home prefix has $|\cX_i|$ local rows, half of which have their home at level $i$ on the point side and half on the line side. Now let $\cG\subseteq\cH_r$, and let $f\mapsto T_f$ be a non-clashing map on $\cG$; the proof of \cref{thm:nctd} takes $\cG=\cH_r$, and other subclasses appear in \cref{app:dense}. We call a concept $f\in\cH_r$ \emph{active} if $f\in\cG$ and $|T_f|\le k$. The next lemma makes the argument sketched above precise.

\begin{lemma}\label{lem:sparse-good-side}
Let $i\in[k]$, and fix a higher home prefix at level $i$. On one of the two sides of $G_i$, fewer than $\varepsilon|\cX_i|/2$ of the local rows $f$ whose home at level $i$ lies on that side are active and have $i$ as a good level for $T_f$.
\end{lemma}

\begin{proof}
Suppose otherwise. Let $\mathcal{P}$ and $\mathcal{L}$ consist of the active local rows $f$ for which $i$ is good for $T_f$, on the point side and the line side, respectively. Each set has at least $\varepsilon|\cX_i|/2$ members. Give each $f\in\mathcal{P}\cup\mathcal{L}$ a preserving color $c_f$ for $T_f$ at level $i$. By \cref{obs:reciprocal}, more than $k|\cX_i|$ edges of $G_i$ are reciprocal. Each reciprocal edge $uv$, with $u$ a point, determines its two local rows $f=(u,g)\in\mathcal{P}$ and $f'=(v,h)\in\mathcal{L}$ uniquely. Indeed, $g$ and $h$ are the lower rows of $Z_v(\tau_u)$ and $Z_u(\tau_v)$, respectively.

If $v$ is forbidden for $T_f$, we can specify the edge by giving $f$ and $v$. For each $f$ there are at most $|T_f|\le k$ such neighbors $v$. The same count applies when $u$ is forbidden for $T_{f'}$. Hence at most $k|\mathcal{P}|+k|\mathcal{L}|\le k|\cX_i|$ reciprocal edges $uv$ have $v$ forbidden for $T_f$ or $u$ forbidden for $T_{f'}$, and some reciprocal edge has neither property.

Let $f=(u,g)$ and $f'=(v,h)$ be the local rows of this edge. Then $v$ is an ordinary provider of $(g,c_f)$ to $u$ that is not forbidden for $T_f$, the level $i$ is good for $T_f$, the color $c_f$ is preserving, and $f'$ has home $v$ at level $i$ and the same homes as $f$ above $i$. By \cref{obs:replacement}, $f'\ne f$ and $f'$ is consistent with $T_f$. In the same way, $f$ is consistent with $T_{f'}$. As $f$ and $f'$ are active, they are members of $\cG$, and neither $T_f$ nor $T_{f'}$ contains an example on which they disagree. This contradicts the non-clashing property.
\end{proof}

Counting, for every concept, the levels that are not good for its set now gives the lower bound.

\begin{proof}[Proof of the lower bound in \cref{thm:nctd}]
Let $f\mapsto T_f$ be a non-clashing map on $\cH_r$, and apply the definitions above with $\cG=\cH_r$. For every concept $f$, the size of $T_f$ is at least the number of levels $i$ such that $f$ is not active or $i$ is not good for $T_f$. For an active $f$ this is \eqref{eq:good-levels}, and an inactive $f$ has $|T_f|>k$. Now fix a level $i$. Grouping the concepts by their higher home prefix at level $i$ partitions $\cH_r$ into blocks of $|\cX_i|$ concepts. By \cref{lem:sparse-good-side}, in each block, fewer than $\varepsilon|\cX_i|/2$ concepts with their home at level $i$ on one side, and at most $|\cX_i|/2$ concepts with their home at level $i$ on the other side, are active and have $i$ as a good level for their sets. Hence fewer than $(1+\varepsilon)|\cH_r|/2$ concepts of $\cH_r$ are active and have $i$ as a good level for their sets. Summing over the $k$ levels, we get
\begin{align*}
\sum_{f\in\cH_r}|T_f|&\ge\sum_{i=1}^k\bigl|\{f\in\cH_r:f\text{ is not active or }i\text{ is not good for }T_f\}\bigr|\\
&>k|\cH_r|-\frac{(1+\varepsilon)k|\cH_r|}{2}=\frac{(1-\varepsilon)k|\cH_r|}{2}.
\end{align*}
Thus, for every non-clashing map on $\cH_r$, the sets $T_f$ have average size greater than $(1-\varepsilon)k/2$, which proves the lower bound.
\end{proof}

\paragraph{Ports and mixing.}
It remains to prove \cref{obs:reciprocal}. Fix a level $i$. A \emph{port} is a pair $(u,z)$ of a vertex $u$ of $G_i$ and a triple $z\in\Omega_i$; it is a \emph{point port} or a \emph{line port} according to the side of $u$. An edge $uv$ of $G_i$, with $u$ a point, \emph{joins} the ports
\[
\bigl(u,Z_v(\tau_u)\bigr)\qquad\text{and}\qquad\bigl(v,Z_u(\tau_v)\bigr),
\]
so that each end of the edge is paired with the triple that it receives from the other end. By \cref{lem:graph}(ii), every port $(u,z)$ is joined by exactly $R_i$ edges, namely the edges $uv$ with $Z_v(\tau_u)=z$. As there are $q_i^2Q_i$ point ports and $q_i^3=q_i^2Q_iR_i$ edges, the point port joined by a uniformly random edge is a uniformly random point port, and likewise for line ports. For a real function $F$ on point ports, we write $\mathbb{E}F$ and $\operatorname{Var}F$ for the mean and the variance of $F(u,z)$ at a uniformly random point port $(u,z)$, and similarly for functions on line ports.

In these terms, an edge is reciprocal exactly when its two ports lie in two given sets of ports, one defined by $\mathcal{P}$ and the other by $\mathcal{L}$. If the two ports joined by a random edge were independent, the fraction of reciprocal edges would be the product of the densities of these two sets. The next lemma shows that this is true up to a small error.

\begin{lemma}[Port mixing]\label{lem:port-mixing}
Let $uv$ be a uniformly random edge of $G_i$, with $u$ a point. For real functions $F$ on point ports and $G$ on line ports,
\[
\Bigl|\mathbb{E}\bigl[F(u,Z_v(\tau_u))\,G(v,Z_u(\tau_v))\bigr]-\mathbb{E}F\,\mathbb{E}G\Bigr|\le\Bigl(\frac{1}{\sqrt{q_0}}+\frac{q_0Q_i}{\sqrt{q_i}}\Bigr)\sqrt{\operatorname{Var}F\,\operatorname{Var}G}.
\]
\end{lemma}

We first use mixing in the incidence graph to compare a random edge with a uniformly random point and an independent uniformly random line. The ports of this pair may still depend on each other, since each vertex receives a triple from the other. We bound this dependence using the pairwise independence of palette entries given the tag. For the first step we use the following form of the expander mixing lemma for $G_i$. For real functions $\Phi$ on the points and $\Psi$ on the lines of $G_i$,
\begin{equation}\label{eq:incidence-mixing}
\Bigl|\sum_{u\sim v}\Phi(u)\Psi(v)-\frac{1}{q_i}\sum_u\Phi(u)\sum_v\Psi(v)\Bigr|\le\sqrt{q_i}\,\|\Phi\|_2\|\Psi\|_2,
\end{equation}
where $u\sim v$ ranges over the edges and $\|\cdot\|_2$ is the Euclidean norm. To see this, put $d(v)=\sum_{u\in N(v)}\Phi(u)$ for every line $v$, and $\bar d=q_i^{-1}\sum_u\Phi(u)$. Every point lies on $q_i$ lines, and by the proof of \cref{lem:graph}(i), two distinct points $(s,t)$ and $(s',t')$ lie on exactly one common line if $s\ne s'$ and on none if $s=s'$. Expanding $d(v)^2$ and counting, for every pair of points, the lines through both of them, we get
\[
\sum_vd(v)=q_i^2\bar d,\qquad\sum_vd(v)^2=q_i\|\Phi\|_2^2+q_i^2\bar d^{\,2}-\sum_{s\in\F_{q_i}}\Bigl(\sum_{t\in\F_{q_i}}\Phi(s,t)\Bigr)^2.
\]
As there are $q_i^2$ lines, it follows that $\sum_v(d(v)-\bar d)^2=\sum_vd(v)^2-q_i^2\bar d^{\,2}\le q_i\|\Phi\|_2^2$. The left side of \eqref{eq:incidence-mixing} equals $|\sum_v\Psi(v)(d(v)-\bar d)|$, and the Cauchy--Schwarz inequality proves \eqref{eq:incidence-mixing}.

For the second step, we need two facts about pairwise independence. The first concerns the palettes.

\begin{observation}\label{obs:sec3a-palette}
Let $U$ be a uniformly random vertex of $G_i$ on a fixed side. Then $\tau_U$ is uniform in $\F_{q_0}$, and conditionally on $\tau_U$, the entries $Z_U(\tau)$, $\tau\in\F_{q_0}$, are pairwise independent and uniform in $\Omega_i$.
\end{observation}

\begin{proof}
Let $(s,t)$ be the coordinates of $U$. Since $\phi_i$ is $\F_{q_0}$-linear and is the identity on $\F_{q_0}$, we have $\F_{q_i}=\F_{q_0}\oplus\ker\phi_i$, and we write $s=\phi_i(s)+w$ with $w\in\ker\phi_i$. Then $\phi_i(s)$, $w$ and $t$ are independent and uniform in $\F_{q_0}$, $\ker\phi_i$ and $\F_{q_i}$, respectively. Thus $\tau_U=\phi_i(s)+1$ is uniform, and conditionally on $\tau_U$, the elements $w$ and $t$ are still independent and uniform. Each entry $Z_U(\tau)=\pi_i(s\tau+t)$ is uniform even conditionally on $\tau_U$ and $w$, since $s\tau+t$ is then uniform in $\F_{q_i}$, and $\pi_i$ is linear and surjective. For $\tau\ne\tau'$, the difference
\[
Z_U(\tau)-Z_U(\tau')=\pi_i\bigl((\tau-\tau')s\bigr)=\pi_i\bigl((\tau-\tau')w\bigr)
\]
depends only on $w$, because $(\tau-\tau')\phi_i(s)\in\F_{q_0}$ and $\pi_i$ vanishes on $\F_{q_0}$. This difference is uniform in $\Omega_i$, since multiplication by $\tau-\tau'\ne0$ maps $\ker\phi_i$ onto itself, and $\pi_i(\ker\phi_i)=\pi_i(\F_{q_i})=\Omega_i$. Conditionally on $\tau_U$, the entry $Z_U(\tau)$ is uniform and independent of $w$, hence of this difference, which is uniform as well. Therefore, conditionally on $\tau_U$, the pair $(Z_U(\tau),Z_U(\tau)-Z_U(\tau'))$ is uniform in $\Omega_i^2$, and so is the pair $(Z_U(\tau),Z_U(\tau'))$.
\end{proof}

The second fact is a form of Bessel's inequality. For pairwise independent variables $\chi_\ell$, mean-zero functions of different variables are orthogonal, and $\mathbb{E}[\zeta\mid\chi_\ell]$ is the orthogonal projection of $\zeta$ onto the functions of $\chi_\ell$.

\begin{fact}\label{fact:sec3a-pairwise}
Let $\chi_1,\ldots,\chi_n$ be pairwise independent random variables, and let $\zeta$ be a real random variable with mean zero, all defined on a common finite probability space. Then
\[
\sum_{\ell=1}^n\mathbb{E}\bigl(\mathbb{E}[\zeta\mid\chi_\ell]\bigr)^2\le\mathbb{E}\zeta^2.
\]
\end{fact}

\begin{proof}
Put $\zeta_\ell=\mathbb{E}[\zeta\mid\chi_\ell]$. These variables have mean zero, they are pairwise independent, since $\zeta_\ell$ is a function of $\chi_\ell$, and $\mathbb{E}[\zeta\zeta_\ell]=\mathbb{E}\zeta_\ell^2$. Hence the cross terms of $(\sum_\ell\zeta_\ell)^2$ have mean zero, and by the Cauchy--Schwarz inequality,
\[
\mathbb{E}\Bigl(\sum_\ell\zeta_\ell\Bigr)^2=\sum_\ell\mathbb{E}\zeta_\ell^2=\mathbb{E}\Bigl[\zeta\sum_\ell\zeta_\ell\Bigr]\le\sqrt{\mathbb{E}\zeta^2}\,\sqrt{\mathbb{E}\Bigl(\sum_\ell\zeta_\ell\Bigr)^2},
\]
and therefore $\sum_\ell\mathbb{E}\zeta_\ell^2=\mathbb{E}(\sum_\ell\zeta_\ell)^2\le\mathbb{E}\zeta^2$.
\end{proof}

We can now bound, for a uniformly random point $U$ and an independent uniformly random line $V$, the correlation between the ports $(U,Z_V(\tau_U))$ and $(V,Z_U(\tau_V))$, which an edge $UV$ would join.

\begin{lemma}[Crossed palettes]\label{lem:crossed-palette}
Let $U$ be a uniformly random point and $V$ an independent uniformly random line of $G_i$. For real functions $F$ on point ports and $G$ on line ports,
\[
\Bigl|\mathbb{E}\bigl[F(U,Z_V(\tau_U))\,G(V,Z_U(\tau_V))\bigr]-\mathbb{E}F\,\mathbb{E}G\Bigr|\le\frac{1}{\sqrt{q_0}}\sqrt{\operatorname{Var}F\,\operatorname{Var}G}.
\]
\end{lemma}

\begin{proof}
Since $V$ is independent of $U$, and each palette entry of $V$ is uniform conditionally on $\tau_V$ (\cref{obs:sec3a-palette}), the entry $Z_V(\tau_U)$ is uniform in $\Omega_i$ conditionally on $U$. Hence $(U,Z_V(\tau_U))$ is a uniformly random point port, and in the same way $(V,Z_U(\tau_V))$ is a uniformly random line port. Replacing $F$ by $F-\mathbb{E}F$ and $G$ by $G-\mathbb{E}G$ therefore changes neither side of the inequality, and we may assume that $\mathbb{E}F=\mathbb{E}G=0$.

We compute the conditional expectation of $G(V,Z_U(\tau_V))$ given the point port $(U,Z_V(\tau_U))$. For this, we split $G$ into a part that depends on the line only through its tag and a remainder whose conditional mean given the tag is zero. For $\tau'\in\F_{q_0}$ and $z'\in\Omega_i$, let $\bar G(\tau',z')=\mathbb{E}[G(V,z')\mid\tau_V=\tau']$, and let $\tilde G(V,z')=G(V,z')-\bar G(\tau_V,z')$. Then $\mathbb{E}[\tilde G(V,z')\mid\tau_V]=0$ for every $z'$, so at a uniformly random line port the two parts are orthogonal, and $\mathbb{E}G^2=\mathbb{E}\bar G^2+\mathbb{E}\tilde G^2$.

Now fix a point $u$ and a triple $z$, and condition on $U=u$ and $Z_V(\tau_u)=z$. Since $\Pr\{Z_V(\tau_u)=z\mid\tau_V\}=1/Q_i$, the tag $\tau_V$ is still uniform under this conditioning. Hence the conditional expectation of $G(V,Z_u(\tau_V))$ equals $\Gamma_0(u)+\Gamma_1(u,z)$, where
\[
\Gamma_0(u)=\frac{1}{q_0}\sum_{\tau'}\bar G\bigl(\tau',Z_u(\tau')\bigr),\qquad
\Gamma_1(u,z)=\frac{1}{q_0}\sum_{\tau'}\mathbb{E}\bigl[\tilde G(V,Z_u(\tau'))\bigm|\tau_V=\tau',\,Z_V(\tau_u)=z\bigr].
\]
Consequently, the expectation in the lemma equals $\mathbb{E}[F(U,z)(\Gamma_0(U)+\Gamma_1(U,z))]$ at a uniformly random point port $(U,z)$. By the Cauchy--Schwarz inequality, it suffices to show that $\mathbb{E}(\Gamma_0+\Gamma_1)^2\le\mathbb{E}G^2/q_0$ at such a port. We bound $\mathbb{E}\Gamma_0^2$ and $\mathbb{E}\Gamma_1^2$ separately.

By \cref{obs:sec3a-palette}, conditionally on $\tau_U$, the terms $\bar G(\tau',Z_U(\tau'))$ of $\Gamma_0(U)$ are pairwise independent, and each of them is distributed as $\bar G(\tau',z')$ for a uniform $z'\in\Omega_i$. As the variance of a sum of pairwise independent terms is the sum of their variances,
\[
\mathbb{E}\bigl[\Gamma_0(U)^2\bigm|\tau_U\bigr]=\frac{1}{q_0^2}\sum_{\tau'}\operatorname{Var}_{z'}\bar G(\tau',z')+\frac{1}{q_0^2}\Bigl(\sum_{\tau'}\mathbb{E}_{z'}\bar G(\tau',z')\Bigr)^2,
\]
where $z'$ is uniform in $\Omega_i$. The last sum equals $q_0\mathbb{E}G=0$, since $\tau_V$ is uniform. Bounding each variance by the corresponding second moment, we get $\mathbb{E}\Gamma_0^2\le q_0^{-2}\sum_{\tau'}\mathbb{E}_{z'}\bar G(\tau',z')^2=\mathbb{E}\bar G^2/q_0$.

For $\Gamma_1$, we apply Jensen's inequality to the average over the line tag, obtaining
\[
\Gamma_1(u,z)^2\le \frac{1}{q_0}\sum_{\tau'}\bigl(\mathbb{E}[\tilde G(V,Z_u(\tau'))\mid\tau_V=\tau',\,Z_V(\tau_u)=z]\bigr)^2.
\]
Now let $(U,z)$ be a uniformly random point port. For each fixed $\tau'$, the point tag $\tau_U$, the entry $Z_U(\tau')$ and the received triple $z$ are independent and uniform by \cref{obs:sec3a-palette}. Writing $\tau$ and $z'$ for the first two of these variables, we obtain
\[
\mathbb{E}\Gamma_1^2\le\frac{1}{q_0}\sum_{\tau'}\mathbb{E}_{z'}\Bigl[\frac{1}{q_0}\sum_{\tau}\mathbb{E}_{z}\bigl(\mathbb{E}[\tilde G(V,z')\mid\tau_V=\tau',\,Z_V(\tau)=z]\bigr)^2\Bigr],
\]
where $z$ and $z'$ are independent and uniform in $\Omega_i$.

To bound the expression in brackets, fix $\tau'$ and $z'$ and condition on $\tau_V=\tau'$. Then $\tilde G(V,z')$ has mean zero, the entries $Z_V(\tau)$, $\tau\in\F_{q_0}$, are pairwise independent and uniform, and the average over $z$ in the brackets is the second moment of $\mathbb{E}[\tilde G(V,z')\mid Z_V(\tau)]$. Hence \cref{fact:sec3a-pairwise} bounds the sum over $\tau$ in the brackets by $\mathbb{E}[\tilde G(V,z')^2\mid\tau_V=\tau']$. Averaging over $\tau'$ and $z'$ gives $\mathbb{E}\Gamma_1^2\le\mathbb{E}\tilde G^2/q_0$.

Finally, for every point $u$, the average of $\Gamma_1(u,z)$ over $z\in\Omega_i$ is zero, because $Z_V(\tau_u)$ is uniform conditionally on $\tau_V$ and $\mathbb{E}[\tilde G(V,z')\mid\tau_V]=0$ for every $z'$. As $\Gamma_0$ does not depend on $z$, the functions $\Gamma_0$ and $\Gamma_1$ are orthogonal, and
\[
\mathbb{E}(\Gamma_0+\Gamma_1)^2=\mathbb{E}\Gamma_0^2+\mathbb{E}\Gamma_1^2\le\frac{\mathbb{E}\bar G^2+\mathbb{E}\tilde G^2}{q_0}=\frac{\mathbb{E}G^2}{q_0}.
\]
This finishes the proof.
\end{proof}

\begin{proof}[Proof of \cref{lem:port-mixing}]
Each port of a uniformly random edge is uniform on its own side. Thus, as in the proof of \cref{lem:crossed-palette}, we may assume that $\mathbb{E}F=\mathbb{E}G=0$. Let $U$ be a uniformly random point and $V$ an independent uniformly random line. By \cref{lem:crossed-palette}, it suffices to show that
\[
\Bigl|\mathbb{E}\bigl[F(u,Z_v(\tau_u))\,G(v,Z_u(\tau_v))\bigr]-\mathbb{E}\bigl[F(U,Z_V(\tau_U))\,G(V,Z_U(\tau_V))\bigr]\Bigr|\le\frac{q_0Q_i}{\sqrt{q_i}}\sqrt{\mathbb{E}F^2\,\mathbb{E}G^2}.
\]
To apply the incidence bound, we separate the dependence on the point from that on the line by fixing the two tags and the triples that the vertices provide to each other. For a quadruple $\varrho=(\tau,\tau',z,z')$ with $\tau,\tau'\in\F_{q_0}$ and $z,z'\in\Omega_i$, define functions on the points and on the lines of $G_i$ by
\[
\Phi_\varrho(u)=\mathbf{1}\{\tau_u=\tau,\ Z_u(\tau')=z'\}\,F(u,z),\qquad
\Psi_\varrho(v)=\mathbf{1}\{\tau_v=\tau',\ Z_v(\tau)=z\}\,G(v,z').
\]
For a point $u$ and a line $v$, the product $\Phi_\varrho(u)\Psi_\varrho(v)$ vanishes unless $\varrho=(\tau_u,\tau_v,Z_v(\tau_u),Z_u(\tau_v))$, and for this $\varrho$ it equals $F(u,Z_v(\tau_u))\,G(v,Z_u(\tau_v))$. The first expectation above is the sum of this product over the $q_i^3$ edges, divided by $q_i^3$, and the second is its sum over all $q_i^4$ pairs of a point and a line, divided by $q_i^4$. Summing \eqref{eq:incidence-mixing} over all quadruples $\varrho$ and dividing by $q_i^3$, we find that the left side above is at most $q_i^{-5/2}\sum_\varrho\|\Phi_\varrho\|_2\|\Psi_\varrho\|_2$. Moreover, for a point $u$, a tag $\tau'$ and a triple $z$, exactly one pair $(\tau,z')$, namely $(\tau_u,Z_u(\tau'))$, satisfies the indicator in $\Phi_\varrho(u)$, so
\[
\sum_\varrho\|\Phi_\varrho\|_2^2=\sum_u\sum_{\tau'}\sum_zF(u,z)^2=q_0q_i^2Q_i\,\mathbb{E}F^2,
\]
and similarly $\sum_\varrho\|\Psi_\varrho\|_2^2=q_0q_i^2Q_i\,\mathbb{E}G^2$. By the Cauchy--Schwarz inequality, the left side above is at most
\[
q_i^{-5/2}\,q_0q_i^2Q_i\sqrt{\mathbb{E}F^2\,\mathbb{E}G^2}=\frac{q_0Q_i}{\sqrt{q_i}}\sqrt{\mathbb{E}F^2\,\mathbb{E}G^2},
\]
as required.
\end{proof}

The parameters make the coefficient in \cref{lem:port-mixing} small and the number of edges of $G_i$ large: at every level $i$,
\begin{equation}\label{eq:graph-parameters}
\frac{q_0Q_i}{\sqrt{q_i}}\le\frac{\varepsilon}{8M},\qquad\frac{q_i\varepsilon^2}{8M^2}>2k|\cX_{i-1}|.
\end{equation}
Indeed, $q_i\ge C_i^4$, and $C_i=128kq_0MQ_i/\varepsilon$ is at least $q_0Q_i$ and at least $8M/\varepsilon$, so $\sqrt{q_i}\ge C_i^2\ge8Mq_0Q_i/\varepsilon$. Moreover, $Q_i\ge|\cX_{i-1}|$ and $q_0=64M^2/\varepsilon^2$, so $q_i\ge C_i\ge128kq_0|\cX_{i-1}|>16kM^2|\cX_{i-1}|/\varepsilon^2$. Since also $1/\sqrt{q_0}=\varepsilon/(8M)$, the coefficient in \cref{lem:port-mixing} is at most $\varepsilon/(4M)$.

\begin{proof}[Proof of \cref{obs:reciprocal}]
Let $F(u,z)=1$ if $z=(g,c_{(u,g)},\alpha)$ for a row $(u,g)\in\mathcal{P}$ and an ordinary mode symbol $\alpha$, and let $F(u,z)=0$ otherwise. Define $G$ on line ports from $\mathcal{L}$ in the same way. An edge $uv$, with $u$ a point, is reciprocal exactly when $F(u,Z_v(\tau_u))\,G(v,Z_u(\tau_v))=1$. At a uniformly random point port $(u,(g,c,\alpha))$, the row $(u,g)$ is uniform among the $|\cX_i|/2$ rows of $A_i$ whose homes are points, and $c$ and $\alpha$ are uniform and independent of this row. Hence $\mathbb{E}F$ is the product of the probability $2|\mathcal{P}|/|\cX_i|\ge\varepsilon$ that $(u,g)\in\mathcal{P}$, the probability $1/M$ that $c=c_{(u,g)}$, and the fraction of ordinary mode symbols, which is at least $1/2$. Thus $\mathbb{E}F\ge\varepsilon/(2M)$, and in the same way $\mathbb{E}G\ge\varepsilon/(2M)$. As $F$ and $G$ take values in $\{0,1\}$, we have $\operatorname{Var}F\le\mathbb{E}F$ and $\operatorname{Var}G\le\mathbb{E}G$. By \cref{lem:port-mixing} and \eqref{eq:graph-parameters}, the fraction of reciprocal edges is therefore at least
\[
\mathbb{E}F\,\mathbb{E}G-\frac{\varepsilon}{4M}\sqrt{\mathbb{E}F\,\mathbb{E}G}\ge\frac{\mathbb{E}F\,\mathbb{E}G}{2}\ge\frac{\varepsilon^2}{8M^2},
\]
where both inequalities use $\sqrt{\mathbb{E}F\,\mathbb{E}G}\ge\varepsilon/(2M)$. Since $G_i$ has $q_i^3$ edges and $|\cX_i|=2q_i^2|\cX_{i-1}|$, the second inequality of \eqref{eq:graph-parameters} shows that more than $q_i^2\cdot2k|\cX_{i-1}|=k|\cX_i|$ edges are reciprocal.
\end{proof}

\subsection{VC Dimension}\label{sec:vc}

Every concept of $\cH_r$ needs at least $k=r^2$ examples to be taught (\cref{prop:td}). We now show that the VC dimension of $\cH_r$ is nevertheless only $O(r)$. The proof is a compression argument. From $O(r)$ examples of a sample and $O(r)$ bits, one can recover a function that agrees with the whole sample, and a class whose samples can be compressed in this way cannot shatter many points.

\begin{theorem}[A short labeled compression scheme]\label{thm:record}
There is a universal constant $C_V$ such that, for every admissible tuple, the class $\cH_r$ has a labeled compression scheme that retains at most $C_Vr$ examples and uses at most $C_Vr$ auxiliary bits. Consequently, there is a universal constant $C_*$ such that $\VC(\cH_r)<C_*r$.
\end{theorem}

For a sample $S$, the examples retained from $S$ and the auxiliary bits form the \emph{record} of $S$, and we call the reconstruction function the \emph{decoder}; the decoder knows the tables.

The second assertion of \cref{thm:record} follows from the first by counting records, and we derive it first. We recall the Sauer--Shelah lemma \cite{Sau72,She72}, together with the standard estimate of its right-hand side: for every class $\cH$ and every finite set $Y$ with $|Y|\ge d=\VC(\cH)\ge1$,
\begin{equation}\label{eq:sauer}
\bigl|\{h|_Y:h\in\cH\}\bigr|\le\sum_{j=0}^{d}\binom{|Y|}{j}\le\Bigl(\frac{e|Y|}{d}\Bigr)^{d}.
\end{equation}
For the second inequality, multiply the $j$-th term of the sum by $(d/|Y|)^{j-d}\ge1$ and extend the sum to all $j$; this gives at most $(|Y|/d)^d(1+d/|Y|)^{|Y|}\le(e|Y|/d)^d$.

\begin{proof}[Proof of the second assertion of \cref{thm:record}]
Choose a positive integer $C_V$ large enough for the two bounds on the record in \cref{sec:vc-record}, and put $s=C_Vr$. Let $Y$ be a set of $m$ points shattered by $\cH_r$. Every labeling of $Y$ agrees with a concept of $\cH_r$, so it is a sample, and distinct labelings have distinct records, since the function reconstructed from a record agrees with at most one of them. The record of a labeling consists of $j\le s$ examples at points of $Y$, which can be chosen in $\binom mj2^j$ ways, and a string of at most $C_Vr$ bits, of which there are fewer than $2^{C_Vr+1}$. Hence, if $m\ge s$, bounding $2^j$ by $2^s$ and using the second inequality of \eqref{eq:sauer}, with $|Y|=m$ and with $s$ in place of $d$, we get
\[
2^m\le2^{C_Vr+1}\sum_{j=0}^{s}\binom mj2^j\le2^{C_Vr+1}\Bigl(\frac{2em}{s}\Bigr)^{s}.
\]
For $m=16s$, the right-hand side is $2^{s+1}(32e)^s<2^{16s}$, a contradiction. Thus $\VC(\cH_r)<C_*r$ with $C_*=16C_V$.
\end{proof}

It remains to construct the record. The difficulty is to describe the effect of a long sequence of switches on the sample. We use the examples with label zero to restrict the choice of letters in the path. For each letter that we leave unspecified, we will still be able to tell, at each sampled point, whether any test involving it fails.

\paragraph{An outline of the record.}
Let $S$ be a sample, and let $f$ be a row whose concept is consistent with $S$. We follow the sampled points down the recursive array. At level $i$, the current row of $A_i$ repeats its lower row in its home child and writes switched copies in its outgoing children, by \eqref{eq:array}. If the home child contains sampled points, we move into it. Otherwise, if exactly one outgoing child contains sampled points, we move into this child and pass through a switch. In all other cases we stop.

Consider a sampled point that leaves the path at level $i$. Its \emph{start} is the entry of the current row at that point. To recover its label, we work back up the path, applying just the switches at levels above $i$, in increasing order. A few examples and bits determine the nodes of the path and the starts at the level where it stops (\cref{lem:interface}). Every other start, and every label of $S$, is then determined by the switches of the path, whose letters form the word $P$ of the path. This word may have up to $k=r^2$ letters, and writing it down would take order $r^2\log r$ bits. To recover the labels, however, the decoder need not determine all of $P$ or identify which switch, if any, turned a given history into $\star$.

An example with label zero restricts $P$, since every switch above its departure level must have preserved its history. We scan the examples with label zero in order of increasing departure level, retaining the first example of each new key until we have $p=10^4r$ distinct keys or run out of examples. We call the retained examples the \emph{zero representatives}. If fewer than $p$ distinct keys occur among the examples with label zero, the representatives, together with one bit for each level at which one of them leaves the path, determine every label. Indeed, two sampled points that leave the path at the same level with the same key have the same label, and points that leave it at different levels have different keys.

Suppose now that we have $p$ representatives, and let $b$ be the highest of their departure levels. The scan has already accounted for all zeros below $b$. Above $b$, every switch must preserve all $p$ histories. Their keys are distinct through every such level (\cref{sec:vc-path}), so no whitelist can contain them all. Thus all these switches are ordinary. How much of $P$ does their action on the representatives tell us?

Consider first a batch with at least two letters of $P$ above $b$, a \emph{dense} batch. Each letter except the last enters the retained word as soon as the next letter of the batch is appended. The immediate test at this next letter reads the hash at the resulting prefix. We need only the retained letters above $b$. These form a suffix in the window containing $b$ and the entire retained word in each later window. For a random hash, at most $2^{p+o(r)}$ such sequences in all survive the immediate tests on the $p$ representatives (\cref{lem:retained}).

The last letter of each dense batch never enters the retained word. For windows after the one containing $b$, we recover these letters by working backwards. The dense batches of the later windows tell us which queries read the scalar of the current window. For fixed queries and positions of the dense batches, the random window polynomials leave at most $2^W$ choices for the last letters, provided enough queries read the scalar (\cref{lem:vectors}). Thus $W$ bits suffice for such a window. The windows with too few queries have so few dense batches between them that we can write their last letters explicitly (\cref{prop:dense}).

Both arguments rely on each query failing on a sufficiently large fraction of the field (\cref{lem:coverage}). With $r$ further bits marking the batches with a single letter of $P$ above $b$, we obtain the \emph{dense record} of $p+2r+o(r)$ bits (\cref{prop:dense}). It gives all letters above $b$ in the window containing $b$. In later windows it leaves just one kind of letter unspecified, namely a letter alone in its batch.

Such a letter is also alone in its batch in the history of every representative. It enters no test on these histories, so the requirement that they survive puts no restriction on the letter. An unspecified letter acts only on points that leave the path below it. Even then, it enters the tests only if the point leaves in the same batch. In that case it can affect at most two tests at its own query and the scalar of its window. At most one example in each such batch, the order witness, lets the decoder tell whether the letter acts on a given sampled point.

For a random embedding and mask, a few failed tests leave a short list of candidates for the letter (\cref{lem:positive-candidates}). We can therefore retain $O(r)$ further examples with label one, called the local examples, that tell us for each sampled point whether any test involving an unspecified letter fails (\cref{lem:positive-local}). This suffices to recover the labels without recovering the letters themselves. The resulting scheme need not be proper. In \cref{app:stable} we refine the record to obtain a proper scheme.

We first describe the path and the starts (\cref{sec:vc-path}). We then prove the estimates on random tables needed for the dense record (\cref{sec:vc-coverage,sec:vc-retained,sec:vc-final}) and assemble it in \cref{sec:vc-dense}. \Cref{sec:vc-candidates} treats the singleton letters, and \cref{sec:vc-record} puts the parts of the record together. The estimates are among the conditions of admissibility, so the same tables work for every sample. Finally, \cref{sec:vc-prescribe} adds a cube to $\cH_r$ to reach VC dimension exactly $d$, and proves \cref{thm:main}.

\subsubsection{Sample Paths and the Copy Interface}\label{sec:vc-path}

Recall from \cref{sec:td} that we write a point of $\cX$ as the sequence $(v_k,\ldots,v_1)$ of its vertices. For $0\le i\le k$, a \emph{node} at level $i$ is the set of points with prescribed vertices $v_k,\ldots,v_{i+1}$; we identify it with $\cX_i$ through the remaining coordinates. For $i\ge1$, a node at level $i$ is the union of its children $\{v\}\times\cX_{i-1}$, $v\in V(G_i)$, which are nodes at level $i-1$. As in \cref{sec:nctd}, the rows of $A_i$ are the local rows at level $i$.

Let $S$ be a nonempty sample and $f$ any row of $A_k$. We call the points $x$ with $(x,y)\in S$ the \emph{locations} of $S$. The \emph{sample path} of $S$ and $f$ is a sequence of nodes, one at each level from $k$ down to some level $t$, each with a local row. It starts with the node $\cX$ and the local row $f$. Suppose that it has reached a node at level $i\ge1$ with the local row $(u,h)$, and call a child of this node \emph{occupied} if it contains a location of $S$.
\begin{itemize}
\item If the home child $u$ is occupied, the path moves to it, with the local row $h$. This is a \emph{home step}.
\item Otherwise, if exactly one outgoing child $v\in N(u)$ is occupied, the path moves to it, with the local row $g_u(\tau_v)$, and it records the switch $\sigma^{\alpha_u(\tau_v)}_{i,c_u(\tau_v)}$. This is a \emph{switched step}.
\end{itemize}
In all other cases, and at level zero, the path stops. The level $t$ at which it stops is the \emph{terminal level}, and the node reached there is the \emph{terminal node}. The \emph{word} $P$ of the path consists of the letters $(i,c_u(\tau_v))$ of the recorded switches, in increasing order of level.

For $i>t$, the points of the node of the path at level $i$ that lie outside the child followed at level $i$ \emph{depart} at level $i$, and the points of the terminal node depart at level $t$. Thus every point of $\cX$ departs at exactly one level. These departure levels are taken along the path, which leaves the homes of $f$ at switched steps, so they may differ from the departure levels with respect to $f$ of \cref{sec:td}.

The \emph{departure group} $S_i$ is the set of locations of $S$ that depart at level $i$. The \emph{start} of a point $(v_k,\ldots,v_1)$ that departs at level $i$ is the entry of the local row at level $i$ at the column $(v_i,\ldots,v_1)$, and the \emph{step bit} at a level $i>t$ tells whether the step at level $i$ is a home step or a switched step.

By \eqref{eq:array}, in the child followed at level $i$, the entries of the local row at level $i$ are those of the local row at level $i-1$ after a home step, and they are obtained from them by the recorded switch after a switched step. Hence, by induction on the level, the entry of $f$ at a point that departs at level $i$ is obtained from its start by applying the switches recorded above level $i$, in increasing order of level, with the point supplying the residues. The path depends on $S$ only through its locations. If $f$ is consistent with $S$, the start of every location with label zero is a history, since switches fix $\star$.

The record uses four properties of the path, which we collect in the next lemma. Apart from the definition of the switches, they rest on three features of the construction: home and outgoing children lie on opposite sides of $G_i$, the tag of a child selects the copy written there, and two vertices on the same side have at most one common neighbor.

\begin{lemma}[The copy interface]\label{lem:interface}
Let $S$ be a nonempty sample, let $f$ be a row of $A_k$ whose concept is consistent with $S$, and consider the sample path of $S$ and $f$, with terminal level $t$. Let $z$ be a location of $S$ in the terminal node.
\begin{enumerate}[label=(\roman*)]
\item Let $f'$ be a row of $A_i$, and let $x,y\in\cX_i$ be columns at which the entries of $f'$ are histories with equal keys through level $i$. Then these histories are equal.
\item The level $t$ and the point $z$ determine the nodes of the path, and hence the departure level of every point of $\cX$. For $i>t$, the point $z$ and the step bit at level $i$ determine the starts of the points of $S_i$; after a switched step, they all equal $\beta_i$. The starts of the points of $S_t$ are determined by $t$, $z$, a flag for the reason of the stop and, if the path stops because at least two outgoing children are occupied, two locations of $S$ in distinct such children.
\item Let $x\in S_i$ and $y\in S_j$ have histories as starts. If $i=j$ and the keys of these histories through level $k$ are equal, then $x$ and $y$ have the same label. If $i<j$, then their keys through every level $m\ge j$ are different.
\item The start of every point of $S_i$ is $\star$, $\beta_i$, or a history whose last letter has level $i$.
\end{enumerate}
\end{lemma}

\begin{proof}
(i) We use induction on $i$. For $i=0$ there is nothing to prove, since the only entry of $A_0$ is $\star$. Let $i\ge1$, write $f'=(u,h)$, $x=(v,x')$ and $y=(v',y')$, and let $a$ be the common birth level of the two histories, which is the first entry of their keys. If $a=i$, both histories are $\beta_i$, as their letters would have levels in the empty interval $(a,i]$. Let $a<i$. Then neither $x$ nor $y$ lies in a blank child, where the entry is $\beta_i$. The keys contain the residues $\gamma_i(x)=\gamma_i(y)$, so $v$ and $v'$ lie on the same side and have the same tag. Since the neighbors of $u$ lie on the side opposite to $u$, either $v=v'=u$ or $v,v'\in N(u)$. In the first case, the two entries are $A_{i-1}(h,x')$ and $A_{i-1}(h,y')$. In the second case, $\tau_v=\tau_{v'}$, so the palette of $u$ prescribes the same triple $(g,c,\alpha)$ in both children, and the entries are $\sigma^{\alpha}_{i,c}(A_{i-1}(g,x');x)$ and $\sigma^{\alpha}_{i,c}(A_{i-1}(g,y');y)$, whose inputs are histories, since switches fix $\star$. In both cases, the two entries of $A_{i-1}$ involved are histories born at $a$, as switches do not change birth levels, and their keys through level $i-1$ are prefixes of the equal keys through level $i$. By induction, they are equal, which settles the first case. In the second case, it remains to note that the switch reads the point only through keys of its input through levels at most $i$, since the hash, the polynomials and the whitelists are evaluated at such keys. These keys agree, so the outputs are equal.

(ii) Let $i>t$. The child followed at level $i$ is the one that contains $z$, so $t$ and $z$ determine the nodes of the path, and hence the departure level of every point. After a home step, the followed child is the home $u$ of the local row at level $i$, so $u$ is the vertex of $z$ at level $i$. The points of $S_i$ lie in outgoing or blank children of $u$, where, by \eqref{eq:array}, the entries of the local row depend only on $u$ and not on its lower row. After a switched step, the home child and the other outgoing children are not occupied, so every point of $S_i$ lies in a blank child, and its start is $\beta_i$. At the terminal level, if $t=0$, the terminal node is the single point $z$, whose start is $\star$. If $t\ge1$, the home child is not occupied, and the number of occupied outgoing children is not one. If it is zero, every point of $S_t$ lies in a blank child and has the start $\beta_t$. Otherwise, two locations of $S$ lie in distinct outgoing children $v$ and $v'$. These lie on the same side, so by \cref{lem:graph}(i), the home is their only common neighbor, and it determines the starts as after a home step.

(iii) Let $i=j$. The starts of $x$ and $y$ are entries of the same local row at level $i$, and their keys through level $i$ are equal, as prefixes of the equal keys through level $k$. By (i), the starts are equal. The final states of $x$ and $y$ are obtained by applying the same switches to this history, and these switches depend on the points only through keys of the history through levels at most $k$, which agree. Therefore the labels are equal. Now let $i<j$. If the start of $y$ is $\beta_j$, it is born at $j$, whereas the start of $x$ is an entry of $A_i$ and is born at a level at most $i$; so the keys differ in their first entries. Otherwise, by (ii), the step at level $j$ is a home step and $y$ lies in an outgoing child of the home $u$, whereas $x$ lies in the followed child, which is $u$. Thus the vertices of $x$ and $y$ at level $j$ lie on opposite sides, and $\gamma_j(x)\ne\gamma_j(y)$. If the birth levels differ, so do the keys. If they are equal, they are at most $i<j$, so these residues belong to both keys through every level $m\ge j$, and again the keys differ.

(iv) By the proof of (ii), a point of $S_i$ lies in a blank child, with start $\beta_i$, or in an outgoing child, with the output of a switch at level $i$ as its start, or $i=t=0$ and its start is $\star$. A switch at level $i$ outputs $\star$ or appends a letter of level $i$.
\end{proof}

\paragraph{Starts and common words.}
The estimates on random tables below concern all possible starts at once, and they do not refer to points of the domain. Since a switch reads a point only through its residues, we let a start carry the residues of its point. Formally, a start at level $i$ is a history whose birth level and letters are at most $i$, together with a vector of residues $(\gamma_1,\ldots,\gamma_k)$; its keys through the levels at or above its birth level are formed from these residues as in \eqref{eq:key}. When the start of a location $x\in S_i$ is a history, we identify it with the start at level $i$ formed by this history and the residues of $x$. Two starts at levels $i$ and $i'$ are \emph{separated} if their keys through every level $m\ge\max\{i,i'\}$ are different. By \cref{lem:interface}(iii), locations in different groups whose starts are histories give separated starts. Two locations in the same group $S_i$ whose keys through level $k$ differ also give separated starts, since their residues above level $i$ agree.

A \emph{common word} is a word of letters at strictly increasing levels, which we apply to several starts at once. It acts on a start at level $i$ through its letters above $i$, whose ordinary switches are applied to the history in increasing order of level, with the residues of the start. The word \emph{preserves} the start if all these switches preserve it. Every word in the rest of this subsection is a common word acting through ordinary switches, and the next lemma shows that this is enough for the record.

\begin{lemma}[Ordinary switches]\label{obs:vc-ordinary}
Let $b$ be a level, and suppose that $p$ locations of $S$ with label zero depart at levels at most $b$ and give pairwise separated starts. Then every switch recorded at a level above $b$ is ordinary, and the word $P$ of the path preserves these $p$ starts.
\end{lemma}

\begin{proof}
Each of these locations has label zero, so every switch recorded above its departure level preserves its history. A switch recorded at a level $j>b$ acts on all $p$ of them, and their keys through level $j$ are pairwise different, since the starts are separated. By \eqref{eq:whitelist}, a whitelisted switch, whose whitelist has fewer than $p$ keys, cannot preserve all of them, so this switch is ordinary. The switches recorded between the departure level of a location and $b$ may be whitelisted. However, by \eqref{eq:whitelist}, whenever a whitelisted switch preserves a history, the ordinary switch with the same letter also preserves it, with the same output. Therefore the ordinary switches of $P$ preserve the $p$ starts as well.
\end{proof}

\subsubsection{Coverage by the Mask}\label{sec:vc-coverage}

In this subsection and in \cref{sec:vc-retained,sec:vc-final,sec:vc-candidates}, we prove that random tables satisfy the estimates that the record needs. As in \cref{sec:admissible}, the embedding and the mask are chosen first, then the hash, and then the polynomials. The embedding $\xi$ is a uniformly random injection, the entries of the mask are independent, with the probabilities of \cref{lem:preservation} recalled below, and the values of the hash and the coefficients of the polynomials are independent and uniform in $\F$. Each estimate is one of the conditions of admissibility (\cref{sec:admissible}). Since the tuple in \cref{thm:record} is admissible, we afterwards use these estimates as deterministic statements, which hold for all starts, words and assignments, including those chosen after inspecting the tables.

Recall that a query $(m,j,c)$ has gap $j-m\in\{1,\ldots,r-1\}$, and that each of its mask entries is one with probability $1-e^{-\nu(j-m)}$. A query $u$ \emph{covers} $y\in\F$ if $\mu(u,y)=1$, and a list of queries covers the elements covered by at least one of its queries. For short-list preservation (\cref{lem:preservation}), we needed an upper bound on the probability of failure. To bound the number of words that survive the tests, we now need a lower bound on the fraction of the field that each query covers.

\begin{lemma}[Coverage by the mask]\label{lem:coverage}
With probability tending to one, every query of gap $g$ covers at least $\nu(g)|\F|/4$ elements of $\F$, and every list of $h$ distinct queries, $1\le h\le W$, covers at least $h\lambda|\F|/4$ elements of $\F$.
\end{lemma}

\begin{proof}
Fix a query of gap $g$. Distinct field elements are covered independently, each with probability $1-e^{-\nu(g)}\ge\nu(g)/2$, since $1-e^{-x}\ge x/2$ for $0\le x\le1$. Now fix a list of $h$ distinct queries. Their entries are independent, and $\nu(g)\ge\lambda$ for every gap $g$, so every field element is covered with probability at least $1-e^{-h\lambda}\ge h\lambda/2$, as $h\lambda\le W\lambda\le1$; again, distinct elements are covered independently. In both cases, the expected number of covered elements is at least $\lambda|\F|/2$, and by Chernoff's inequality, the number of covered elements is less than half of its expectation with probability at most $e^{-\lambda|\F|/16}$. There are at most $k^2M=r^{16}$ queries, hence at most $r^{17W}$ lists of at most $W$ queries, whereas $\lambda|\F|=r^{255}\log r$. The union bound proves the lemma.
\end{proof}

For the deterministic search of \cref{sec:admissible}, we fix in advance rational numbers in the intervals $(\nu(g)/4,\nu(g)/3)$ and $(h\lambda/4,h\lambda/3)$, and we require the covered fractions to be at least these numbers. To find a rational in either interval, we approximate its left endpoint from above and its right endpoint from below until the bounds leave a gap. The resulting condition involves only finitely many rational comparisons and implies \cref{lem:coverage}. It also holds with probability tending to one: the required numbers of covered elements are at most two thirds of their expectations, so by Chernoff's inequality each requirement fails with probability at most $e^{-\lambda|\F|/36}$, and the same union bound applies. This stronger condition is the coverage condition of admissibility.

Consequently, given the mask, a test at a query of gap $g$ with an input uniform in $\F$ fails with probability at least $\nu(g)/4\ge\lambda/4$, and the tests at $h\le W$ distinct queries with a common uniform input fail at least once with probability at least $h\lambda/4$. This is the form in which \cref{lem:retained,lem:vectors} use the coverage condition.

\subsubsection{Retained Words}\label{sec:vc-retained}

The immediate tests read the mask at the hash of a key and a retained word. Distinct prefixes of retained words, and the distinct keys of separated starts, give the hash distinct arguments, at which its values are independent. By the coverage condition, it is therefore unlikely that many retained words pass the immediate tests on $p$ separated starts. In a window above all the starts, each start sees the same letters of the common word. The difficulty arises in the window containing a level $b$ at or above all the starts. Here a start may already have letters of its own and sees only the letters of the common word above its level. In this window we count only the possible sequences of retained letters above $b$.

For a common word $P$ and a window $J$, the \emph{retained word} of $P$ in $J$ consists of the letters of $P$ in $J$ that are followed by another letter of $P$ in the same batch. For a level $b$ in a window $I$, the \emph{retained suffix} of $P$ above $b$ consists of the letters of the retained word of $P$ in $I$ at levels above $b$. If $J$ lies above a start, then in formal replay the resulting history has the same retained word in $J$ as $P$ (\cref{sec:parameters}).

\begin{lemma}[Retained words]\label{lem:retained}
Suppose that the mask satisfies \cref{lem:coverage}. With probability tending to one for the random hash, the following holds for every set of $p$ pairwise separated starts.
\begin{enumerate}[label=(\roman*)]
\item Let $J$ be a window whose levels all exceed the levels of the starts. Then fewer than $r^{10}$ distinct retained words in $J$ occur among the common words whose immediate tests in $J$, computed with formal replay, pass on every start.
\item Let $b$ be at least the levels of the starts, and let $I$ be the window containing $b$, with $n$ levels. Then the common words that preserve every start have at most $2^p(n+1)r^{10}|\Sigma|^W$ distinct retained suffixes above $b$.
\end{enumerate}
\end{lemma}

\begin{proof}
A start is described by $O(k^2)$ bits: its birth level, at most $k$ letters, and $k$ residues of $O(k)$ bits each, since $\log q_0=O(k)$. Thus the sets of $p$ starts have $\exp(O(pk^2))=\exp(O(r^5))$ choices. The words witnessing a failure of either assertion may depend on the hash. We therefore fix a description of the tests before exposing the hash and take a union bound over all such descriptions. Given the mask, the hash values at distinct arguments are independent and uniform. It follows that immediate tests at distinct arguments pass independently, and by \cref{lem:coverage} a test at a query of gap $g$ passes with probability at most $1-\nu(g)/4\le e^{-\nu(g)/4}$.

(i) Suppose that (i) fails for $J$. Choose $r^{10}$ common words whose immediate tests in $J$ pass on every start in formal replay and whose retained words in $J$ are distinct. Let $\mathcal T$ be the set of nonempty prefixes of these retained words, and put $E=|\mathcal T|$. At most one retained word is empty, and each has at most $k$ nonempty prefixes. Thus $r^{10}-1\le E\le kr^{10}=r^{12}$.

Each prefix $\pi\in\mathcal T$ gives us one test on each start. Choose one of the common words $P$ whose retained word in $J$ begins with $\pi$, and let $m$ be the level of the last letter of $\pi$. Call the next letter $(j,c)$ of $P$ after level $m$ the \emph{successor} of $\pi$. It lies in the batch of $m$, since the letter at $m$ is retained. As $J$ lies above all starts, they all see the same letters of $P$ in $J$. When we append $(j,c)$, the letter at $m$ becomes retained and $(j,c)$ itself is omitted. Thus the retained word at this step is precisely $\pi$, and the immediate test is
\[
\mu\bigl((m,j,c),\psi(K(m),\pi)\bigr),
\]
where $K(m)$ is the key of the start through $m$.

For fixed starts, $J$, $\mathcal T$ and successors, the $pE$ arguments of the hash are distinct. Different prefixes give different second entries, and for a fixed prefix the $p$ keys through $m$ are distinct by separation. Since $\nu(g)\ge\lambda$, the probability that all these tests pass is at most $e^{-pE\lambda/4}=r^{-2500E}$.

It remains to count the choices of $\mathcal T$ and the successors. Number the prefixes from $1$ to $E$, giving the empty word number $0$. For each nonempty prefix record the number of its parent (the prefix with its last letter deleted), its last letter and its successor. These data determine all the prefixes and their successors, so there are at most $((E+1)|\Sigma|^2)^E\le r^{41E}$ choices. Taking the union bound over the starts, $J$, $E$ and these choices gives a failure probability of at most $\sum_{E\ge r^{10}-1}e^{O(r^5)}r^{-2459E}=o(1)$.

(ii) Suppose that (ii) fails for some starts and some $b$. As in (i), we seek many independent tests with a short description. We fix which letters of the starts are retained and choose $r^{10}$ preserving words whose retained suffixes are long and differ early. It then suffices to specify the prefixes and their successors for one well-chosen start. These data determine the tests we use for all later starts.

\paragraph{Flags.}
Let the starts have levels $i_1\le\cdots\le i_p\le b$, and consider a common word $P$ that preserves them. In the history of start $u$, the letters in $I$ are the letters of the start in $I$, followed by the letters of $P$ in $I$ above $i_u$. A letter of $P$ in $I$ above $i_u$ is retained in this history if and only if it is followed by another letter of $P$ in its batch. A letter of the start other than its last letter is retained if and only if the next letter of the start lies in its batch, since otherwise all later letters of the history lie in later batches. The last letter of the start, if it lies in $I$, is retained if and only if $P$ has a letter above $i_u$ in its batch; we record this event by a \emph{flag}. Fix the $p$ flags. Then the retained letters of start $u$ in $I$ form a fixed word $\zeta_u$. Write $\pi_u(P)$ for the word formed by the letters of the retained word of $P$ in $I$ at levels above $i_u$.

Let $(j,c)$ be a letter of $P$ in $I$ whose predecessor in its batch is a letter of $P$ at a level $m>i_u$. When $(j,c)$ is applied to start $u$, the extended history consists of the letters of the history of start $u$ under the whole word $P$ up to $(j,c)$, so every letter before $(j,c)$ has the same next letter in both histories. Hence the retained word of the extended history in $I$ is $\zeta_u\pi$, where $\pi$ is the prefix of $\pi_u(P)$ that ends with the letter of level $m$, and by \eqref{eq:immediate-test}, the immediate test is
\[
\mu\bigl((m,j,c),\psi(K_u(m),\zeta_u\pi)\bigr),
\]
where $K_u(m)$ is the key of start $u$ through $m$.

\paragraph{Witnesses.}
Suppose that more than $(n+1)r^{10}|\Sigma|^W$ distinct retained suffixes above $b$ occur among the preserving words with these flags. They have at most $n$ letters, so more than $r^{10}|\Sigma|^W$ of them have a common length $\ell$. Then $\ell>W$, since otherwise there would be at most $|\Sigma|^\ell\le|\Sigma|^W$ of them. Each prefix of length $\ell-W$ has at most $|\Sigma|^W$ extensions of length $\ell$. Thus more than $r^{10}$ such prefixes occur. Choose $r^{10}$ preserving words, the \emph{witnesses}, whose retained suffixes above $b$ have length $\ell$ and have pairwise distinct prefixes of length $\ell-W$.

For each start $u$, let $\mathcal T_u$ be the set of nonempty prefixes of the words $\pi_u(P)$, over all witnesses $P$, and let $E_u=|\mathcal T_u|$. Each witness contributes at most $n$ prefixes. To see that it contributes at least $W$ prefixes that no other witness contributes, delete $0,1,\ldots,W-1$ letters from the end of $\pi_u(P)$ in turn. Since $i_u\le b$, each resulting prefix still contains the first $\ell-W$ retained letters above $b$. These letters identify $P$ among the witnesses. Thus $Wr^{10}\le E_u\le nr^{10}$.

\paragraph{Choosing $u_*$.}
In the union bound we count the choices of prefixes and successors for just one start $u_*$, at a cost of $r^{O(E_{u_*})}$. We can still use the tests for every $u\ge u_*$, since deleting the letters at levels at most $i_u$ from $\pi_{u_*}(P)$ gives $\pi_u(P)$. By convexity, the probability that all the tests for $\mathcal T_u$ pass is exponentially small in $E_u^{3/2}$ (see the display after \eqref{eq:vc-gap-budget}). The next claim chooses $u_*$ so that $\sum_{u\ge u_*}E_u^{3/2}$ is large compared with $E_{u_*}$.

\begin{claim}\label{cl:vc-tail}
Let $E_1,\ldots,E_p\ge Wr^{10}$ be real numbers. Then
\[
\max_{1\le u\le p}\;\frac1{E_u}\sum_{v=u}^{p}E_v^{3/2}\ge\frac p3\sqrt{Wr^{10}}.
\]
\end{claim}

\begin{proof}
Let $A$ be the left-hand side, and put $\Phi_u=\sum_{v=u}^{p}E_v^{3/2}$ for $u\le p$ and $\Phi_{p+1}=0$. The function
\[
f(s)=\min\bigl\{(Wr^{10})^{-3/2},(A/s)^{3/2}\bigr\},\qquad s>0,
\]
is nonincreasing, and the interval $[\Phi_{u+1},\Phi_u]$ has length $E_u^{3/2}$. Hence the integral of $f$ over this interval is at least
\[
E_u^{3/2}f(\Phi_u)=\min\Bigl\{\Bigl(\frac{E_u}{Wr^{10}}\Bigr)^{3/2},\Bigl(\frac{AE_u}{\Phi_u}\Bigr)^{3/2}\Bigr\}\ge1,
\]
since $E_u\ge Wr^{10}$ and $\Phi_u\le AE_u$. These intervals tile $[0,\Phi_1]$, so summing over $u$ gives $p\le\int_0^\infty f(s)\,ds=3A/\sqrt{Wr^{10}}$. Indeed, the two terms of the minimum agree at $s=AWr^{10}$, and the integrals of $f$ over $[0,AWr^{10}]$ and $[AWr^{10},\infty)$ are $A/\sqrt{Wr^{10}}$ and $2A/\sqrt{Wr^{10}}$.
\end{proof}

\paragraph{The tests.}
Let $u_*$ attain the maximum in \cref{cl:vc-tail} for our numbers $E_1,\ldots,E_p$, and write $E=E_{u_*}$. For every $\pi\in\mathcal T_{u_*}$, choose a witness $P$ such that $\pi$ is a prefix of $\pi_{u_*}(P)$, and let the successor of $\pi$ be, as in (i), the next letter of $P$ after the last letter of $\pi$; it lies in the same batch, since this last letter is retained.

For $u>u_*$, delete from each member of $\mathcal T_{u_*}$ the letters at levels at most $i_u$, and discard the empty word and repetitions. This gives exactly $\mathcal T_u$, since the same deletion takes $\pi_{u_*}(P)$ to $\pi_u(P)$ for each witness $P$. If several prefixes give the same $\pi'$, use the first $\pi$ in a fixed order. Give $\pi'$ the successor of $\pi$. Indeed, the two prefixes end in the same letter, and the witness chosen for $\pi$ also gives $\pi'$ on start $u$. In this way, every $\pi'\in\mathcal T_u$, $u\ge u_*$, receives the query $(m,j,c)$ formed by its last letter, at level $m$, and its successor $(j,c)$; we write $g(\pi')=j-m$ for its gap. The immediate test
\[
\mu\bigl((m,j,c),\psi(K_u(m),\zeta_u\pi')\bigr)
\]
passes, since it is made by a witness on start $u$.

Next we show that, for every $u\ge u_*$,
\begin{equation}\label{eq:vc-gap-budget}
\sum_{\pi'\in\mathcal T_u}g(\pi')\le nr^{10}.
\end{equation}
Charge each $\pi'$ to the witness that supplied its successor. The members of $\mathcal T_u$ charged to a witness $P$ are prefixes of $\pi_u(P)$ with distinct last letters, and their queries join these letters to their next letters in $P$. The corresponding intervals $(m,j]$ are therefore disjoint and contained in $I$, so the gaps charged to $P$ add up to at most $n$. Summing over the $r^{10}$ witnesses gives \eqref{eq:vc-gap-budget}. Since $g\mapsto g^{-1/2}$ is convex and $|\mathcal T_u|=E_u$, \eqref{eq:vc-gap-budget} implies
\[
\sum_{\pi'\in\mathcal T_u}\nu(g(\pi'))=\frac{\log r}{\sqrt r}\sum_{\pi'\in\mathcal T_u}g(\pi')^{-1/2}\ge\frac{\log r}{\sqrt{rnr^{10}}}\,E_u^{3/2}.
\]

\paragraph{The union bound.}
The arguments of the hash in these tests are distinct. Within $\mathcal T_u$, this holds because $\zeta_u$ is fixed and the prefixes are distinct. For tests on distinct starts $u$ and $u'$, equal arguments would have retained words whose last letters have the same level $m$, which exceeds $i_u$ and $i_{u'}$, and the keys of the two starts through $m$ would be equal, contrary to separation. Given the mask, the tests therefore pass independently, each with probability at most $e^{-\nu(g)/4}$ for its gap $g$. By the last display and \cref{cl:vc-tail}, all of them pass with probability at most
\[
\exp\Bigl(-\frac{\log r}{4\sqrt{rnr^{10}}}\sum_{u\ge u_*}E_u^{3/2}\Bigr)\le\exp\Bigl(-\frac{pE\sqrt W\log r}{12\sqrt{rn}}\Bigr)\le r^{-833E},
\]
where the last step uses $n\le rW$ and $p=10^4r$.

The tests are determined by the following data: the starts, the flags, $b$, $u_*$, and $\mathcal T_{u_*}$ with its successors. Indeed, the sets $\mathcal T_u$ for $u>u_*$ and their queries are then given by the rule above. The starts, the flags, $b$ and $u_*$ have $\exp(O(pk^2))$ choices, and $\mathcal T_{u_*}$ with its successors has at most $((E+1)|\Sigma|^2)^E\le r^{41E}$ choices, as $E\le nr^{10}\le r^{12}$. We apply the union bound over the data for which $E_u\ge Wr^{10}$ for all $u\ge u_*$, \eqref{eq:vc-gap-budget} holds, and $\sum_{u\ge u_*}E_u^{3/2}\ge\frac p3\sqrt{Wr^{10}}\,E$. These properties do not involve the hash, and every failure of (ii) produces such data. Since $E\ge Wr^{10}$ and $pk^2=o(r^{10})$, a failure has probability at most $\sum_{E\ge Wr^{10}}e^{O(r^5)}r^{-792E}=o(1)$. It follows that, with probability tending to one, for all starts, all $b$ and all flags, the preserving words with these flags have at most $(n+1)r^{10}|\Sigma|^W$ distinct retained suffixes above $b$. Summing this count over the $2^p$ flag vectors proves (ii).
\end{proof}

\subsubsection{Final Letters}\label{sec:vc-final}

The last letter of a dense batch is never retained, so the hash never reads it. Of the field elements at which the tests read the mask, only the window scalars depend on it, and they are read by the delayed tests of later windows. We now show that few choices of these letters survive the delayed tests on $p$ distinct keys. The argument rests on a counting fact that extends the first inequality of \eqref{eq:sauer} from binary vectors to larger alphabets.

Let $\mathcal A_1,\ldots,\mathcal A_n$ be finite sets and $V\subseteq\mathcal A_1\times\cdots\times\mathcal A_n$. A \emph{binary projection cube} of dimension $s$ in $V$ consists of $s$ coordinates and two distinct values in each of them such that all $2^s$ combinations of these values occur among the projections of members of $V$ to these coordinates. In other words, these $s$ coordinates are shattered by $V$ in the sense of Natarajan \cite{Nat89}, and the next lemma is the bound of Haussler and Long \cite{HL95} for the Natarajan dimension. We include its short proof for completeness.

\begin{lemma}[Projection cubes]\label{lem:projection-cube}
Let $V\subseteq\mathcal A_1\times\cdots\times\mathcal A_n$, where $|\mathcal A_i|\le\ell$ for every $i\in[n]$ and $\ell\ge2$. If $V$ has no binary projection cube of dimension $s+1$, then
\[
|V|\le\sum_{j=0}^{s}\binom nj\binom\ell2^{j}.
\]
\end{lemma}

\begin{proof}
For fixed $\ell$, let $f(n,s)$ be the largest size of a set $V$ as in the lemma, over all choices of the sets $\mathcal A_i$. Then $f(0,s)=1$ for $s\ge0$, and $f(n,-1)=0$, since a nonempty set has a cube of dimension zero. Let $n\ge1$ and $s\ge0$. For $a\in\mathcal A_n$, let $V_a$ be the set of projections to the first $n-1$ coordinates of the members of $V$ whose last coordinate is $a$. A projected vector that lies in $m\ge1$ of the sets $V_a$ is counted $m\le1+\binom m2$ times in $|V|$, so
\[
|V|\le\Bigl|\bigcup_aV_a\Bigr|+\sum_{\{a,a'\}}|V_a\cap V_{a'}|,
\]
where the sum ranges over the at most $\binom\ell2$ pairs of distinct values. The union has no cube of dimension $s+1$, since such a cube would be one of $V$. For $a\ne a'$, the intersection $V_a\cap V_{a'}$ has no cube of dimension $s$, since such a cube, together with the values $a$ and $a'$ in the last coordinate, would be a cube of dimension $s+1$ in $V$. Hence $f(n,s)\le f(n-1,s)+\binom\ell2f(n-1,s-1)$, and the bound follows by induction on $n$ and Pascal's rule.
\end{proof}

For $V\subseteq\{0,1\}^n$, a binary projection cube is a shattered set of coordinates, so the case $\ell=2$ of \cref{lem:projection-cube} is the first inequality of \eqref{eq:sauer}.

For a window $I$ and a set $B$ of batches of $I$, a \emph{final-letter assignment} on $B$ chooses a letter of $\Sigma_i$ for every $i\in B$. Its \emph{vector} is the element of $\F^W$ that has the embedding of the chosen letter at the position of each $i\in B$ and zero elsewhere. Thus, if $B$ is the set of dense batches of a history in $I$ and the assignment consists of their last letters, its vector is the vector $V(I)$ of the window scalar \eqref{eq:window-scalar}. The next lemma shows that few assignments survive the delayed tests on $p$ distinct keys, provided that the number of queries that test them is at least half the number of batches.

\begin{lemma}[Final-letter vectors]\label{lem:vectors}
Suppose that the mask satisfies \cref{lem:coverage}. With probability tending to one for the random polynomials, the following holds for every window $I$, every set $B$ of $D\ge1$ batches of $I$, every $p$ distinct keys $K_1,\ldots,K_p$ through $e_I$, and every list $u_1,\ldots,u_h$ of distinct queries with $D/2\le h\le D$. At most $2^W$ final-letter assignments on $B$ have the property that, for every $l\le p$, the value of $F_{K_l}$ at their vector is covered by none of $u_1,\ldots,u_h$.
\end{lemma}

\begin{proof}
Fix $I$, $B$, the keys and the queries, and let $\mathcal V\subseteq\prod_{i\in B}\Sigma_i$ be the set of assignments with the property. Each $\Sigma_i$ has at most $|\Sigma|$ elements, and $D\le W\le|\Sigma|$. If $\mathcal V$ has no binary projection cube of dimension $\delta$, then \cref{lem:projection-cube} gives
\[
|\mathcal V|\le\sum_{j<\delta}\binom Dj\binom{|\Sigma|}2^{j}\le\sum_{j<\delta}(W|\Sigma|^2)^j\le(W|\Sigma|^2)^\delta\le|\Sigma|^{3\delta}=2^W,
\]
where the last equality holds because $W=3\delta\log_2|\Sigma|$. It remains to show that, with probability tending to one, no such set $\mathcal V$ has a cube of dimension $\delta$.

Fix a set $B_0\subseteq B$ of $\delta$ batches and two letters $(j_i,c_i)\ne(j'_i,c'_i)$ in each $i\in B_0$. For each corner $z\in\{0,1\}^{B_0}$, fix a final-letter assignment on $B$ that uses $(j'_i,c'_i)$ if $z_i=1$ and $(j_i,c_i)$ if $z_i=0$ in each $i\in B_0$. The assignments may vary arbitrarily outside $B_0$. There are $2^\delta=r^{10}$ corners. We claim that, for each key $K$, the $r^{10}$ values of $F_K$ at the vectors of these assignments are independent and uniform in $\F$. These values are a linear function of the coefficients of $F_K$, which are independent and uniform, so it suffices to show that this linear map is onto $\F^{r^{10}}$. For $i\in B_0$, let $v_i$ be the variable at the position of $i$, and put
\[
L_i^{1}(v_i)=\frac{v_i-\xi(j_i,c_i)}{\xi(j'_i,c'_i)-\xi(j_i,c_i)},\qquad L_i^{0}=1-L_i^{1},
\]
which is well defined since $\xi$ is injective. For a corner $z$, the product $\prod_{i\in B_0}L_i^{z_i}(v_i)$ has degree at most one in each variable and total degree at most $\delta$, so it is one of the polynomials allowed for $F_K$. Its value at the vector of the assignment fixed for a corner $z'$ is one if $z'=z$ and zero otherwise. Hence the image of the map contains every unit vector, which proves the claim.

The polynomials of distinct keys are independent, so the $pr^{10}$ values of $F_{K_1},\ldots,F_{K_p}$ at the vectors of these assignments are independent and uniform. By \cref{lem:coverage}, each of them is covered by none of $u_1,\ldots,u_h$ with probability at most $1-h\lambda/4\le e^{-D\lambda/8}$, since $h\ge D/2$. Hence these $r^{10}$ assignments all have the property with probability at most $\exp(-pr^{10}D\lambda/8)=r^{-1250Dr^{10}}$.

If $\mathcal V$ contains a cube of dimension $\delta$, choose one assignment in $\mathcal V$ for each corner. For fixed $I$, $B$, keys and queries, the event that all these assignments lie in $\mathcal V$ depends only on their list. We may therefore count each such list just once, even if it realizes several cubes. There are at most $|\Sigma|^D$ choices per corner, and hence at most $|\Sigma|^{Dr^{10}}=r^{14Dr^{10}}$ lists. The window, $B$, the keys and the queries have $\exp(O(pk^2+W\log r))$ choices. As $pk^2=o(r^{10})$, summing over $D\ge1$ shows that the lemma fails with probability $o(1)$.
\end{proof}

\subsubsection{The Dense Record}\label{sec:vc-dense}

Let $P$ preserve the given starts, all at levels at most $b$. To recover the last letters of the dense batches in a window, the decoder needs the queries in later windows that read its scalar. This is why we shall decode the windows after the one containing $b$ from last to first.

For a history, the \emph{query of a dense batch} is $(m,j,c)$, where $m$ is the level of its first letter and $(j,c)$ is its second letter; if a delayed test is made at this batch, it is made at this query.

\begin{lemma}[Order of the delayed tests]\label{lem:query-order}
Let $I$ be a window, and fix the dense batches in the windows after $I$, together with their first two letters. There is a list $u_1,\ldots,u_h$ of $h\le W$ distinct queries, determined by these data alone, with the following property. In every history with these dense batches after $I$, the delayed tests that read the scalar of $I$ are exactly the tests at the queries $u_1,\ldots,u_{\min\{D(I),h\}}$.
\end{lemma}

\begin{proof}
Let $h\le W$ be the largest number of dense batches in any window after $I$, or zero if there is no such window. For $1\le t\le h$, let $J_t$ be the first window after $I$ with at least $t$ dense batches, and let $u_t$ be the query of its $t$-th dense batch. Now fix $1\le t\le D(I)$. The delayed test at the $t$-th dense batch of a later window reads the scalar of the most recent completed window with at least $t$ dense batches. If $t\le h$, the test in $J_t$ therefore reads the scalar of $I$. Every subsequent test at a $t$-th dense batch reads the scalar of $J_t$ or of a later window. If $t>h$, no later window has a $t$-th dense batch. Thus the list depends only on the dense batches after $I$ and their first two letters, and the scalar of $I$ is read exactly at $u_t$ for $t\le\min\{D(I),h\}$. Finally, let $t<t'\le h$. The window $J_{t'}$ has at least $t$ dense batches, so it is not earlier than $J_t$. If $J_{t'}\ne J_t$, then $u_t$ and $u_{t'}$ lie in different windows, and if $J_{t'}=J_t$, they are the queries of the $t$-th and the $t'$-th dense batches of this window. In both cases $u_t\ne u_{t'}$.
\end{proof}

In particular, the list does not depend on the letters of the history in $I$ and before $I$, nor on its batches with a single letter after $I$.

\begin{proposition}[The dense record]\label{prop:dense}
Let $p$ pairwise separated starts at levels at most $b$ be given, let $I$ be the window containing $b$, and let $P$ be a common word that preserves every start. Call a batch \emph{empty}, \emph{singleton} or \emph{dense} for $P$ above $b$ if it contains zero, one, or at least two letters of $P$ above $b$, respectively. Then the starts, $b$ and a string of $p+2r+o(r)$ bits determine the type of every batch, every letter of $P$ above $b$ in a dense batch, and every letter of $P$ above $b$ in $I$.
\end{proposition}

\begin{proof}
The decoder knows the tables, so it can enumerate all common words that preserve the starts and hence form the lists below. We show how it recovers the batch types and the letters of $P$ listed in the proposition from the string.

\emph{Types.} We mark the singleton batches with $r$ bits. In every batch, each letter of $P$ above $b$ except the last is followed by another letter of $P$ in the batch. Thus a batch is dense if and only if it contains a letter of the retained suffix of $P$ above $b$ or of the retained word of $P$ in a window after $I$. So the marks, the retained suffix and these retained words determine all types.

\emph{The window $I$.} Let $n\le rW$ be the number of levels of $I$. By \cref{lem:retained}(ii), the retained suffix of $P$ above $b$ is one of at most $2^p(n+1)r^{10}|\Sigma|^W$ words, which the decoder can list from the starts and $b$. Since $\log_2\bigl(2^p(n+1)r^{10}|\Sigma|^W\bigr)=p+O(W\log r)=p+o(r)$, the index of the suffix in this list takes $p+o(r)$ bits. Every other letter of $P$ above $b$ in $I$ is the last letter of $P$ in its batch, so there are at most $W$ of them, and we write them explicitly with $O(W\log r)=o(r)$ bits. Thus all letters of $P$ above $b$ in $I$ are determined, including those of the singleton batches.

\emph{Retained words after $I$.} For a window $J$ after $I$, the retained word of $P$ in $J$ belongs to the list of \cref{lem:retained}(i), since $P$ preserves the starts. The decoder can form this list from the starts, and it has fewer than $r^{10}$ members, so the index takes $10\log_2r$ bits. Over the at most $\lceil r/W\rceil$ windows, these indices take $o(r)$ bits.

\emph{Final letters.} It remains to describe, for every window $J$ after $I$, the last letters of its $D(J)$ dense batches, whose positions are given by the types. The histories of all starts agree after $I$, and we apply \cref{lem:query-order} to them. For $1\le t\le D(J)$, we say that the scalar of $J$ is \emph{read at height} $t$ if the delayed test at the $t$-th dense batch of some later window reads it. By \cref{lem:query-order}, this happens if and only if some later window has at least $t$ dense batches. Thus, for each height $t$, only the last window with at least $t$ dense batches goes unread at that height. In all, at most $W$ pairs $(J,t)$ with $t\le D(J)$ go unread.

Since \cref{lem:vectors} needs at least $D(J)/2$ queries, we call $J$ \emph{explicit} if its scalar is read at fewer than $D(J)/2$ heights. For each explicit window $J$, more than $D(J)/2$ heights go unread. Since there are at most $W$ such pairs $(J,t)$ in all, the explicit windows have fewer than $2W$ dense batches in total. We write their last letters explicitly, with $O(W\log r)=o(r)$ bits.

The decoder treats the windows after $I$ from the last to the first. When it reaches $J$, it has determined the dense batches of all later windows with their letters, so \cref{lem:query-order} gives the list $u_1,\ldots,u_h$. Only the first $\min\{D(J),h\}$ queries read the scalar of $J$, so the decoder can tell whether $J$ is explicit. If $D(J)=0$, there is nothing to describe. If $J$ is explicit, we read the last letters directly. In the remaining case, $h'=\min\{D(J),h\}$ satisfies $D(J)/2\le h'\le D(J)$. Since $P$ preserves the starts, the delayed tests at $u_1,\ldots,u_{h'}$ pass on each of them. The keys of the starts through $e_J$ are distinct, as the starts are separated, so the final-letter assignment of $P$ on the dense batches of $J$ is one of the at most $2^W$ assignments of \cref{lem:vectors}, and an index of $W$ bits determines it. Together with the retained word of $J$, it gives all letters of the dense batches of $J$. There are at most $\lceil r/W\rceil$ windows, so these indices take at most $r+W$ bits.

\emph{The string.} The string consists of the marks, the index of the retained suffix, the explicit letters in $I$, and, for every window $J$ after $I$, the index of its retained word and either the explicit last letters of its dense batches or its index of $W$ bits (an empty part if $D(J)=0$). Each part has fewer than $r^2$ bits. The string lists the parts in a fixed order, each preceded by its length in binary with $2\log_2r$ bits, so that the decoder can separate them. There are at most $3+2\lceil r/W\rceil$ parts, so the lengths take $O((r/W)\log r)=o(r)$ bits. Altogether, including the lengths, the string has $r+(p+o(r))+(r+W)+o(r)=p+2r+o(r)$ bits.
\end{proof}

\subsubsection{Singleton Letters}\label{sec:vc-candidates}

Consider a singleton batch in a window after the one containing $b$. The dense record tells us that the batch contains a letter, but gives neither its level $j$ nor its color $c$. How can this letter affect the label of a sampled point? Suppose that the point leaves the path earlier in the same batch and that its start ends with a letter at level $m$ in this batch. Then $(j,c)$ has a predecessor in the history of the point, even though it is alone in its batch in $P$.

There are two ways in which $(j,c)$ can now enter a test. At the query $(m,j,c)$, the input to the mask is known but the query depends on the letter. In a later window the reverse happens. The query is known, but its input can be a window scalar of the form $a\,\xi(j,c)+y$ with known $a$ and $y$. We verify in \cref{sec:vc-record} that these are the only possibilities. Here we show how to tell whether any such test fails without specifying $(j,c)$.

The two levels of a query lie in one batch, and we say that the query lies in the window of this batch. Fix a window $I$ (in the record, a window after the one that contains $b$) and a list $u_1,\ldots,u_h$ of $h\le W$ distinct queries in later windows. A \emph{context} is either a \emph{direct context} $(m,y)$, where $m$ is a level of $I$ and $y\in\F$, or an \emph{affine context} $(a,y)\in\F^2$ with $a\ne0$. We regard direct and affine contexts as distinct even when the pairs coincide. An \emph{observation} is a context together with a \emph{threshold} $\theta$, where $\theta\in\{0,1\}$ for a direct context and $\theta\in\{0,\ldots,h\}$ for an affine context; for an affine context, the threshold will count the queries that read the scalar.

The \emph{value} of a letter $(j,c)$ of a batch of $I$ at an observation with threshold $\theta$ is
\[
\begin{cases}
\theta\,\mu\bigl((m,j,c),y\bigr) & \text{at a direct context $(m,y)$ such that $(m,j,c)$ is a query},\\
0 & \text{at any other direct context},\\
\max_{1\le \ell\le\theta}\mu\bigl(u_\ell,\,a\,\xi(j,c)+y\bigr) & \text{at an affine context $(a,y)$},
\end{cases}
\]
where the maximum is zero for $\theta=0$. Recall that $(m,j,c)$ is a query when $m<j$ lie in the same batch. Thus the value of $(j,c)$ is one exactly when a test that the observation describes fails if the unknown letter is $(j,c)$. At a direct context with threshold one, this is the test at the query $(m,j,c)$ with input $y$, and at an affine context, it is one of the tests at $u_1,\ldots,u_\theta$ with input $a\,\xi(j,c)+y$. The letter is \emph{positive} on the observation if its value there is one. In every context, the value is nondecreasing in the threshold. The queries of direct contexts lie in $I$, whereas those of affine contexts lie in later windows.

Put $\Delta=200$ and $\eta=r^{-1/3}$. Choose a set of batches of $I$, and in each chosen batch $i$, choose $\Delta$ observations with pairwise distinct contexts. Let $\Theta_i$ be the set of letters of $\Sigma_i$ that are positive on all $\Delta$ observations of $i$, and let $\Theta_i=\varnothing$ for the other batches of $I$. For the random mask, a letter is positive on a single observation with probability at most $\eta$, and observations in distinct contexts usually read distinct mask entries. Thus a fixed letter rarely lies in $\Theta_i$, and the next lemma shows that, uniformly over all these choices, the sets $\Theta_i$ are small.

\begin{lemma}[Positive candidate lists]\label{lem:positive-candidates}
With probability tending to one for a uniformly random injection $\xi$ and the random mask, for every window $I$, every list $u_1,\ldots,u_h$ as above, and every choice of batches and observations,
\[
\sum_{i}|\Theta_i|\le4000W,
\]
where the sum ranges over the batches $i$ of $I$.
\end{lemma}

\begin{proof}
For the random mask, every value above is one with probability at most $\eta$. Indeed, it is the maximum of at most $W$ entries, each equal to one with probability at most $1-e^{-\nu(1)}\le\nu(1)$, since $\nu$ is decreasing, and $W\nu(1)\le\eta$ for large $r$.

Fix $I$, the list, the chosen batches with their observations, and $4000W$ distinct letters from chosen batches, the \emph{candidates}. We bound the probability that every candidate is positive on all observations of its batch. Expose the candidates one at a time, in a fixed order: for each candidate, first reveal its embedding, and then the mask entries that determine its values. Given the past, the embedding of the current candidate is uniform on the at least $|\F|-|\Sigma|$ field elements not used before.

Call the current candidate \emph{bad} if one of its affine values $a\,\xi(j,c)+y$, over the affine contexts $(a,y)$ of its batch, equals an affine value of an earlier candidate, or if two distinct affine contexts of its batch give the same value. There are at most $\Delta|\Sigma|$ earlier affine values. Each equation $a\xi+y=y'$, or $a\xi+y=a'\xi+y'$ with $(a,y)\ne(a',y')$, has at most one solution $\xi$, since $a\ne0$, and since $a=a'$ forces $y\ne y'$. Hence the current candidate is bad with conditional probability at most
\[
\frac{\Delta^2|\Sigma|+\binom{\Delta}{2}}{|\F|-|\Sigma|}\le r^{-230}.
\]
If it is not bad, its $\Delta$ values are determined by pairwise disjoint sets of mask entries that were not revealed before. Indeed, distinct direct contexts give distinct entries, direct entries of distinct letters belong to distinct queries, its affine values are new and pairwise distinct, and direct and affine entries belong to queries in different windows. Each value is one with probability at most $\eta$, so the candidate is positive on all its observations with conditional probability at most $\eta^{\Delta}=r^{-200/3}$. Altogether, each candidate is positive on all its observations with conditional probability at most $r^{-230}+r^{-200/3}\le r^{-66}$, and all candidates are positive on all their observations with probability at most $r^{-66\cdot4000W}$.

An observation has at most $2k|\F|+(W+1)|\F|^2\le r^{515}$ choices, so the chosen batches with their observations have at most $r^{517\Delta W}$ choices. The window and the list have at most $r^{17W+1}$ choices, and the candidates at most $|\Sigma|^{4000W}=r^{56000W}$. If the lemma fails, then for some such data, all candidates are positive on all observations of their batches. Therefore the lemma fails with probability at most
\[
r^{517\Delta W+17W+1+56000W-264000W}=r^{-104583W+1}=o(1).
\]
The lemma holds for all field elements in the contexts, so it remains valid whatever hash and polynomials are chosen afterward.
\end{proof}

We can now describe the rule the decoder will use. We specify a few observations on which the unknown letter is positive. At any further observation, the decoder returns one precisely when every letter of the batch that is positive on the specified observations is positive there as well. In other words, it takes a pointwise minimum. For a letter $(j,c)$ of a batch of $I$, write $f_{j,c}$ for the function that maps each observation to the value of $(j,c)$ there.

\begin{lemma}[Positive local records]\label{lem:positive-local}
Let $I$ be a window with a list $u_1,\ldots,u_h$ as above, and let $B$ be a set of batches of $I$. For each $i\in B$, let $(j_i,c_i)\in\Sigma_i$ be a letter, and let $O_i$ be a finite set of observations. Then there are sets $O'_i\subseteq O_i$ of observations on which $(j_i,c_i)$ is positive, with $\sum_{i\in B}|O'_i|\le(\Delta+4000)W$, such that for every $i\in B$ the function
\[
\hat f_i=\min\bigl\{f_{j,c}:(j,c)\in\Sigma_i\text{ is positive on every observation of }O'_i\bigr\}
\]
agrees with $f_{j_i,c_i}$ on $O_i$.
\end{lemma}

\begin{proof}
Fix $i\in B$, let $O_i^+$ be the set of observations of $O_i$ on which $(j_i,c_i)$ is positive, and call their contexts the \emph{positive contexts}. If there are fewer than $\Delta$ positive contexts, let $O'_i$ consist of one observation of $O_i^+$ with the smallest threshold in each positive context. Since values are nondecreasing in the threshold, every letter that is positive on $O'_i$ is positive on all of $O_i^+$. Otherwise, choose $\Delta$ observations of $O_i^+$ in distinct contexts, and let $\Theta_i$ be the set of letters of $\Sigma_i$ that are positive on all of them. For every letter of $\Theta_i$ that is not positive on all of $O_i^+$, add to these $\Delta$ observations one observation of $O_i^+$ on which it is not positive, and let $O'_i$ be the resulting set. Again, every letter that is positive on $O'_i$ lies in $\Theta_i$, and by the choice of the added observations, it is positive on all of $O_i^+$.

In both cases, every function in the pointwise minimum defining $\hat f_i$ equals one on $O_i^+$. Since $O'_i\subseteq O_i^+$, the function $f_{j_i,c_i}$ itself occurs in this minimum, so $\hat f_i\le f_{j_i,c_i}=0$ on $O_i\setminus O_i^+$. Hence $\hat f_i$ agrees with $f_{j_i,c_i}$ on $O_i$. Apart from the observations added in the second case, each $O'_i$ has at most $\Delta$ observations, and $I$ has at most $W$ batches. The added observations number at most $\sum_i|\Theta_i|\le4000W$ in total, by \cref{lem:positive-candidates} applied to the batches of the second case with their $\Delta$ chosen observations.
\end{proof}

The function $\hat f_i$ depends only on $O'_i$, so the decoder will need neither the case of the proof nor the role of each retained observation.

\subsubsection{Assembling the Record}\label{sec:vc-record}

We now prove the first assertion of \cref{thm:record}, following the outline at the beginning of \cref{sec:vc}.

\begin{proof}[Proof of the first assertion of \cref{thm:record}]
Fix orders on all finite sets that occur below; the decoder knows these orders. We call a quantity \emph{known} if the decoder can compute it from the record. For a quantity associated with a point $x$, this means that the decoder can compute it from $x$ and the record. Let $S$ be a nonempty sample, let $f$ be the first row of $A_k$ whose concept is consistent with $S$, and consider the sample path of $S$ and $f$, with terminal level $t$, departure groups $S_i$ and word $P$.

\paragraph{The path.}
The record retains an example of $S$ at a location $z$ in the terminal node. It also contains the level $t$ and a flag for the reason of the stop, and, if the path stopped because at least two outgoing children are occupied, it retains one example in each of two of them. By \cref{lem:interface}(ii), the nodes of the path, the departure level of every point, and the starts of the points of $S_t$ are known. For $i>t$, the starts of the points of $S_i$ are known as soon as the step bit at level $i$ is known.

\paragraph{Zero representatives.}
The \emph{key} of a location with label zero is the key of its start through level $k$. Scan the groups $S_t,S_{t+1},\ldots,S_k$ in this order, each group in the fixed order of the domain, and retain the first example with label zero of every key not seen before, until $p$ distinct keys are represented. The retained examples are the \emph{zero representatives}. For each group $S_i$ with $i>t$ that contains one, the record also contains the step bit at level $i$.

\paragraph{Few keys.}
Suppose first that fewer than $p$ distinct keys occur. Then the key of every location with label zero is represented, and by \cref{lem:interface}(iii), it is represented in the group of this location, since locations in different groups have different keys. The decoder outputs zero at a point $x$ if, for the departure level $i$ of $x$, the group $S_i$ contains a representative and the start of $x$ is a history whose key equals the key of a representative in $S_i$; otherwise it outputs one. At the locations of $S$, the starts that this rule needs are known from the terminal data and the saved step bits. Every location of $S$ with label zero satisfies the condition, and by \cref{lem:interface}(iii), every location of $S$ that satisfies it has the label of the representative, which is zero. So the output agrees with $S$.

\paragraph{The cutoff and the dense record.}
Otherwise, let $b$ be the departure level of the $p$-th representative, which is the largest departure level of a representative; we call $b$ the \emph{cutoff}. All groups below $b$ were scanned completely, so the rule for few keys already recovers their labels. The scan may have stopped partway through $S_b$. We still need the labels at and above $b$.

The representatives give $p$ pairwise separated starts at levels at most $b$, so by \cref{obs:vc-ordinary}, every switch recorded above $b$ is ordinary, and $P$ preserves these starts. Let $I$ be the window containing $b$. The record contains the string of \cref{prop:dense}, the \emph{dense record}, which gives the type of every batch and all letters above $b$ in $I$ or in dense batches. A level above $b$ carries a letter of $P$ if and only if its step is switched. Hence the step bits at all levels above $b$ are known, except in the singleton batches of the windows after $I$. The letters of $P$ in these batches are the only letters of $P$ above $b$ that are not known, and we call them \emph{unspecified}.

\paragraph{Order witnesses.}
The dense record marks the singleton batches after $I$, but not the levels of their letters, so the decoder cannot yet tell whether such a letter acts on a given sampled point. Consider a singleton batch in a window $J$ after $I$, and let $(j,c)$ be its unspecified letter; all other levels of the batch carry home steps. If some location of $S$ departs at level $j$, the record retains one such example and an equality flag, and we put $j_0=j$. Otherwise, if some location of $S$ departs at a level of the batch below $j$, the record retains one that departs at the largest such level, and $j_0$ is the level just above it; if there is none, a flag records this case, and $j_0$ is the first level of the batch. The retained example is the \emph{order witness}, and $j_0$ is the \emph{surrogate level}; it is known. By the choice of $j_0$, no departure level of $S$ lies in $[j_0,j)$, and $j_0$ is a departure level of $S$ only if $j_0=j$. Thus, for a location $x$ of $S$ that departs in this batch, the step at its departure level is switched exactly when $x$ departs at $j_0$, and $(j,c)$ acts on $x$ exactly when $x$ departs below $j_0$. In particular, the decoder can compute the start of $x$.

\paragraph{Hidden observations.}
Recall that a singleton batch of $P$ can be dense in the history of a sampled point. This happens when the unspecified letter acts on the point and its start already contains a letter of the batch. Only then can the unspecified letter affect a test. Here and below we compute the tests with formal replay, so that the inputs of every test depend only on the start and the letters, not on the outcomes of earlier tests.

\begin{claim}\label{cl:vc-singleton}
Let $(j,c)$ be the unspecified letter of a singleton batch in a window $J$ after $I$, and let $x$ be a location of $S$ whose start is a history. The letter $(j,c)$ enters no test on $x$ unless $x$ departs at a level $m<j$ of the same batch and its start ends with a letter of level $m$. When these two conditions hold, $(j,c)$ can enter the tests on $x$ only in the following ways, and all their other inputs are known.
\begin{enumerate}[label=(\alph*)]
\item The immediate test at the query $(m,j,c)$.
\item The delayed test at the query $(m,j,c)$, which is made only if the start has a single letter in the batch of $j$.
\item The scalar of $J$, which equals $a\,\xi(j,c)+y$ for known $a,y\in\F$. The tests that read it are exactly the tests at the first $\min\{D(J),h\}$ queries of the list $u_1,\ldots,u_h$ that \cref{lem:query-order} gives for $J$, where $D(J)$ is the number of dense batches of the history of $x$ in $J$.
\end{enumerate}
\end{claim}

\begin{proof}
A letter acts only on the points that depart below its level, so let $x$ depart below $j$. If $x$ departs in an earlier batch, then $(j,c)$ is the only letter of its batch in the history of $x$, since $P$ has no other letter there and the letters of the start lie below this batch. The same holds if $x$ departs at a level $m<j$ of the batch and its start is $\beta_m$. In both cases, the switch at $(j,c)$ makes no test on $x$, no later letter forms a query with $(j,c)$, and the batch of $(j,c)$ is not dense, so $(j,c)$ is neither retained nor the last letter of a dense batch. Since the tests read the letters of a history only through their queries, the retained words, and the positions and last letters of the dense batches, $(j,c)$ enters none of the tests on $x$. By \cref{lem:interface}(iv), the remaining case is that $x$ departs at a level $m<j$ of the batch and its start ends with a letter of level $m$; this start is known, as shown above. Every other unspecified letter lies in a batch other than the batch of the departure level of $x$, so by the first part, applied to this letter, it enters none of the tests on $x$.

Since $P$ has no other letter in the batch of $j$, the letter $(j,c)$ directly follows the start in the history of $x$. The switch at $(j,c)$ makes the immediate test at the query $(m,j,c)$, and by \eqref{eq:immediate-test}, its field element is formed from the key of the start and the letters of the start in $J$; so it is known. If the start has a single letter in the batch, then $(j,c)$ becomes the second letter there, and the switch may also make the delayed test at $(m,j,c)$. The ordinal of the batch among the dense batches of $J$, the window whose scalar this test reads, if any, and this scalar are determined by the start, since all earlier letters of the history belong to the start. So the field element of this delayed test is known as well. This gives (a) and (b).

Since $(j,c)$ is the last letter of its batch in the history of $x$, it is not retained, and the later immediate tests do not depend on it. It enters the later delayed tests only through the vector $V(J)$ of $x$, at the position of its batch. All other positions of this vector are known. Below the batch of $j$, they come from the start. Above it, they come from the dense batches of $P$ in $J$, and they are zero at the empty and singleton batches of $P$, since such a batch contains at most one letter of the history of $x$ and is not dense. As $F_{K_x(e_J)}$ has degree at most one in each variable, the scalar of $J$ equals $a\,\xi(j,c)+y$ for known $a,y\in\F$. By \cref{lem:query-order}, applied to the history of $x$, this scalar is read exactly by the first $\min\{D(J),h\}$ queries of the list of $J$. The number $D(J)$ is known, and so is the list, since it depends only on the dense batches after $J$. This gives (c), and shows that all other inputs of the tests on $x$ are known.
\end{proof}

Now let $x$ be a location of $S$ that departs at a level at least $b$ and whose start is a history. Every switch that acts on $x$ lies above $b$ and is therefore ordinary. Thus $x$ has label one if and only if some test on $x$ fails. This remains true under formal replay, which agrees with the actual computation up to the first failure. By \cref{cl:vc-singleton}, the only test values that may still be unknown are those in (a)--(c) for the unspecified letter, if any, in the batch where $x$ departs. At most three observations suffice to tell whether any of these tests fails.

For each test in (a) and (b) that is made, we use the direct context $(m,y)$ with threshold one, where $y$ is the field element of the test. If $a\ne0$ in (c), a single observation at the affine context $(a,y)$ with threshold $\min\{D(J),h\}$ records whether any test reading this scalar fails. If $a=0$, the scalar and all the test values in (c) are known. These observations, taken for the window $J$ and its list $u_1,\ldots,u_h$ in the sense of \cref{sec:vc-candidates}, are the \emph{hidden observations} of $x$. The decoder knows the observations themselves. What it may lack is the value of the letter at each of them. Thus the label of $x$ is one if and only if one of its known test values is one or the unspecified letter has the value one at one of its hidden observations.

\paragraph{Local examples.}
For each window $J$ after $I$, take the list $u_1,\ldots,u_h$ given by \cref{lem:query-order}. For each singleton batch $i$ of $J$, let $O_i$ consist of the hidden observations of the locations of $S$ that depart in $i$. Apply \cref{lem:positive-local} to $J$ with this list, these batches, their unspecified letters and the sets $O_i$. For each observation in the resulting sets $O'_i$, the record retains one example of $S$ that gives rise to it, called a \emph{local example}. Three \emph{origin flags} per local example indicate which of its hidden observations are retained. Every retained observation is positive, so its value need not be recorded; in particular, every local example has label one.

\paragraph{Decoding.}
For each local example, the decoder computes the hidden observations of its location. The departure level gives the batch $i$, and the origin flags tell which observations to include in $O'_i$. Thus the decoder can form the function $\hat f_i$ of \cref{lem:positive-local} without knowing $O_i$.

It then outputs at a point $x$ as follows. If $x$ departs below $b$, it uses the rule for few keys; this rule is correct at the locations of $S$ that depart below $b$, by the same argument, since all groups below $b$ were scanned completely. If $x$ departs at or above $b$, the decoder computes its start from the record. This gives the correct start whenever $x$ occurs in $S$. The output is one if the computed start is $\star$, and otherwise it is the maximum of the known test values of $x$ and of $\hat f_i$ at the hidden observations of $x$, where $i$ is the batch of the departure level of $x$. We take this maximum to be zero if there are no such values. By \cref{lem:positive-local}, $\hat f_i$ agrees with the unspecified letter of batch $i$ at all hidden observations of locations of $S$, so the output agrees with $S$.

Since the decoder does not know which points occur in $S$, it applies the same rule wherever it needs a start. Outside the sample the computed start may differ from the actual start. At every point where a rule needs a start and this computation gives none, or a rule is otherwise undefined, the output is one; as shown above, this happens at no location of $S$. For the empty sample and for records that arise from no sample, the output is a fixed value.

\paragraph{Size of the record.}
The record retains at most three examples in the terminal node, $p=10^4r$ zero representatives, at most $r$ order witnesses, and at most $(\Delta+4000)W$ local examples in each of the at most $\lceil r/W\rceil$ windows after $I$; this is $O(r)$ examples. Its bits are the level $t$ and the flag for the stop, at most $p$ step bits, the dense record of $p+2r+o(r)$ bits, the flags of the singleton batches after $I$, three origin flags for each local example, and a constant number of bits for each retained example that indicate all its roles. As in the proof of \cref{prop:dense}, these blocks are written in a fixed order, each preceded by its length in binary with $2\log_2r$ bits. There is a constant number of blocks, each of fewer than $r^2$ bits, so the lengths add $O(\log r)$ bits, and altogether the record has $O(r)$ bits. This proves the first assertion of \cref{thm:record}; the second was derived from it after the statement of the theorem.
\end{proof}

\subsubsection{Prescribing the VC Dimension}\label{sec:vc-prescribe}

By \cref{thm:record}, $\VC(\cH_r)<C_*r$ for every sufficiently large power of two $r$ and every admissible tuple. To obtain VC dimension exactly $d$, we add a cube on new points. This preserves the lower bounds on teaching.

Given a sufficiently large integer $d$, let $r$ be the largest power of two with $C_*r\le d$, so that $d/(2C_*)<r\le d/C_*$, and let $\cH_r$ be the class of an admissible tuple; for \cref{thm:main}, we take the first admissible tuple of the search in \cref{sec:admissible}. Compute $d'=\VC(\cH_r)$ by enumeration; then $d'<C_*r\le d$. Let $Y$ be a set of $d-d'$ new points, the \emph{cube coordinates}. For $h\in\cH_r$ and $\chi\in\{0,1\}^Y$, let $(h,\chi)$ be the function on $\cX\cup Y$ that agrees with $h$ on $\cX$ and with $\chi$ on $Y$, and let $\cH_d=\{(h,\chi):h\in\cH_r,\ \chi\in\{0,1\}^Y\}$. For every set $Z\subseteq\cX\cup Y$, the restrictions of the members of $\cH_d$ to $Z$ are exactly the combinations of a restriction of a member of $\cH_r$ to $Z\cap\cX$ with an arbitrary labeling of $Z\cap Y$. Hence $Z$ is shattered by $\cH_d$ if and only if $Z\cap\cX$ is shattered by $\cH_r$, and $\VC(\cH_d)=d'+(d-d')=d$.

For $\chi\in\{0,1\}^Y$, the \emph{fiber} $\{(h,\chi):h\in\cH_r\}$ is a copy of $\cH_r$ whose members agree on $Y$. Thus examples on $Y$ distinguish no two members of a fiber, and the lower bounds pass from $\cH_r$ to $\cH_d$. Indeed, let $T$ be a teaching set for $(h,\chi)$ in $\cH_d$. Its examples on $\cX$ form a teaching set for $h$ in $\cH_r$, since a member $h'\ne h$ of $\cH_r$ consistent with them would make $(h',\chi)$ consistent with $T$. Moreover, $T$ must contain the example at each point of $Y$, since changing a single value of $\chi$ gives another concept in $\cH_d$. Conversely, these examples together with a teaching set for $h$ in $\cH_r$ suffice. Hence, by \cref{prop:td},
\[
\TD\bigl((h,\chi),\cH_d\bigr)=\TD(h,\cH_r)+|Y|\ge k,\qquad\RTD(\cH_d)\ge\min_{g\in\cH_d}\TD(g,\cH_d)\ge k.
\]
Similarly, restricting a non-clashing map on $\cH_d$ to a fiber and deleting its examples on $Y$ gives a non-clashing map on $\cH_r$ of no larger cost, since two members of a fiber disagree only on $\cX$. Thus the average cost over every fiber is at least $\NCTDavg(\cH_r)$. All fibers have $|\cH_r|$ members, so averaging over the fibers and using \eqref{eq:nctd-rtd} and \cref{thm:nctd}, we get
\[
\NCTD(\cH_d)\ge\NCTDavg(\cH_d)\ge\NCTDavg(\cH_r)\ge\frac{(1-\varepsilon)k}2.
\]

Since a teaching set remains a teaching set in every subclass containing its concept, we have $\RTD(\cH_d)\le\max_{g\in\cH_d}\TD(g,\cH_d)\le2k+d$. For the positive non-clashing map of \cref{thm:nctd}, it suffices to add only the positive examples on $Y$. Within each fiber the original examples suffice. Two members of different fibers disagree at some $y\in Y$, so one of their sets contains $(y,1)$. Hence $\NCTDp(\cH_d)\le2k+d$. Thus all these teaching parameters of $\cH_d$ are of order $d^2$.

\begin{proof}[Proof of \cref{thm:main}]
Let $d$ be sufficiently large, and take for the class of \cref{thm:main} the class $\cH_d$ above, on the domain $\cX\cup Y$. It is produced by a deterministic finite procedure: the admissible tuple is found by the exhaustive search of \cref{sec:admissible}, the graphs and the palettes are given by finite-field formulas, and $d'$ is computed by enumeration. We have shown that $\VC(\cH_d)=d$. Since $r>d/(2C_*)$, we have $k=r^2>d^2/(4C_*^2)$. By the bounds above, every member of $\cH_d$ has teaching dimension at least $k$ in $\cH_d$, $\RTD(\cH_d)\ge k$, and $\NCTD(\cH_d)\ge\NCTDavg(\cH_d)\ge(1-\varepsilon)k/2\ge k/4$. Therefore the theorem holds with $c=1/(16C_*^2)$.
\end{proof}

\section*{Acknowledgments}

Steve Hanneke acknowledges support by grant no.\ 2024243 from the United States--Israel Binational Science Foundation (BSF).

\section*{AI Disclosure}

All of the results emerged through an extensive iterative process involving the authors and ChatGPT 6.3 Astra. The manuscript was subsequently written by the authors with additional assistance from Claude, ChatGPT, and Gemini. The authors take full responsibility for all content in the paper.

\clearpage

\phantomsection
\addcontentsline{toc}{section}{References}
\bibliography{references}

\clearpage

\appendix

\section{Sample Compression}\label{app:compression}

This appendix contains our results on sample compression. \Cref{app:stable} proves \cref{thm:compression}. \Cref{app:orders} considers reconstruction functions that fix several orders on $\cH_d$ in advance and return, in one of these orders, the first few concepts consistent with the retained examples. If such a function recovers every concept of $\cH_d$ from $O(d)$ examples of its full sample, then the number of orders times the number of returned concepts is $2^{\Omega(d^2)}$. \Cref{app:proper-unlabeled} gives a small class that has no proper pure unlabeled scheme of any size.

\subsection{Stable and Unrestricted Sample Compression}\label{app:stable}

The lower bound of \cref{thm:compression} follows quickly from the average non-clashing bound of \cref{sec:nctd}, and we prove it first. Most of the rest of this subsection constructs the schemes of parts (ii) and (iii). The main step is a proper labeled scheme for $\cH_r$ that retains $O(r)$ examples and uses $O(r)$ auxiliary bits (\cref{thm:proper}), which we obtain by refining the record of \cref{thm:record}. Padding extends this scheme from $\cH_r$ to $\cH_d$, and a general conversion (\cref{lem:unlabeled}) then removes its labels and auxiliary bits. Finally, we derive from \cref{thm:dense} that every scheme for $\cH_d$ that retains $O(d)$ examples is unstable at almost every full sample (\cref{cor:local-instability}).

\paragraph{Stable schemes.}
Let $\cH\subseteq\{0,1\}^{\cX}$ be any class on a finite domain; we return to $\cH_d$ in \cref{cor:stable}. Recall from \cref{sec:results} that a labeled compression scheme $(\kappa,\rho)$ for $\cH$ keeps from every sample $S$ some of its examples, possibly together with a message from a fixed finite alphabet. As in \cref{sec:vc}, the retained examples and the message form the record $\kappa(S)$, and for a set $S'$ of examples, we write $\kappa(S)\subseteq S'$ if all retained examples belong to $S'$. Formally, the scheme is stable if, for every sample $S$ and every set $S'$ of examples,
\begin{equation}\label{eq:stability}
\kappa(S)\subseteq S'\subseteq S\quad\Longrightarrow\quad\rho(\kappa(S'))=\rho(\kappa(S)).
\end{equation}
As noted in \cref{sec:results}, the stability of Bousquet et al.\ \cite{BHMZ20} implies \eqref{eq:stability}: if removing from a sample one example that is not retained never changes the record, then the examples of $S\setminus S'$ can be removed one at a time, so $\kappa(S')=\kappa(S)$. A \emph{randomized} scheme draws a random seed $\zeta$, which both functions see, and then applies a labeled compression scheme $(\kappa_\zeta,\rho_\zeta)$ for $\cH$, so it is consistent for every seed. It is \emph{seed-wise stable} if $(\kappa_\zeta,\rho_\zeta)$ is stable for every seed $\zeta$.

A stable scheme can always dispense with side information. Indeed, let $T$ be the set of examples retained from $S$. Taking $S'=T$ in \eqref{eq:stability} gives $\rho(\kappa(T))=\rho(\kappa(S))$. We may therefore discard the message and reconstruct from $T$ simply by applying the original scheme to $T$ itself. This leaves both the retained examples and the reconstructed function unchanged on every sample, so it preserves stability and properness.

In a stable scheme, the sets of examples retained from full samples form a non-clashing map. A clash would force the scheme to reconstruct two distinct concepts from the same sample.

\begin{lemma}\label{lem:stable-nonclashing}
Let $(\kappa,\rho)$ be a stable labeled compression scheme for $\cH$, possibly improper and with any finite alphabet. For $h\in\cH$, let $T_h$ be the set of examples retained in $\kappa(S_h)$. Then $h\mapsto T_h$ is a non-clashing map on $\cH$.
\end{lemma}

\begin{proof}
For every $h\in\cH$, the function $\rho(\kappa(S_h))$ agrees with the full sample $S_h$, so $\rho(\kappa(S_h))=h$. Let $h,g\in\cH$ be distinct, and suppose that both are consistent with $T=T_h\cup T_g$, that is, $T\subseteq S_h\cap S_g$. Since $\kappa(S_h)\subseteq T\subseteq S_h$, stability gives $\rho(\kappa(T))=\rho(\kappa(S_h))=h$, and since $\kappa(S_g)\subseteq T\subseteq S_g$, it also gives $\rho(\kappa(T))=g$. Thus $h=g$, a contradiction.
\end{proof}

The same proof applies to ordered samples. Fix an order on $\cX$ and list the examples of each sample accordingly. Then $T$ is a common subsequence of $S_h$ and $S_g$ whenever $T\subseteq S_h\cap S_g$.

Together with the average non-clashing bound, the lemma gives part (i) of \cref{thm:compression}. Recall that $\cH_d$ is the class of VC dimension $d$ constructed in \cref{sec:vc-prescribe}.

\begin{corollary}\label{cor:stable}
Let $c>0$ be the constant obtained in the proof of \cref{thm:main}, and let $d$ be sufficiently large. The following hold, even for improper schemes with any finite alphabet.
\begin{enumerate}[label=(\roman*)]
\item Every stable labeled compression scheme $(\kappa,\rho)$ for $\cH_d$ satisfies
\[
\frac1{|\cH_d|}\sum_{h\in\cH_d}|\kappa(S_h)|\ge cd^2.
\]
\item Every seed-wise stable randomized scheme for $\cH_d$ satisfies
\[
\max_{h\in\cH_d}\mathbb{E}\,|\kappa_\zeta(S_h)|\ge cd^2.
\]
\end{enumerate}
\end{corollary}

\begin{proof}
By \cref{lem:stable-nonclashing}, the average in (i) is the average cost of a non-clashing map on $\cH_d$, so it is at least $\NCTDavg(\cH_d)$. The proof of \cref{thm:main} in \cref{sec:vc-prescribe} shows that $\NCTDavg(\cH_d)\ge k/4\ge cd^2$, which proves (i). For (ii), part (i) applies to $(\kappa_\zeta,\rho_\zeta)$ for every fixed seed $\zeta$. Taking the expectation over $\zeta$ and exchanging it with the finite average over $h$, we obtain
\[
\max_{h\in\cH_d}\mathbb{E}\,|\kappa_\zeta(S_h)|
\ge\frac1{|\cH_d|}\sum_{h\in\cH_d}\mathbb{E}\,|\kappa_\zeta(S_h)|
=\mathbb{E}\biggl[\frac1{|\cH_d|}\sum_{h\in\cH_d}|\kappa_\zeta(S_h)|\biggr]\ge cd^2.
\qedhere
\]
\end{proof}

\paragraph{Proper labeled compression.}
We now turn to the upper bounds. Our aim is to reconstruct a member of $\cH_r$ that agrees with the sample, using only $O(r)$ examples and $O(r)$ auxiliary bits. We keep most of the record of \cref{thm:record}, but its decoder takes three shortcuts that may prevent the reconstruction from being proper. First, it replaces each unspecified letter by a function of \cref{lem:positive-local}, which need not be the function $f_{j,c}$ of any letter $(j,c)$. Second, below the cutoff it never reconstructs the word of the path, and it decides the labels by comparing keys with those of the zero representatives. Third, it never chooses homes. A row of $A_k$ whose sample path passes through the same nodes needs, at every switched step, a home that provides the right triple to the child that the path follows, and at the terminal node it needs a whole local row.

For each unspecified letter, we seek a replacement in the same batch. Its level must compare in the same way with every departure level of the sample, and the replacement must agree with the original letter on every hidden observation of the batch. One further condition on the tables lets us do this (\cref{lem:predecessor,prop:singletons}). We complete the word up to the cutoff so that it preserves the starts of the zero representatives and agrees with the recorded step bits. This preserves the histories of all sampled points with label zero. It may also preserve the histories of some points with label one. A whitelist at a single level turns these latter histories into $\star$.

Finally, we use sample locations to name homes. A single number in $[0,1)$, specified by at most one retained location and a flag, selects a provider at every switched level. Each sample location rules out at most one provider at its departure level. To ensure that a simultaneous choice is possible, we stop the path early if it reaches a node with too many sample locations. At such a node, a few of these locations suffice to describe a suitable local row.

\paragraph{Predecessor lists.}
How can we specify the first letter in a list that agrees with all the observations? Every earlier letter disagrees with at least one of them. In the case of interest, each such disagreement occurs where the letter has value one and the required value is zero. We give one such observation for each of the $\Delta$ letters immediately preceding the desired letter, provided there are that many. The following condition ensures that few letters can have predecessors with these properties.

Fix a window $I$ and a list $u_1,\ldots,u_h$ of $h\le W$ distinct queries in later windows, so that the contexts, observations and values of \cref{sec:vc-candidates} are defined. Recall that $\Delta=200$, that a letter is positive on an observation if its value there is one, and that in every context the value is nondecreasing in the threshold. We order each $\Sigma_i$ by level and then by color; this order does not depend on the tables. For every batch $i$ of $I$, choose the following data:
\begin{enumerate}[label=(\roman*)]
\item an interval of levels of $i$, possibly empty; the letters of $\Sigma_i$ with levels in this interval are \emph{allowed};
\item fewer than $\Delta$ distinct \emph{prescribed} contexts, each with a lower and a higher threshold;
\item a sequence of $\Delta$ observations whose contexts are not prescribed (the contexts may repeat).
\end{enumerate}
Let $\mathcal{L}_i$ be the list, in the order of $\Sigma_i$, of the allowed letters whose value at every prescribed context is zero at its lower threshold and one at its higher threshold. Write $\mathcal{L}_i=(a_1,\ldots,a_s)$. For $q>\Delta$, the $\ell$-th immediate predecessor of $a_q$ is $a_{q-\ell}$, for $\ell\in[\Delta]$. The \emph{predecessor list} $\Pi_i$ consists of the letters $a_q$ with $q>\Delta$ for which $a_{q-\ell}$ is positive on the $\ell$-th observation in (iii) for every $\ell\in[\Delta]$. We say that the tables satisfy the \emph{predecessor condition} if, for every window $I$, every list $u_1,\ldots,u_h$ as above and every choice of the data,
\begin{equation}\label{eq:appA1a-predecessor}
\sum_{i}|\Pi_i|\le2\cdot10^6\,W,
\end{equation}
where the sum ranges over the batches $i$ of $I$.

\begin{lemma}\label{lem:predecessor}
For a uniformly random injection $\xi$ and the random mask of \cref{lem:preservation}, the predecessor condition holds with probability tending to one. In particular, for every sufficiently large $r$, some admissible table tuple satisfies the predecessor condition.
\end{lemma}

We can now state the upper bound for $\cH_r$.

\begin{theorem}\label{thm:proper}
If the table tuple is admissible and satisfies the predecessor condition, then $\cH_r$ has a proper labeled compression scheme that retains $O(r)$ examples and uses $O(r)$ auxiliary bits.
\end{theorem}

We first show how the predecessor condition is used (\cref{prop:singletons}), then prove \cref{lem:predecessor}, and finally, after three facts about naming vertices, prove \cref{thm:proper}.

\paragraph{Actual letters.}
Let $S$ be a sample whose record in \cref{thm:record} contains $p$ zero representatives, let $b$ be the cutoff, and let $P$ be the word of the path. Recall from the proof of \cref{thm:record} that the record determines every letter of $P$ above $b$ except the unspecified letters, that is, the letters of the singleton batches in the windows after the window containing $b$. Let $(j,c)$ be an unspecified letter. The record also determines its surrogate level $j_0\le j$, and either $j_0=j$ and some location of $S$ departs at level $j$ (the \emph{equality case}), or no location of $S$ departs at a level in $[j_0,j]$.

Recall from \cref{cl:vc-singleton} and the discussion after it that the label of a sampled point departing at or above $b$ depends on $(j,c)$ only through the values of this letter at the hidden observations of the point. The decoder computes the observations from the point and the record. Those for $(j,c)$ come only from points that depart below $j$ in its batch. We call them the \emph{hidden observations of the batch}. The \emph{hidden label} of an observation is the value of $(j,c)$ there. It is one if and only if some test described by the observation fails under formal replay. This label may differ from the label of the sampled point. For instance, if the immediate test passes and the delayed test at the same query fails, the observation for the immediate test has hidden label zero, yet the point has label one.

A hidden observation is \emph{positive} or \emph{negative} according as its hidden label is one or zero. A letter \emph{agrees} with it if its value there is the hidden label.

For the batch of $j$, take the interval in (i) of the predecessor condition to be $\{j\}$ in the equality case. Otherwise, allow all levels in the batch at or above $j_0$. A letter is \emph{consistent} if it is allowed and agrees with every hidden observation of the batch. The letter $(j,c)$ is consistent, since the hidden labels are its own values. Let $(j',c')$ be the first consistent letter in the order of the batch. Since $(j,c)$ is consistent and letters are ordered by level first, we have $j_0\le j'\le j$, and $j'=j$ in the equality case. Consequently, $j'$ and $j$ compare in the same way with every departure level of $S$: in the equality case they are equal, and otherwise no departure level lies in $[j_0,j]$. We will see in the proof of \cref{thm:proper} that $(j',c')$ can therefore take the place of $(j,c)$, and the next proposition shows that a few more examples determine it.

\begin{proposition}\label{prop:singletons}
Assume that the table tuple is admissible and satisfies the predecessor condition. Then $O(r)$ examples of $S$ and $O(r)$ bits, in addition to the record of \cref{thm:record}, determine the letter $(j',c')$ for every unspecified letter $(j,c)$. Here $(j',c')$ is the first consistent letter defined above, so it agrees with every hidden observation of the batch of $j$, and $j'$ and $j$ compare in the same way with every departure level of $S$.
\end{proposition}

\begin{proof}
Fix an unspecified letter $(j,c)$, let $i$ be its batch and $I$ the window of $i$, and let $u_1,\ldots,u_h$ be the list that \cref{lem:query-order} gives for $I$. This list depends only on the dense batches after $I$ and their first two letters, which the dense record gives, and the hidden observations of the batch are observations with respect to it (\cref{cl:vc-singleton}(c)). The decoder uses only the parts of the record of \cref{thm:record} needed to recover the nodes of the path and to compute the start and hidden observations of a given location of $S$ that departs in this batch. It does not use the local examples of that record. A context is \emph{positive} if some hidden observation of the batch in this context is positive.

In each case below, the decoder uses a few hidden observations and their hidden labels to form a list of allowed letters, the \emph{candidates}. We explain at the end how to record these observations. For every inconsistent candidate we also retain a hidden observation with which it disagrees. We call these observations \emph{elimination witnesses}. The decoder returns the first candidate, in the order of $\Sigma_i$, that agrees with every retained observation of the batch. It therefore suffices to include $(j',c')$ among the candidates. This letter agrees with every retained observation, and the elimination witnesses rule out every earlier candidate.

\emph{Case 1: there are at least $\Delta$ positive contexts.} Retain one positive hidden observation in each of $\Delta$ positive contexts; these are the \emph{defining} observations. The candidates are the allowed letters that are positive on all defining observations. A consistent letter agrees with the defining observations, so it is positive on them; in particular, $(j',c')$ is a candidate. All candidates belong to the set $\Theta_i$ of \cref{lem:positive-candidates} formed with the defining observations.

\emph{Case 2: there are fewer than $\Delta$ positive contexts.} In every positive context, retain the positive hidden observation with the smallest threshold, and the negative hidden observation with the largest threshold if there is one; these are the defining observations. We prescribe these contexts, taking the threshold of the retained positive observation as the higher threshold and that of the retained negative observation as the lower one. If there is no negative observation, we take the lower threshold to be zero, where every letter has value zero. By monotonicity, agreement at the two thresholds gives agreement at every observed threshold in the context.

Thus $\mathcal{L}_i$ consists precisely of the allowed letters that agree with all hidden observations in the positive contexts. In particular, $(j',c')$ belongs to $\mathcal{L}_i$. Every letter preceding it in this list is inconsistent. Where can it disagree? Only in an unprescribed context, where all hidden observations are negative. It must therefore be positive on some negative hidden observation in such a context.

If $(j',c')$ has fewer than $\Delta$ predecessors in $\mathcal{L}_i$ (\emph{Case 2a}), the candidates are the first $\Delta$ members of $\mathcal{L}_i$, or the whole list if it is shorter.

Otherwise (\emph{Case 2b}), for each $\ell\in[\Delta]$ retain a negative hidden observation in an unprescribed context on which the $\ell$-th immediate predecessor of $(j',c')$ is positive. Call it the $\ell$-th \emph{predecessor observation}. Taking these observations as the sequence in (iii), we see that $(j',c')$ belongs to the predecessor list $\Pi_i$. We take this list as our set of candidates.

\emph{Recording the observations.} Every retained observation is a hidden observation of a location of $S$ that departs in the batch $i$, and the record retains the example of $S$ at one such location, which we again call a local example. A local example has at most three hidden observations, which come from the immediate test, the delayed test and the window scalar of \cref{cl:vc-singleton}. A constant number of bits say which of them are retained, and give for each retained one its hidden label and its roles (defining observation, elimination witness or predecessor observation); $\Delta$ further bits mark the positions $\ell$ at which it serves as the $\ell$-th predecessor observation, since one observation may serve at several positions. The hidden label must be recorded, since it need not equal the label of the location. A constant number of bits for each unspecified batch give its case. The decoder computes the candidates from the defining and predecessor observations alone, so the elimination witnesses do not change them. The batch of a local example is the batch of its departure level, so no batch index is recorded, and the decoder computes all lists itself.

\emph{Counting.} Apart from the elimination witnesses of Cases 1 and 2b, a batch retains at most $3\Delta$ observations: $\Delta$ defining ones in Case 1, and in Case 2 fewer than $2\Delta$ defining ones together with fewer than $\Delta$ elimination witnesses (Case 2a) or $\Delta$ predecessor observations (Case 2b). All batches of the window $I$ use the same list $u_1,\ldots,u_h$. By \cref{lem:positive-candidates}, applied to the batches of $I$ in Case 1 with their defining observations, the candidates of these batches, and hence their elimination witnesses, number at most $4000W$. By the predecessor condition, applied with the data above in the batches of $I$ in Case 2b and with the empty interval in the other batches of $I$, the elimination witnesses of Case 2b number at most $2\cdot10^6W$. Hence at most $(2\cdot10^6+4000+3\Delta)W$ observations are retained in each window. There are at most $\lceil r/W\rceil$ windows and at most $r$ unspecified batches, so the record retains $O(r)$ local examples, each with a constant number of bits, and $O(r)$ further bits.
\end{proof}

The proof of \cref{lem:predecessor} is similar to that of \cref{lem:positive-candidates}. A member of a predecessor list certifies that $\Delta$ letters are positive on given observations. For fresh mask entries, this has probability at most $\eta^\Delta\le r^{-66}$, where $\eta=r^{-1/3}$. This is far smaller than $1/|\Sigma|=r^{-14}$, so it pays for the choice of the member in a union bound, and the data have only $r^{O(W)}$ choices. The difficulty is that the tables themselves determine the predecessors in $\mathcal{L}_i$. We expose the tables one letter at a time and track a weight that grows with each positive test on a predecessor.

\begin{proof}[Proof of \cref{lem:predecessor}]
Recall that the entries of the mask are independent, and that an entry at a query of gap $g$ equals one with probability $1-e^{-\nu(g)}\le\nu(1)$. Recall also that $W\nu(1)\le\eta$ for large $r$. Put $n=10^4W$, so that $\Delta n=2\cdot10^6W$.

We first reduce the lemma to a statement about $n$ letters. The \emph{support} of a member of $\Pi_i$ is the set of its $\Delta$ immediate predecessors in $\mathcal{L}_i$. Two members of $\Pi_i$ whose positions in $\mathcal{L}_i$ differ by at least $\Delta$ have disjoint supports. Hence, if we repeatedly select the first remaining member of $\Pi_i$ and discard the members that lie fewer than $\Delta$ positions after it, we select at least $|\Pi_i|/\Delta$ members with pairwise disjoint supports. Supports in different batches are disjoint as well. Therefore, if \eqref{eq:appA1a-predecessor} fails for some window, list and data, then there are $n$ letters of the batches of $I$, which we call \emph{selected}, such that each of them belongs to the predecessor list of its batch and their supports are pairwise disjoint.

For the union bound, we fix the window, the list, the data and the $n$ selected letters in advance. To estimate the probability that these letters have the two properties above, we determine their predecessors as we expose the tables. We go through the batches of $I$ in a fixed order. Within each batch we expose the letters in decreasing order, so that we reach a selected letter before any of its predecessors. At each letter, we first reveal its embedding, and then the mask entries at its prescribed contexts, which decide whether it belongs to $\mathcal{L}_i$. When a selected letter has been reached, the next $\Delta$ members of $\mathcal{L}_i$ to be reached are its immediate predecessors, and we test the $\ell$-th of them on the $\ell$-th observation of the sequence, that is, we reveal the mask entries that determine its value there. These are the \emph{designated tests}. A selected letter may itself be the $\Delta$-th immediate predecessor of the selected letter reached before it; it then receives its designated test first, and the designated tests of its own predecessors follow.

We stop and call the exposure \emph{rejected} as soon as we find that a selected letter does not lie in $\mathcal{L}_i$, that a selected letter is one of the first $\Delta-1$ immediate predecessors of another selected letter (so that their supports intersect), or that a batch ends before all designated tests of one of its selected letters have been made. Until the exposure is rejected, every letter receives at most one designated test, and whether it receives one, and on which observation, depends only on the letters exposed before it and on whether it belongs to $\mathcal{L}_i$. If the selected letters have the two properties above, then the exposure is not rejected and all $\Delta n$ designated tests are positive.

A designated test reads fresh mask entries unless two affine values coincide. A letter $(j,c)$ of a batch $i$ has an \emph{affine value} $a\,\xi(j,c)+y$ at every affine context $(a,y)$ among the prescribed contexts of $i$ and the contexts of the sequence of $i$; there are at most $2\Delta$ such contexts. We call the letter \emph{bad} if one of its affine values equals an affine value of a letter exposed earlier, or if two distinct affine contexts give it the same value. Given the past, the embedding of the letter is uniform on the at least $|\F|-|\Sigma|$ elements that were not used before. There are at most $2\Delta|\Sigma|$ earlier affine values, and each equation $a\xi+y=y'$, or $a\xi+y=a'\xi+y'$ with $(a,y)\ne(a',y')$, has at most one solution $\xi$, since $a\ne0$, and since $a=a'$ forces $y\ne y'$. Therefore
\[
\Pr(\text{the letter is bad}\mid\text{past})\le\frac{(2\Delta)^2|\Sigma|+\binom{2\Delta}2}{|\F|-|\Sigma|}\le r^{-230}.
\]
At a letter that is not bad, a designated test reads only mask entries that were not revealed before. Indeed, its context is not prescribed. Hence, at a direct context, the test reads an entry that differs from the entries read at the prescribed direct contexts of the same letter, and entries read at direct contexts of different letters belong to different queries. At an affine context, the test reads entries at an affine value that differs from all earlier affine values and from the other affine values of the current letter. Finally, entries read at direct and at affine contexts belong to queries in different windows. A designated test reads one entry at a direct context or at most $W$ entries at an affine context, each equal to one with probability at most $\nu(1)$. Hence, given the past, the embedding and the prescribed entries of the letter, the test is positive with probability at most $W\nu(1)\le\eta$.

We would like to charge a factor of $\eta$ for each of the $\Delta n$ required positive tests. To allow for bad letters, we track a weight, initially one, as we expose the letters. At a bad letter, it is multiplied by $\eta^{-1}$. At a letter that is not bad and receives a designated test, it is multiplied by $\eta^{-1}$ if the test is positive and by zero otherwise. At every other letter it does not change, and it is set to zero if the exposure is rejected.

Given the past, the expected factor at a letter is at most $r^{-230}\eta^{-1}+1$, since a bad letter has conditional probability at most $r^{-230}$, and at a letter that is not bad the conditional expected factor is at most $\eta\cdot\eta^{-1}=1$. At most $|\Sigma|=r^{14}$ letters are exposed, so the expected final weight is at most $(1+r^{-230}/\eta)^{r^{14}}\le2$. If the exposure is not rejected and all $\Delta n$ designated tests are positive, then each of the $\Delta n$ letters with a designated test contributes the factor $\eta^{-1}$, every other letter contributes a factor of at least one, and the final weight is at least $\eta^{-\Delta n}$. By Markov's inequality, this happens with probability at most $2\eta^{\Delta n}\le2r^{-66n}$.

It remains to take a union bound. A context has at most $rW|\F|+|\F|^2\le r^{513}$ choices, and a threshold at most $W+1\le r$ choices. Hence the data of one batch, namely an interval, the number of prescribed contexts, these contexts with their thresholds, and the sequence of observations, have at most $r^3\cdot\Delta\cdot r^{515(\Delta-1)}\cdot r^{514\Delta}\le r^{210000}$ choices, and the data of a window have at most $r^{210000W}$ choices. As in the proof of \cref{lem:positive-candidates}, the window and the list have at most $r^{17W+1}$ choices, and the selected letters have at most $|\Sigma|^n=r^{14n}$ choices. Hence the predecessor condition fails with probability at most
\[
2r^{210000W+17W+1+14n-66n}=2r^{-309983W+1}=o(1).
\]
The predecessor condition quantifies over all field elements in the contexts, so it does not involve the hash and the polynomials, which are chosen afterward as in \cref{sec:admissible}. Since the conditions of admissibility also hold with probability tending to one for this random choice, the last assertion follows.
\end{proof}

\paragraph{Naming vertices.}
How can the record specify a home at level $i$? A single coordinate of a vertex of $G_i$ lies in $\F_{q_i}$, where $q_i\ge q_0>2^{6k}$. Writing it in full takes more than $6k$ bits, and we have only $O(r)$ auxiliary bits. We therefore name a vertex $v$ by retaining a location whose vertex at level $i$ is $v$.

For a vertex $u$ of $G_i$ and a triple $z\in\Omega_i$, the providers $v$ of $u$ with $Z_v(\tau_u)=z$, in a fixed order, form the \emph{exact list} of $z$ at $u$. By \cref{lem:graph}(ii), it has exactly $R_i$ members, and the exact lists of distinct triples are disjoint.

Recall that a mode is either the ordinary mode or a whitelist. We fix for every mode one mode symbol that represents it: a fixed ordinary symbol for the ordinary mode, and the unique symbol of each whitelist. A \emph{request} consists of a lower row $g\in\cX_{i-1}$, a color $c$ and a mode; its \emph{reserve} at $u$ is the exact list of $(g,c,\alpha)$ at $u$, where $\alpha$ is the fixed symbol of the mode. Distinct requests give distinct triples, so their reserves at $u$ are disjoint. By \eqref{eq:array}, every row of $A_i$ whose home lies in the reserve writes in the child $u$ the copy of $g$ switched by $\sigma_{i,c}$ in this mode. The next three results show how a few retained locations determine the vertices that the scheme needs.

At a node that contains many locations, a triple can be encoded by two of them.

\begin{lemma}\label{lem:appA1a-carrier}
For every level $i$, there is a map $\chi_i$ from the two-element subsets of $\cX_i$ to $\Omega_i$ such that every set of at least $R_i/(2k)$ elements of $\cX_i$ contains, for every $z\in\Omega_i$, a pair that $\chi_i$ maps to $z$.
\end{lemma}

\begin{proof}
We first show that $R_i/(2k)>16Q_i\log(e|\cX_i|)$, that is, $q_i>32kQ_i^2\log(e|\cX_i|)$. By the choice of $q_i$, we have $C_i^4\le q_i<q_0C_i^4$. Moreover, $|\cX_{i-1}|\le Q_i\le C_i$ and $q_0\le C_i$, so $|\cX_i|=2q_i^2|\cX_{i-1}|\le2C_i^{11}$, and $\log(e|\cX_i|)\le\log(2e)+11\log C_i\le C_i$ for large $r$. Since $C_i\ge128kQ_i$, it follows that $q_i\ge C_i^4>32kQ_i^2C_i\ge32kQ_i^2\log(e|\cX_i|)$.

Put $n=\lceil R_i/(2k)\rceil$; it suffices to consider sets of exactly $n$ elements. Choose the values of $\chi_i$ independently and uniformly at random. A fixed set of $n$ elements has $\binom n2\ge n^2/4$ pairs, so for a fixed $z\in\Omega_i$, no pair of the set is mapped to $z$ with probability at most
\[
\Bigl(1-\frac1{Q_i}\Bigr)^{n^2/4}\le\exp\Bigl(-\frac{n^2}{4Q_i}\Bigr)\le(e|\cX_i|)^{-4n},
\]
where the last step uses $n>16Q_i\log(e|\cX_i|)$. Since $Q_i\le C_i\le|\cX_i|$, there are at most $Q_i\binom{|\cX_i|}{n}\le(e|\cX_i|)^{2n}$ choices of the set and of $z$. Hence the expected number of failures is less than one, and some map has the property. We fix the first such map in a fixed order.
\end{proof}

Recall from \cref{sec:td} that the exterior of a provider $v$ of $u$ at $u$ is $N[v]\setminus\{u\}$. The next observation is used twice: to name a provider at the terminal node, and to show that a location of the sample rules out at most one provider along the path.

\begin{observation}\label{obs:appA1a-obstruction}
Let $u$ and $w$ be distinct vertices of $G_i$. At most one provider of $u$ has $w$ in its exterior at $u$, and $u$ and $w$ determine it: if such a provider exists, it is the common neighbor of $u$ and $w$ when $w$ lies on the side of $u$, and it is $w$ otherwise.
\end{observation}

\begin{proof}
Let $v\in N(u)$ satisfy $w\in N[v]\setminus\{u\}$. If $w$ lies on the side of $u$, then $w\ne v$, since $v$ lies on the other side. Thus $w\in N(v)$, and $v$ is a common neighbor of $u$ and $w$, which is unique by \cref{lem:graph}(i). Otherwise $w$ lies on the side of $v$, so $w\notin N(v)$, and hence $w=v$.
\end{proof}

If all occupied children of the terminal node are blank, the decoder may choose any home whose closed neighborhood avoids the occupied children. The next lemma shows how to specify such a home.

\begin{lemma}\label{lem:blank-three}
Let $O$ be a set of vertices of $G(Q)$, and suppose that some vertex $u$ satisfies $N[u]\cap O=\varnothing$. Then there is a vertex $u'$ with $N[u']\cap O=\varnothing$ that is determined by at most three members of $O$ and a constant number of bits.
\end{lemma}

\begin{proof}
Fix an order of $\F_Q$, and call a vertex \emph{free} if its closed neighborhood contains no member of $O$. Suppose first that some point is free, and let $(s,t)$ be the first free point in lexicographic order. We describe $s$ and then $t$.

If $s$ is the first element of $\F_Q$, a flag says so. Otherwise, let $s^-$ be the element before $s$. If $O$ contains a point $(s^-,t')$, this member gives $s^-$, and hence $s$. If not, every point $(s^-,t')$ precedes $(s,t)$, so it is not free, and since it does not belong to $O$, some line of $O$ passes through it. A line contains exactly one point with first coordinate $s^-$, so $O$ contains at least $Q$ lines. None of them passes through $(s,t)$, since $(s,t)$ is free, so their values $as+b$ at $s$ lie in $\F_Q\setminus\{t\}$, a set of $Q-1$ elements. Hence two distinct lines $(a,b)$ and $(a',b')$ of $O$ satisfy $as+b=a's+b'$. Then $a\ne a'$, and $s=(b'-b)/(a-a')$ is given by these two members of $O$.

If $t$ is the first element of $\F_Q$, a flag says so. Otherwise, let $t^-$ be the element before $t$. The point $(s,t^-)$ precedes $(s,t)$ and is not free, so either it belongs to $O$, or some line $(a,b)$ of $O$ passes through it. In the first case this member gives $t^-$, and in the second case $t^-=as+b$. Either way, one member of $O$ determines $t$.

Thus at most three members of $O$ and a few flags determine $(s,t)$. If no point is free, then the vertex $u$ of the hypothesis is a free line. The map that sends the point $(s,t)$ to the line $(-s,t)$ and the line $(a,b)$ to the point $(a,b)$ is an automorphism of $G(Q)$ that exchanges the two sides, since $t=as+b$ if and only if $b=(-s)a+t$. Applying the argument above to the image of $O$ gives a free point of the image, and its preimage is a free line. A constant number of bits records the side, the cases and the roles of the members used.
\end{proof}

We can now prove \cref{thm:proper}.

\begin{proof}[Proof of \cref{thm:proper}]
Fix orders on all finite sets that occur below; the decoder knows these orders and the tables. The empty sample, and every record that arises from no sample, are decoded to a fixed member of $\cH_r$. Let $S$ be a nonempty sample, and let $f$ be the first row of $A_k$ whose concept is consistent with $S$. The encoder follows the sample path down the array. The decoder will build a row in the opposite direction, starting at the terminal node and working back up to level $k$.

We use the record of \cref{thm:record} with three changes: the path may stop earlier and its terminal node is described anew, the data of \cref{prop:singletons} replace the local examples of the proof of \cref{thm:record}, and a level and at most one further location of $S$ determine the whitelist and the providers. To retain a location of $S$ means to retain the example of $S$ at this location.

\paragraph{The path and its terminal node.}
We follow the sample path of $S$ and $f$ (\cref{sec:vc-path}) with one additional stopping rule. At level $i\ge1$, the path normally continues if the home child is occupied or if it is empty and exactly one outgoing child is occupied. In either case we stop if the node contains at least $R_i/(2k)$ locations of $S$. We call this a \emph{size stop}. The same threshold serves two purposes. Above the stop, few enough locations remain at each node that we can choose providers simultaneously. At a size stop there are enough locations for a pair of them to specify any desired triple by \cref{lem:appA1a-carrier}.

Let $t$ be the terminal level. At each level $i>t$, the node on the path thus contains fewer than $R_i/(2k)$ locations of $S$. Departure levels, departure groups, starts, step bits and the word $P$ of the path are defined as in \cref{sec:vc-path}, and the terminal group $S_t$ consists of all locations of $S$ in the terminal node. For $i>t$, we call the child that the path follows at level $i$ the \emph{followed child}.

The proof of \cref{lem:interface} needs two changes at the terminal level. First, \cref{cl:appA1a-terminal} below replaces the description of the starts in $S_t$ in part (ii). For part (iii), all we need to know about $S_t$ is that its starts are entries of a single local row. Second, at a size stop the start of a location in the home child may end with a letter below $t$, so part (iv) may fail at $t$. The proof of \cref{thm:record} uses (iv) only when there are $p$ zero representatives, and then only in windows after the one containing the cutoff. In this case the cutoff is a departure level, so these windows all lie above $t$. Thus the record of \cref{thm:record} and \cref{prop:singletons} still apply.

Every location of $S$ in the terminal node, together with $t$, determines the nodes of the path. Distinct locations in the terminal node differ in their coordinates in $\cX_t$, so $\chi_t$ applies to pairs of them.

\begin{claim}\label{cl:appA1a-terminal}
The level $t$, at most three locations of $S$ in the terminal node and a constant number of bits determine a local row at level $t$ whose entry at every location of $S$ in the terminal node equals the entry of the local row of $f$ there.
\end{claim}

\begin{proof}
If $t=0$, the terminal node is a single location, which we retain. Let $t\ge1$, and let $(u,h)$ be the local row of $f$ at the terminal node. The decoder computes a local row $(u',h')$, where $h'$ is a fixed lower row $h_0$ unless stated otherwise. A flag records which of the following cases occurs.
\begin{enumerate}[label=(\alph*)]
\item \emph{A size stop with an occupied home.} Retain a location in the child $u$, which names $u$, and a pair of locations that $\chi_t$ maps to a triple with lower row $h$; such a pair exists by \cref{lem:appA1a-carrier}. Put $(u',h')=(u,h)$.
\item \emph{A size stop with an empty home and one occupied outgoing child $v$.} The home $u$ provides the triple $z=Z_u(\tau_v)$ to $v$, and no child in its exterior at $v$ is occupied. Let $u'$ be the first member of the exact list of $z$ at $v$ that has no occupied child in its exterior at $v$; it exists, since $u$ is such a member. Retain a location in $v$. If $u'$ is the first member of the list, retain also a pair of locations that $\chi_t$ maps to $z$. Otherwise, the provider immediately preceding $u'$ has an occupied child $w\ne v$ in its exterior at $v$. Retain a location in $w$. By \cref{obs:appA1a-obstruction}, $v$ and $w$ determine this provider and hence the triple $z$ it provides to $v$. The decoder finds the provider in the exact list of $z$ at $v$ and takes the next member, $u'$. Both rows write the copy prescribed by $z$ in the child $v$. Every other occupied child lies outside $N[u]\cup N[u']$, where both rows are blank.
\item \emph{An empty home with at least two occupied outgoing children.} Retain a location in each of two of them. These children are neighbors of $u$, so they lie on the same side, and by \cref{lem:graph}(i), $u$ is their only common neighbor. Put $u'=u$. The home child is empty, and in the other children a row with home $u$ does not depend on its lower row.
\item \emph{An empty home with no occupied outgoing child.} Then no child in $N[u]$ is occupied. By \cref{lem:blank-three}, applied to the set of occupied children, at most three of them, each named by a retained location, and a constant number of bits determine a vertex $u'$ such that no child in $N[u']$ is occupied. If no location is used, retain any location of the node. Both rows are blank at every point of $S_t$.
\end{enumerate}
At a level $t\ge1$, the path stops either by a size stop, as in (a) and (b), or because the home is empty and the number of occupied outgoing children is not one, as in (c) and (d). In each case, the entries of $(u',h')$ and $(u,h)$ agree at every point of $S_t$.
\end{proof}

\paragraph{The word.}
The record retains the zero representatives of \cref{thm:record} for this path, and the step bits of the groups $S_i$ with $i>t$ that contain one; we call a group \emph{represented} if it contains a zero representative. If there are $p$ representatives, let $b$ be the cutoff. The record then contains the dense record (\cref{prop:dense}), the order witnesses, and the data of \cref{prop:singletons}. Together they determine the \emph{reconstructed suffix}, the word above $b$ that agrees with $P$ except that every unspecified letter $(j,c)$ is replaced by the letter $(j',c')$ of \cref{prop:singletons}. If there are fewer than $p$ representatives, we put $b=k$, and the reconstructed suffix is empty. The record also gives the largest level $m\le b$ at which the path has a switched step, or $m=0$ if there is none.

The distinction between $b$ and $m$ will be useful. Above $b$ we have already chosen the letters. There are no letters in $(m,b]$. If $m>0$, we still have to choose the letters up to and including level $m$. The switch at $m$ is the last one we can choose, and it is here that we will use the whitelist.

We use the following \emph{sole-letter property}. Let $y$ be a location of $S$ that departs in the window containing $b$ or in an earlier window, and suppose that its start is a history. In formal replay, each unspecified letter is alone in its batch in the history of $y$, since it lies in a later window and $P$ has no other letter in its batch. It therefore makes no test on $y$, contributes nothing to the retained word and lies in a batch that is not dense. Hence replacing unspecified letters by other letters of the same batches changes no test on $y$.

Consider the common word obtained from $P$ by replacing its part above $b$ by the reconstructed suffix; like every common word, it acts through ordinary switches. This word preserves the start of every zero representative. Indeed, a representative has label zero, so every switch of the path above its departure level preserves its history, and by \eqref{eq:whitelist}, the ordinary switch with the same letter then preserves it too, with the same output. Moreover, the reconstructed suffix differs from $P$ only at unspecified letters, which change no test on a representative by the sole-letter property, since representatives depart at levels at most $b$.

The decoder takes the first common word $U$ with the following properties:
\begin{enumerate}[label=(\roman*)]
\item $U$ has no letter at a level at most $t$;
\item above $b$, the word $U$ is the reconstructed suffix;
\item for every represented group $S_i$ with $i>t$, the word $U$ has a letter at level $i$ if and only if the step at level $i$ is switched;
\item $U$ preserves the start of every zero representative;
\item if $m>0$, the highest level at most $b$ of a letter of $U$ is $m$, and if $m=0$, the word $U$ has no letter at a level at most $b$.
\end{enumerate}
The word of the previous paragraph has these properties, so $U$ exists. If $m>0$, the letter of $U$ at level $m$ receives the whitelist
\[
A=\bigl\{K_x(m):x\text{ is a zero representative that departs below }m\bigr\},
\]
and all other letters of $U$ are in the ordinary mode. The starts of the representatives in the definition of $A$ are born below $m$, so $A\subseteq\cK_m$. Moreover, $|A|<p$, since even if there are $p$ representatives, the last one departs at level $b\ge m$ and contributes no key to $A$. Thus the whitelist is valid. Among the zero representatives, only those that depart below $m$ encounter the whitelisted switch. Their keys lie in $A$, so the switch acts on them in the ordinary mode. Hence $U$ still preserves the start of every zero representative.

\paragraph{The providers.}
Suppose that $U$ has a letter $(i,c)$ at a level $i>t$, and let $u$ be the followed child. The row we build in $A_i$ needs a provider of $u$ as its home. The row built at level $i-1$, the color $c$ and the mode of the letter form a request at $u$. From the reserve of this request we must choose a provider whose exterior at $u$ contains no occupied child. A single number $\vartheta\in[0,1)$ suffices for all levels. At level $i$ we take the member at position $\lfloor\vartheta R_i\rfloor$ in the reserve, counting from zero.

We choose $\vartheta$ to work for all requests at once, before we know which rows the decoder will build. Fix $i>t$, let $u$ be the followed child at level $i$, and let $y$ be a location of $S$ that departs at this level in a child $w\ne u$. By \cref{obs:appA1a-obstruction}, at most one provider $v$ of $u$ has $w$ in its exterior at $u$. If such a $v$ exists, it belongs to at most one reserve at $u$, since the reserves are disjoint. If it occupies position $\ell$ in that reserve, we say that $y$ \emph{forbids} the interval $[\ell/R_i,(\ell+1)/R_i)$ of values of $\vartheta$ that select it.

Thus even when we consider all requests, each location forbids at most one interval of length $1/R_i$. Fewer than $R_i/(2k)$ locations of $S$ depart at level $i$, since they lie in the node of the path at level $i$. Hence the intervals forbidden at level $i$ have total length less than $1/(2k)$, and since there are at most $k$ levels, all forbidden intervals together have total length less than $1/2$.

If $0$ is not forbidden, put $\vartheta=0$. Otherwise, the union of the forbidden intervals is a finite union of intervals that are closed on the left and open on the right, so its connected component that contains $0$ has the form $[0,\vartheta)$. Then $\vartheta<1/2$, $\vartheta$ is not forbidden, and $\vartheta$ is the right endpoint of a forbidden interval. The record contains a flag for $\vartheta=0$, or a location of $S$ that forbids an interval with right endpoint $\vartheta$, the \emph{endpoint witness}. From the endpoint witness, the decoder obtains its departure level $i$ and its child $w$, then the followed child $u$, the provider $v$, the request whose reserve contains $v$, and the position $\ell$ of $v$ in this reserve; thus $\vartheta=(\ell+1)/R_i$.

\begin{claim}\label{cl:appA1a-providers}
Let $i>t$, let $u$ be the followed child at level $i$, and let $v$ be the member at position $\lfloor\vartheta R_i\rfloor$ of the reserve of some request at $u$. Then no child in the exterior of $v$ at $u$ is occupied.
\end{claim}

\begin{proof}
Suppose that a location $y$ of $S$ lies in a child $w$ in the exterior of $v$ at $u$. Then $w\ne u$, so $y$ departs at level $i$, and by \cref{obs:appA1a-obstruction}, $v$ is the provider of $u$ with $w$ in its exterior. Since $v$ lies at position $\ell=\lfloor\vartheta R_i\rfloor$ of a reserve, $y$ forbids the interval $[\ell/R_i,(\ell+1)/R_i)$, which contains $\vartheta$. This contradicts the choice of $\vartheta$.
\end{proof}

\paragraph{The reconstruction.}
The decoder builds rows of $A_t,A_{t+1},\ldots,A_k$. At level $t$, it takes the local row of \cref{cl:appA1a-terminal}. Let $i>t$, let $u$ be the followed child at level $i$, and let $g$ be the row built at level $i-1$. If $U$ has no letter at level $i$, the row at level $i$ is $(u,g)$. If $U$ has the letter $(i,c)$, let $v$ be the member at position $\lfloor\vartheta R_i\rfloor$ of the reserve at $u$ of the request formed by $g$, $c$ and the mode of this letter, and let the row at level $i$ be $(v,h_0)$ for a fixed lower row $h_0$. This row writes in the child $u$ the copy of $g$ switched by $\sigma_{i,c}$ in this mode. The scheme outputs the concept of the row built at level $k$, which belongs to $\cH_r$. The decoder computes, in this order, the nodes of the path and the terminal local row, the starts of the zero representatives, the reconstructed suffix, the word $U$ with its modes, the number $\vartheta$, and the rows above level $t$; each step uses only the record and the previous steps.

We call the row built at level $k$ the \emph{new row}, and we compare it with $f$.

\begin{claim}\label{cl:appA1a-starts}
The sample path of $S$ and the new row, formed by the rules above, passes through the same nodes as the path of $S$ and $f$ and stops at the same level $t$, so the two rows have the same departure levels and departure groups. Every location of $S$ has the same start in both rows, except possibly the locations in unrepresented groups below $m$. Moreover, if two locations of $S$ in different groups have histories as their starts in the new row, then their keys through every level at or above both groups are different.
\end{claim}

\begin{proof}
We argue by downward induction from level $k$, where the local row is the new row itself. Let $i>t$. Suppose that the new path has reached the same node as the path of $f$ at level $i$, with the row built at that level as its local row. Let $u$ be the child followed by the path of $f$ and $g$ the row built at level $i-1$. The node contains fewer than $R_i/(2k)$ locations of $S$, so there is no size stop. If $U$ has no letter at level $i$, the local row is $(u,g)$, and its home $u$ is occupied, so the path makes a home step to $u$ and continues with the local row $g$. If $U$ has a letter at level $i$, the local row is $(v,h_0)$, its home $v$ is empty, and $u$ is its only occupied outgoing child by \cref{cl:appA1a-providers}. Thus the path makes a switched step to $u$ and continues with the lower row of the triple that $v$ provides to $u$, which is again $g$.

At level $t$, the local row of \cref{cl:appA1a-terminal} stops the path by the same rule as the local row of $f$, as the cases of its proof show; in case (b), the home $u'$ is empty and $v$ is its only occupied outgoing child, since no child in the exterior of $u'$ at $v$ is occupied. Hence the two paths pass through the same nodes and stop at level $t$, and the local rows of the new row along its path are the rows built by the decoder.

Let $y\in S_i$ with $i>t$. We claim that the start of $y$ is unchanged whenever the step bit at level $i$ is unchanged. Indeed, at a home step the home is the followed child $u$, and the entry at $y$ depends only on $u$, since $y$ lies outside this child. At a switched step the start is $\beta_i$ in either row. For $f$ this follows from \cref{lem:interface}(ii), and for the new row it follows from \cref{cl:appA1a-providers}, since the child of $y$ is occupied and differs from $u$.

For $i>t$, the step bit is unchanged whenever $S_i$ is represented, by property (iii) of $U$, and whenever $m\le i\le b$, by property (v) and the choice of $m$. It is also unchanged at every departure level above $b$, since there $U$ is the reconstructed suffix, which differs from $P$ only at unspecified letters, and the letters that replace them compare with the departure levels of $S$ as the original ones do (\cref{prop:singletons}). Finally, the locations in $S_t$ have the same starts by \cref{cl:appA1a-terminal}. This proves the second assertion.

The last assertion is the second assertion of \cref{lem:interface}(iii) for the new row. Its proof uses only the path and \eqref{eq:array}. At a level where $U$ has a letter, the departing locations lie in blank children of the home, as we have just seen, and at the other levels the home is the followed child. Thus the proof applies to the new row.
\end{proof}

\paragraph{Consistency.}
Let $y$ be a location of $S$ with departure level $i$. Only switches above $i$ act on its start. Thus the whitelist at $m$, when present, acts precisely on the locations that depart below $m$. We first check the labels of the other locations.

\emph{Locations that depart at level $m$ or above.} Let $i\ge m$. By \cref{cl:appA1a-starts}, $y$ has the same start in both rows. If it is $\star$, both rows give $y$ label one, so suppose it is a history. By the choice of $m$ and property (v) of $U$, neither word has a letter in $(i,b]$. Above $b$, the switches of $P$ are ordinary by \cref{obs:vc-ordinary}, and those of $U$ are ordinary by construction. The words differ there only at unspecified letters.

If $y$ departs in the window containing $b$ or an earlier window, the sole-letter property gives the same tests in both rows. Otherwise, by \cref{cl:vc-singleton}, the only unspecified letter that can affect a test on $y$ is one in the batch of $i$ above $i$. If there is no such letter, all tests agree. If there is one, its replacement is alone in the same batch and lies above $i$ exactly when the original letter does (\cref{prop:singletons}). The proof of \cref{cl:vc-singleton} therefore gives the same hidden observations in both rows, and all tests outside these observations have the same values.

Whenever a letter is replaced, \cref{prop:singletons} guarantees agreement on every hidden observation. The individual tests reading a window scalar may have different outcomes, but the observation tells us whether any of them fails. Thus under formal replay some test fails in one row if and only if some test fails in the other. This gives $y$ the same label in both rows. The argument covers the unscanned locations of $S_b$, and all locations if $m=0$.

\emph{Locations with label zero below $m$.} Let $m>0$ and $i<m$, and let $y$ have label zero. Since $i<m\le b$, the group $S_i$ was scanned completely. By \cref{lem:interface}(iii), locations with label zero in different groups have different keys, so some zero representative $x\in S_i$ satisfies $K_x(k)=K_y(k)$, possibly $x=y$. The group $S_i$ is represented or terminal, so $x$ and $y$ have the same starts in both rows by \cref{cl:appA1a-starts}, and these starts are equal histories by \cref{lem:interface}(i). A switch depends on the point only through the keys of its input (see the proof of \cref{lem:interface}(i)), so every switch of $U$, including the whitelisted one, acts on $y$ as on $x$. Since $U$ preserves the start of $x$, it preserves the start of $y$, and the new row has label zero at $y$.

\emph{Locations with label one below $m$.} Let $m>0$ and $i<m$, and let $y$ have label one. If the state of $y$ in the new row just before the switch at level $m$ is $\star$, it remains $\star$. Otherwise, the start of $y$ in the new row is a history, and it suffices to show that $K_y(m)\notin A$, since then the whitelisted switch outputs $\star$. Every key in $A$ comes from a zero representative $x$ that departs below $m$. If $x$ belongs to a different group from $y$, their keys through $m$ differ by \cref{cl:appA1a-starts}, applied to the new row.

If $x\in S_i$, then $S_i$ is represented, so both starts are unchanged. In $f$ the labels of $x$ and $y$ differ, so $K_x(k)\ne K_y(k)$ by \cref{lem:interface}(iii). Since $x$ and $y$ lie in the same level-$i$ node, their residues above $i$ agree. Their keys must therefore already differ through $m$. This proves that $K_y(m)\notin A$.

Hence the new row agrees with every example of $S$, and the scheme is consistent and proper.

\paragraph{Size of the record.}
The record retains at most $p=O(r)$ zero representatives, at most three locations in the terminal node, at most one endpoint witness, at most one order witness for each of the at most $r$ unspecified batches, and the $O(r)$ local examples of \cref{prop:singletons}. Its bits are the step bits of the represented groups, the levels $t$ and $m$, the dense record of $p+2r+o(r)$ bits, the flags of the order witnesses, the $O(r)$ bits of \cref{prop:singletons}, the flags of \cref{cl:appA1a-terminal}, the flag for $\vartheta=0$, and a constant number of bits for each retained example that indicate its roles. As in the proof of \cref{thm:record}, these blocks are written in a fixed order, each preceded by its length in binary with $2\log_2r$ bits, which adds $O(\log r)$ bits. Altogether, the scheme retains $O(r)$ examples and uses $O(r)$ auxiliary bits. The whitelist $A$ and the number $\vartheta$, whose direct descriptions could be long, are computed by the decoder from retained examples. This finishes the proof.
\end{proof}

\paragraph{Removing labels and auxiliary bits.}
We now turn to the pure unlabeled scheme of part (iii) of \cref{thm:compression}. The scheme of \cref{thm:proper} needs the labels of the retained examples and $O(r)$ auxiliary bits, and the next lemma removes both. It applies to every class, but the scheme that it produces need not be proper, even if the given scheme is; \cref{app:proper-unlabeled} shows that this cannot be avoided in general.

\begin{lemma}[From labeled to pure unlabeled schemes]\label{lem:unlabeled}
Let $\cH\subseteq\{0,1\}^{\cX}$ be a concept class of VC dimension $d$. If $\cH$ has a labeled compression scheme that retains at most $\ell$ examples and uses at most $b$ auxiliary bits, then $\cH$ has a pure unlabeled compression scheme of size $O(d+\ell+b+1)$.
\end{lemma}

The idea of the proof is as follows. Fix a total order on the domain. If the labels of a sample change only a few times along this order, then the points where they change determine all the labels, since the label of a sampled point is the parity of the number of changes up to it. Otherwise, choosing one point from each of many pairs of consecutive change points gives exponentially many sets of locations, and the choice can encode the record of the given scheme, namely its retained examples and its message. The reconstruction function decodes such a set by looking up its trace type, the set of label patterns that $\cH$ realizes on it, in an assignment fixed in advance. It tells the two cases apart by the alternating pattern $1,0,1,0,\ldots$, which $\cH$ realizes on the set of all change points of a sample. Since $\VC(\cH)=d$, adding $O(d)$ suitable points to every encoding set ensures that $\cH$ does not realize this pattern there.

We choose the assignment at random. A union bound over all samples is not possible, since their number grows with the domain, while the failure probability that we can guarantee for a single sample depends only on $d$, $\ell$ and $b$. However, whether the assignment works for a sample depends only on the trace type of a set of a few points, on the relative order of these points, and on the labels and the message of the record. The number of possible values of these data does not grow with the domain, and a union bound over these values shows that some assignment works for every sample.

\begin{proof}
Let $(\kappa,\rho)$ be the given scheme. Every message is written with at most $b$ bits, so the scheme has fewer than $2^{b+1}$ messages. We extend $\rho$ arbitrarily to every pair of a set of labeled examples and a message, since the new reconstruction function may apply it to pairs that $\kappa$ never produces. Fix a total order on $\cX$, and put $m=\lceil C(d+\ell+b+1)\rceil$, where $C$ is a sufficiently large universal constant.

\paragraph{The reconstruction function.}
For a set $Z=\{z_1<\cdots<z_n\}\subseteq\cX$, the \emph{rank} of $z_i$ in $Z$ is $i$, and the \emph{trace type} of $Z$ is the set of binary words
\[
\cH[Z]=\bigl\{(h(z_1),\ldots,h(z_n)):h\in\cH\bigr\}\subseteq\{0,1\}^n.
\]
It records the patterns that $\cH$ realizes on $Z$, but not the locations of $Z$. A trace type of length $n$ is \emph{free} if it does not contain the alternating word $(1,0,1,0,\ldots)$ of length $n$, and $Z$ is \emph{free} if $\cH[Z]$ is free.

A \emph{description} of length $n$ consists of a set of at most $\ell$ positions in $[n]$, a label for each of these positions, and a message of $(\kappa,\rho)$. On a set $Z$ of $n$ points, the description \emph{decodes} to a record as follows. Take the point of $Z$ at each specified rank and give it the corresponding label. These examples and the message form the record.

Assume that every free trace type of length $n\le2m$ is assigned a description of length $n$; we choose this assignment at the end of the proof. The new reconstruction function maps a set $Z\subseteq\cX$ to a function on $\cX$ as follows. If $Z$ is not free, it returns the parity function
\[
x\longmapsto\bigl|\{z\in Z:z\le x\}\bigr|\bmod2.
\]
If $Z$ is free and $|Z|\le2m$, the reconstruction function looks up the description assigned to $\cH[Z]$, decodes it on $Z$, and applies $\rho$ to the resulting record. On every other set, it returns a fixed function. It uses nothing but the set $Z$, since the order on $\cX$ and the assignment are fixed in advance.

\paragraph{Few change points.}
Let $S$ be a sample. A \emph{change point} of $S$ is a location of $S$ whose label differs from the label of the previous location of $S$, or the first location of $S$ if its label is one. Thus the labels of $S$ at its successive change points are $1,0,1,0,\ldots$, and the label of every location $x$ of $S$ is the parity of the number of change points $z\le x$. If $S$ has at most $4m$ change points, the new scheme retains all of them. A concept consistent with $S$ realizes the alternating word on this set, so the set is not free, and the reconstruction function returns the parity function, which agrees with $S$.

\paragraph{Many change points.}
Now let $S$ have more than $4m$ change points, and let $T$ be the set of locations of the examples retained in $\kappa(S)$, so that $|T|\le\ell$. In this case, the new scheme retains a free set of at most $2m$ points on which the description assigned to its trace type decodes to $\kappa(S)$. We first build a part $P$ of this set that makes it free.

Since $4m-\ell\ge2(d+1)$, at least $2(d+1)$ change points lie outside $T$, and we write the first $2(d+1)$ of them in increasing order as
\[
s_1<t_1<s_2<t_2<\cdots<s_{d+1}<t_{d+1}.
\]
The set $\{t_1,\ldots,t_{d+1}\}$ has $d+1$ points, so it is not shattered by $\cH$, and there is a word $w\in\{0,1\}^{d+1}$ such that no $g\in\cH$ satisfies $g(t_i)=w_i$ for all $i$. We form $P$ starting with $T$ and the points $t_1,\ldots,t_{d+1}$. For $i=1,\ldots,d+1$ in turn, we add $s_i$ if necessary to make the rank of $t_i$ in $P$ odd exactly when $w_i=1$. Adding $s_i$ raises the rank of $t_i$ by one and leaves the ranks of $t_1,\ldots,t_{i-1}$ unchanged. Then $|P|\le\ell+2(d+1)\le m$. Moreover, every set $Z$ obtained from $P$ by adding points larger than $t_{d+1}$ is free. Indeed, the points $t_i$ have the same ranks in $Z$ as in $P$, so a concept that realizes the alternating word on $Z$ takes the value $w_i$ at every $t_i$, contrary to the choice of $w$.

Since at most $\ell$ change points lie in $T$, the point $t_{d+1}$ is among the first $2(d+1)+\ell$ change points, and more than $4m-2(d+1)-\ell$ change points are larger than $t_{d+1}$. We group these, in increasing order, into at least $(4m-2(d+1)-\ell)/2$ pairs of consecutive change points, and we discard every pair whose closed interval contains a point of $T$. The intervals of the pairs are pairwise disjoint, so at most $\ell$ pairs are discarded, and at least $(4m-2(d+1)-\ell)/2-\ell\ge m$ pairs remain, where the last inequality uses $C\ge2$. We take the first $m$ of them, $(u_1,v_1),\ldots,(u_m,v_m)$, with $u_j<v_j$.

The \emph{candidate sets} of $S$ are the $2^m$ sets obtained from $P$ by adding one point of every pair. Each of them has $|P|+m\le2m$ points, and it is free, since the pairs lie above $t_{d+1}$. The intervals of the pairs are disjoint and contain no point of $P$. Indeed, we discarded every pair whose closed interval meets $T$, and the other points of $P$ are at most $t_{d+1}$. Thus changing the choice within a pair leaves the ranks of all points of $P$ unchanged. The point chosen from the $j$-th pair also has the same rank whether it is $u_j$ or $v_j$.

In particular, the ranks of the points of $T$, their labels in $S$, and the message of $\kappa(S)$ form a description that is the same for all candidate sets; we call it the \emph{description of $\kappa(S)$}. It decodes to $\kappa(S)$ on every candidate set. If this description is assigned to the trace type of some candidate set, the new scheme retains such a candidate set. Given it, the reconstruction function returns $\rho(\kappa(S))$, which agrees with $S$.

\paragraph{Choosing the assignment.}
It remains to choose the assignment so that the case just described always occurs.

\begin{claim}\label{cl:appA1b-assignment}
There is an assignment such that, for every sample $S$ with more than $4m$ change points, the description of $\kappa(S)$ is assigned to the trace type of some candidate set of $S$.
\end{claim}

\begin{proof}
We use two counting bounds. By the Sauer--Shelah lemma (the first inequality of \eqref{eq:sauer}, which holds for every finite set), a trace type of length $n\le3m$ contains at most $\sum_{j=0}^{d}\binom{n}{j}\le\sum_{j=0}^{d}\binom{3m}{j}$ words. For every $n\le2m$, there are at most $2^{b+1}\sum_{j=0}^{\ell}\binom{2m}{j}2^j$ descriptions of length $n$. Since $C$ is large, both numbers are small:
\begin{equation}\label{eq:appA1b-counts}
\sum_{j=0}^{d}\binom{3m}{j}\le2^{m/10}
\qquad\text{and}\qquad
2^{b+1}\sum_{j=0}^{\ell}\binom{2m}{j}2^j\le2^{m/10}.
\end{equation}
Indeed, if $d,\ell\ge1$, the second inequality of \eqref{eq:sauer}, applied to a set of $3m$ points, and to a set of $2m$ points with $\ell$ in place of $d$, together with $2^j\le2^\ell$, bounds the two left-hand sides by $(3em/d)^d$ and $2^{b+1}(4em/\ell)^\ell$. Both are at most $2^{m/10}$, since $m\ge C(d+\ell+b+1)$. The cases $d=0$ and $\ell=0$ are immediate.

Choose the description of every free trace type of length $n\le2m$ uniformly at random among the descriptions of length $n$, independently for different trace types. Fix a sample $S$ with more than $4m$ change points. Every candidate set $Z$ carries a word, namely the labels of $S$ at the points of $Z$ in increasing order, and this word belongs to $\cH[Z]$, since a concept consistent with $S$ realizes it. Two distinct candidate sets choose different points from some pair. The chosen points have the same rank in their respective sets and opposite labels in $S$, since they are consecutive change points. Thus all $2^m$ candidate sets carry distinct words. By \eqref{eq:appA1b-counts}, at most $2^{m/10}$ candidate sets share a trace type, and the candidate sets have at least $2^{9m/10}$ distinct trace types. These trace types are free and have the same length $|P|+m$, so their descriptions are independent, and each of them is assigned the description of $\kappa(S)$ with probability at least $2^{-m/10}$, again by \eqref{eq:appA1b-counts}. Therefore the \emph{bad event} of $S$, that none of these trace types is assigned the description of $\kappa(S)$, has probability at most
\begin{equation}\label{eq:appA1b-failure}
\bigl(1-2^{-m/10}\bigr)^{2^{9m/10}}\le\exp\bigl(-2^{4m/5}\bigr).
\end{equation}

Although the number of samples can grow with the domain, we can bound the number of distinct bad events in terms of $m$ alone. Let $U=P\cup\{u_j,v_j:j\in[m]\}$, so that $|U|\le3m$. The bad event of $S$ depends only on the trace type $\cH[U]$, the ranks in $U$ of the points of $P$ and $T$ and of each $u_j$ and $v_j$, the labels on $T$ and the message of $\kappa(S)$. Indeed, restricting the words in $\cH[U]$ to the ranks of a candidate set gives its trace type. The ranks in $U$ also determine the ranks of the points of $T$ in each candidate set. Together with the labels on $T$ and the message, these ranks determine the description of $\kappa(S)$. Hence two samples with the same data have the same bad event.

By \eqref{eq:appA1b-counts}, $\cH[U]$ is a set of at most $2^{m/10}$ words of length at most $3m$, so it has $\exp(O(m2^{m/10}))$ possible values, and the other data have $\exp(O(m\log m+b))$ possible values. For $C$ large enough, the product of these two numbers and the bound \eqref{eq:appA1b-failure} is less than one. By the union bound, some assignment avoids every bad event.
\end{proof}

We fix an assignment as in \cref{cl:appA1b-assignment}; since $\cX$ is finite, the first such assignment in a fixed order can be found by exhaustive search. The new scheme is then consistent on every sample, and it retains at most $4m=O(d+\ell+b+1)$ locations. This finishes the proof.
\end{proof}

On finite domains, the sample compression conjecture is thus equivalent to its pure unlabeled version. Indeed, \cref{lem:unlabeled} turns any labeled scheme of total size $O(d)$ into a pure unlabeled scheme of size $O(d)$. The converse follows by ignoring the labels of the retained examples. Combining the lemma with the bound of Cai et al.\ \cite[Theorem~1.1]{CGJ+26}, we obtain a pure unlabeled scheme of size $O(d^2\log^2(2d))$ for every class of VC dimension $d\ge1$ on a finite domain.

\paragraph{Padding.}
The scheme of \cref{thm:proper} is a scheme for $\cH_r$, whereas \cref{thm:compression} concerns $\cH_d$. Recall from \cref{sec:vc-prescribe} that $Y$ is the set of the $d-\VC(\cH_r)\le d$ cube coordinates, and that $\cH_d$ consists of the functions $(h,\chi)$ on $\cX\cup Y$ with $h\in\cH_r$ and $\chi\in\{0,1\}^Y$, which agree with $h$ on $\cX$ and with $\chi$ on $Y$. Let $(\kappa,\rho)$ be a labeled compression scheme for $\cH_r$. For a sample $S$ of $\cH_d$, the examples of $S$ with locations in $\cX$ form a sample $S|_{\cX}$ of $\cH_r$, since if $(h,\chi)$ is consistent with $S$, then $h$ is consistent with them. The new compression function retains the examples retained in $\kappa(S|_{\cX})$, with its message, together with every example of $S$ at a cube coordinate. The new reconstruction function applies $\rho$ to the retained examples in $\cX$ and the message, copies the retained labels at the sampled cube coordinates, and gives the label zero to all other cube coordinates.

The reconstructed function agrees with $S$ on $\cX$, since $(\kappa,\rho)$ is consistent, and on $Y$ by construction. The new scheme retains at most $d$ more examples than $(\kappa,\rho)$ and uses the same messages, and it is proper if $(\kappa,\rho)$ is, since $\cH_d$ allows every labeling of the cube coordinates.

We can now prove our second main result.

\begin{proof}[Proof of \cref{thm:compression}]
We run the procedure of \cref{thm:main} with the first table tuple that satisfies all seven conditions of \cref{sec:admissible}, which the exhaustive search of that section finds. This tuple is admissible, so \cref{thm:main} holds for the resulting class $\cH_d$, and the tuple satisfies the predecessor condition, so \cref{thm:proper} applies to $\cH_r$. Recall that $r=\Theta(d)$.

Part (i) is \cref{cor:stable}. For part (ii), \cref{thm:proper} gives a proper labeled scheme for $\cH_r$ that retains $O(r)$ examples and uses $O(r)$ auxiliary bits, and padding turns it into a proper labeled scheme for $\cH_d$ that retains $O(r)+d=O(d)$ examples and uses $O(d)$ auxiliary bits. For part (iii), since $\VC(\cH_d)=d$, \cref{lem:unlabeled} turns the scheme of part (ii) into a pure unlabeled scheme for $\cH_d$ of size $O(d)$.
\end{proof}

\paragraph{Local instability.}
A pure unlabeled scheme is a labeled scheme whose reconstruction function ignores the labels. Hence, by \cref{cor:stable}, the schemes of parts (ii) and (iii) of \cref{thm:compression} are not stable once $d$ is large, since they retain only $O(d)$ examples. In fact, every scheme for $\cH_d$ that retains $O(d)$ examples is unstable at almost every full sample, in the following sense. We say that a labeled compression scheme $(\kappa,\rho)$ for $\cH_d$ is \emph{locally stable} at the full sample $S_h$ of $h\in\cH_d$ if, for every set $S'$ of examples,
\[
\kappa(S_h)\subseteq S'\subseteq S_h\quad\Longrightarrow\quad\rho(\kappa(S'))=h.
\]
Otherwise, the scheme is \emph{locally unstable} at $S_h$. Since $\rho(\kappa(S_h))=h$ by consistency, local stability at $S_h$ is the stability condition \eqref{eq:stability} for the single sample $S=S_h$. The following consequence of the dense-subclass theorem (\cref{thm:dense}) shows that local stability is rare.

\begin{corollary}\label{cor:local-instability}
Let $a,c>0$ be the constants of \cref{thm:dense}, and let $d$ be sufficiently large. Let $(\kappa,\rho)$ be a labeled compression scheme for $\cH_d$, possibly improper and with any finite alphabet, such that $|\kappa(S_h)|<ad^2$ for every $h\in\cH_d$. Then $(\kappa,\rho)$ is locally stable at fewer than $2^{-cd^2}|\cH_d|$ full samples. In particular, for every fixed $C>0$ and all sufficiently large $d$, every scheme retaining at most $Cd$ examples is locally unstable at all but a $2^{-cd^2}$ fraction of the full samples.
\end{corollary}

\begin{proof}
Let $\cG$ be the set of concepts $h\in\cH_d$ such that $(\kappa,\rho)$ is locally stable at $S_h$, and for $h\in\cG$, let $T_h$ be the set of examples retained in $\kappa(S_h)$. The proof of \cref{lem:stable-nonclashing} uses stability only at the full samples of the two concepts that it compares, so it shows that $h\mapsto T_h$ is a non-clashing map on $\cG$. If $\cG$ had at least $2^{-cd^2}|\cH_d|$ members, \cref{thm:dense} would give $\NCTD(\cG)\ge ad^2$, whereas this map, whose sets have fewer than $ad^2$ examples, shows that $\NCTD(\cG)<ad^2$. Hence $|\cG|<2^{-cd^2}|\cH_d|$. The last assertion follows since $Cd<ad^2$ for $d>C/a$.
\end{proof}

\subsection{Preference-Based Reconstruction}\label{app:orders}

The reconstruction function of \cref{thm:proper} builds a row of $A_k$ level by level from the retained examples and the auxiliary bits. Can we simply fix a preference order on the class and return the first concept consistent with the retained examples? More generally, we allow the compression function to choose one of $L$ orders fixed in advance and the reconstruction function to return the first $B$ consistent concepts in the chosen order. In this subsection we show that for $\cH_d$, recovering every concept from $O(d)$ of its examples in this way requires $LB=2^{\Omega(d^2)}$.

Chernikov \cite[Theorem~1.2 and Remark~1.3]{Che26} showed that for any fixed order, a proper scheme of total size $2^{O(d)}$ can recover the first concept consistent with the original sample. In an order compression scheme \cite{DKSZ16}, this concept must already be first among those consistent with the retained examples.

We consider only full samples, so the task is to recover the target concept itself from a few of its examples. For a set $T$ of examples, let
\[
\mathcal{V}(T)=\{g\in\cH_d:T\subseteq S_g\}
\]
be its \emph{version space}, the set of concepts consistent with $T$. Throughout this subsection, $\prec,\prec_1,\ldots,\prec_L$ denote total orders on $\cH_d$; they are preference orders on the concepts, not orderings of the retained examples. The orders $\prec_1,\ldots,\prec_L$ are fixed before the target $h\in\cH_d$ is known. Given the full sample $S_h$, the compression function selects an index $i\in[L]$ and a set $T\subseteq S_h$, and the reconstruction function returns the first $B$ members of $\mathcal{V}(T)$ in the order $\prec_i$, or all of them if there are fewer than $B$. The target is \emph{recovered} if it belongs to this list. For $B=1$, consider a compression scheme whose message is the index $i$ and whose reconstruction function returns the first member of $\mathcal{V}(T)$ in the order $\prec_i$. Such a scheme must recover every target from its full sample, so the lower bounds below apply to it. We derive these bounds from the dense-subclass theorem (\cref{thm:dense}), which is proved in \cref{app:dense}.

\begin{theorem}\label{thm:orders}
Let $a,c>0$ be the constants of \cref{thm:dense}, let $d$ be sufficiently large, let $L,B\ge1$ be integers, and let $\prec_1,\ldots,\prec_L$ be total orders on $\cH_d$ such that every $h\in\cH_d$ has an index $i\in[L]$ and a set $T\subseteq S_h$ with $|T|<ad^2$ for which $h$ is among the first $B$ members of $\mathcal{V}(T)$ in the order $\prec_i$. Then $LB>2^{cd^2}$. In particular, for every fixed $C>0$ and all sufficiently large $d$, the same bound holds with $|T|\le Cd$ in place of $|T|<ad^2$.
\end{theorem}

For $L=B=1$, recovery from full samples is precisely preference-based teaching. On finite classes its optimal worst-case cost equals the RTD \cite[Corollary~9]{GRSZ17}. For $L=1$, a single order needs lists of more than $2^{cd^2}$ concepts. For $B=1$, the reconstruction is exact, and more than $2^{cd^2}$ orders are needed. In particular, if a compression scheme as above selects one of $2^s$ orders with $s$ auxiliary bits and retains fewer than $ad^2$ examples from every full sample, then $s>cd^2$. Thus every scheme of total size $O(d)$ must use a different reconstruction rule for all sufficiently large $d$. This applies in particular to the proper scheme of part (ii) of \cref{thm:compression}.

For each order, we greedily color the recovered concepts so that their retained sets form a non-clashing map on each color class. We can then apply \cref{thm:dense}.

\begin{proof}
For a total order $\prec$ on $\cH_d$, let $\cG(\prec)$ be the set of concepts $h\in\cH_d$ that have a set $T\subseteq S_h$ with $|T|<ad^2$ for which $h$ is among the first $B$ members of $\mathcal{V}(T)$ in the order $\prec$. We first show that
\begin{equation}\label{eq:appA1b-one-order}
|\cG(\prec)|<B\,2^{-cd^2}|\cH_d|.
\end{equation}
For every $h\in\cG(\prec)$, choose such a set $T_h$. We color the members of $\cG(\prec)$ with $B$ colors, one by one in increasing order. When $h$ is colored, every earlier member $g$ of $\cG(\prec)$ with $T_h\subseteq S_g$ belongs to $\mathcal{V}(T_h)$ and precedes $h$. Since $h$ is among the first $B$ members of $\mathcal{V}(T_h)$, there are at most $B-1$ such members, and we give $h$ a color that none of them has. Now let $g\prec h$ be two members of $\cG(\prec)$ with the same color. Then $T_h\not\subseteq S_g$, that is, $T_h$ contains an example on which $g$ and $h$ disagree. Hence, on every color class, $h\mapsto T_h$ is a non-clashing map whose sets have fewer than $ad^2$ examples. By \cref{thm:dense}, every color class has fewer than $2^{-cd^2}|\cH_d|$ members, since otherwise its non-clashing teaching dimension would be at least $ad^2$. Summing over the $B$ colors proves \eqref{eq:appA1b-one-order}.

By hypothesis, $\cH_d=\cG(\prec_1)\cup\cdots\cup\cG(\prec_L)$, so \eqref{eq:appA1b-one-order} gives $|\cH_d|<LB\,2^{-cd^2}|\cH_d|$, that is, $LB>2^{cd^2}$. The last assertion follows as in the proof of \cref{cor:local-instability}.
\end{proof}

The bound \eqref{eq:appA1b-one-order} also applies to a random order independent of the target and to sampling from a prior restricted to the version space.

\begin{corollary}\label{cor:random-orders}
Let $a,c>0$ be the constants of \cref{thm:dense}, let $d$ be sufficiently large, and let $B\ge1$ be an integer.
\begin{enumerate}[label=(\roman*)]
\item Let $\prec$ be a random total order on $\cH_d$, and let $h$ be a uniformly random member of $\cH_d$, independent of $\prec$. The probability that $h$ is among the first $B$ members of $\mathcal{V}(T)$ in the order $\prec$ for some $T\subseteq S_h$ with $|T|<ad^2$ is less than $B\,2^{-cd^2}$.
\item Let $\pi$ be a probability distribution on $\cH_d$ with $\pi(g)>0$ for every $g\in\cH_d$. Then
\[
\frac{1}{|\cH_d|}\sum_{h\in\cH_d}\ \max_{\substack{T\subseteq S_h\\|T|<ad^2}}\ \frac{\pi(h)}{\pi(\mathcal{V}(T))}<2^{-cd^2}.
\]
\end{enumerate}
In particular, for every fixed $C>0$ and all sufficiently large $d$, both bounds hold with $|T|\le Cd$ in place of $|T|<ad^2$.
\end{corollary}

In (i), the set $T$ may be chosen after the order is revealed. In (ii), we condition the prior $\pi$ only on consistency with $T$. The rule takes no account of how $T$ was chosen. Each $g\in\mathcal{V}(T)$ is then drawn with probability $\pi(g)/\pi(\mathcal{V}(T))$. Even if we choose fewer than $ad^2$ examples to maximize the chance of recovering the target, this rule succeeds with probability less than $2^{-cd^2}$ for a uniformly random target.

\begin{proof}
For (i), fix an outcome of $\prec$. The targets for which the event occurs form the set $\cG(\prec)$ of the proof of \cref{thm:orders}, which has fewer than $B\,2^{-cd^2}|\cH_d|$ members by \eqref{eq:appA1b-one-order}. Since $h$ is uniform and independent of $\prec$, the conditional probability of the event given $\prec$ is less than $B\,2^{-cd^2}$, and hence so is its probability.

For (ii), we construct a single random order such that, for each fixed sample $T$, the first member of $\mathcal{V}(T)$ has distribution $\pi$ conditioned on consistency with $T$. Give every $g\in\cH_d$ an independent exponential random variable $E_g$ with rate $\pi(g)$, and let $\prec$ order $\cH_d$ by increasing values of $E_g$; ties have probability zero. Let $h\in\cH_d$ and $T\subseteq S_h$, so that $h\in\mathcal{V}(T)$. The variable $E_h$ has density $\pi(h)e^{-\pi(h)t}$ on $t\ge0$, and given $E_h=t$, all other members of $\mathcal{V}(T)$ come after $h$ with probability $\prod_{g\in\mathcal{V}(T)\setminus\{h\}}e^{-\pi(g)t}$. Hence
\[
\Pr\bigl\{h\text{ is the first member of }\mathcal{V}(T)\text{ in the order }\prec\bigr\}=\int_0^\infty\pi(h)e^{-\pi(\mathcal{V}(T))t}\,dt=\frac{\pi(h)}{\pi(\mathcal{V}(T))}.
\]
For every $h\in\cH_d$, let $T_h$ attain the maximum in (ii). Then the left-hand side of (ii) is the probability that a uniformly random target $h$, independent of $\prec$, is the first member of $\mathcal{V}(T_h)$. This event is contained in the event of (i) with $B=1$, so its probability is less than $2^{-cd^2}$. The last assertion follows as in the proof of \cref{cor:local-instability}.
\end{proof}

\subsection{Proper Unlabeled Compression}\label{app:proper-unlabeled}

The pure unlabeled scheme of part (iii) of \cref{thm:compression} need not be proper. Kuzmin and Warmuth \cite[Table~1]{KW07} gave a class of VC dimension two on four points that has no proper pure unlabeled scheme of size two. Neylon \cite[Theorem~19]{Ney06} proved the same for positive halfspaces in the plane.

We give a finite class that has no proper pure unlabeled scheme of any size. Our example consists of sixteen linear functionals on fifteen points and has VC dimension four. It admits both a proper labeled scheme retaining at most four examples and an improper pure unlabeled scheme of size four.

Recall from \cref{sec:results} that the reconstruction function of a pure unlabeled scheme $(\kappa,\rho)$ receives only the unordered set of locations of the examples retained from a sample $S$, with no labels, side information, ordering, or repetitions. In this subsection we write $\kappa(S)$ for this set of locations, the \emph{compression set} of $S$; thus $\rho(\kappa(S))$ must agree with every example of $S$.

Our example is the case $m=4$ of the following family. Identify $\mathbb{F}_2$ with $\{0,1\}$, and let $m\ge1$. In this subsection, the domain is $\cX=\mathbb{F}_2^m\setminus\{0\}$, the set of nonzero vectors. For $a\in\mathbb{F}_2^m$, let $h_a\colon\cX\to\{0,1\}$ be the linear functional $h_a(x)=a\cdot x=\sum_{i=1}^ma_ix_i$, computed in $\mathbb{F}_2$, and let
\[
\mathcal{P}_m=\{h_a:a\in\mathbb{F}_2^m\}.
\]

\begin{theorem}\label{thm:linear-functionals}
For every $m\ge1$, the class $\mathcal{P}_m$ has VC dimension $m$. It has an improper pure unlabeled compression scheme of size $m$, and no pure unlabeled compression scheme of smaller size. It also has a proper labeled compression scheme that retains at most $m$ examples and uses no auxiliary bits. If $m\ge4$, then $\mathcal{P}_m$ has no proper pure unlabeled compression scheme of any size.
\end{theorem}

\begin{proof}
Let $e_1,\ldots,e_m$ be the standard basis of $\mathbb{F}_2^m$. Since $h_a(e_i)=a_i$, the class $\mathcal{P}_m$ shatters $\{e_1,\ldots,e_m\}$, and $h_a$ determines $a$, so $|\mathcal{P}_m|=2^m$. A set shattered by $2^m$ concepts has at most $m$ points, so $\VC(\mathcal{P}_m)=m$. The shattered basis also shows that no pure unlabeled scheme for $\mathcal{P}_m$ has size less than $m$. Indeed, each of the $2^m$ labelings of $\{e_1,\ldots,e_m\}$ is a sample, and such a scheme compresses each of them to a subset of $\{e_1,\ldots,e_m\}$ with fewer than $m$ elements. There are only $2^m-1$ such subsets, so two of these samples share a compression set, and the reconstruction from it disagrees with one of them.

\paragraph{An improper pure unlabeled scheme of size $m$.}
For $Z\subseteq\mathbb{F}_2^m$, let $\operatorname{aff}(Z)$ be the affine hull of $Z$, that is, the set of sums of its subsets of odd size; in particular, $\operatorname{aff}(\varnothing)=\varnothing$. Let $S$ be a sample, and let $P$ be the set of its locations with label one. The scheme retains a maximal affinely independent subset $T$ of $P$, so that $\operatorname{aff}(T)=\operatorname{aff}(P)$, and the reconstruction function maps $T$ to the indicator function of $\operatorname{aff}(T)$ on $\cX$. This function labels every point of $P$ by one. If $P=\varnothing$, it is the zero function, which agrees with $S$. Otherwise, let $h_a$ be a concept consistent with $S$. Then $a\ne0$, since $h_a$ takes the value one on $P\ne\varnothing$, so $\{x\in\mathbb{F}_2^m:a\cdot x=1\}$ is an affine hyperplane. It contains $P$, hence also $\operatorname{aff}(T)$, and it contains no location that $S$ labels zero. Thus the scheme is consistent. It retains at most $m$ points, since an affinely independent subset of an affine hyperplane of $\mathbb{F}_2^m$ has at most $m$ points.

\paragraph{A proper labeled scheme.}
Fix a total order on $\mathcal{P}_m$. Let $S$ be a sample, and let $T$ be a maximal linearly independent subset of its locations, so that $|T|\le m$ and every location of $S$ lies in the span of $T$. The scheme retains the examples of $S$ at the points of $T$, and the reconstruction function returns the first member of $\mathcal{P}_m$ that is consistent with them. Let $h_a$ be a concept consistent with $S$. It is consistent with the retained examples, so the reconstruction function returns some $h_{a'}$, and $a\cdot x=a'\cdot x$ for every $x\in T$. By linearity, the same holds for every $x$ in the span of $T$, which contains all locations of $S$. Thus the scheme is consistent and proper, and it uses no auxiliary bits. Its reconstruction function is of the simple kind considered in \cref{app:orders}.

\paragraph{No proper pure unlabeled scheme.}
Let $m\ge4$, and suppose that $(\kappa,\rho)$ is a proper pure unlabeled scheme for $\mathcal{P}_m$. We derive a contradiction from its behavior on samples with at most two examples, so the size of the scheme plays no role.

We first normalize the reconstruction from the empty set. The empty sample has the empty compression set, so by properness, $\rho(\varnothing)=h_b$ for some $b\in\mathbb{F}_2^m$. Replacing every example $(x,y)$ of a sample by $(x,y+h_b(x))$ keeps its locations, and the result is again a sample, since $h_a+h_b=h_{a+b}$. Hence another proper pure unlabeled scheme for $\mathcal{P}_m$ is obtained by compressing the modified sample with $\kappa$ and adding $h_b$ to the function that $\rho$ reconstructs. It is consistent, since adding $h_b$ restores the original labels, and it is proper, since $\mathcal{P}_m$ is closed under adding $h_b$. Its reconstruction from $\varnothing$ is $h_b+h_b=h_0$, the zero function. We may therefore assume that $\rho(\varnothing)=h_0$.

For $x\in\cX$, let $g_x=\rho(\{x\})$. As $x\ne0$, the singleton $\{(x,1)\}$ is a sample. Since $h_0(x)=0$, it must compress to $\{x\}$. Thus $g_x(x)=1$, so by properness $g_x$ is a nonzero linear functional.

\begin{claim}\label{cl:appA1b-tournament}
For all distinct $x,z\in\cX$, we have $g_x(z)+g_z(x)=1$, where the sum is taken in the integers.
\end{claim}

\begin{proof}
The points $x$ and $z$ are distinct and nonzero, so they are linearly independent over $\mathbb{F}_2$, and $\mathcal{P}_m$ shatters $\{x,z\}$. Thus each of the four labelings of $\{x,z\}$ is a sample. The four compression sets must be distinct, since no reconstruction can agree with two different labelings of $\{x,z\}$. They are therefore exactly the four subsets of $\{x,z\}$. In particular, $g_x$ and $g_z$ agree with two different samples with locations $\{x,z\}$, so they differ on $\{x,z\}$. As $g_x(x)=g_z(z)=1$, the values $g_x(z)$ and $g_z(x)$ are not both one, that is, $g_x(z)+g_z(x)\le1$.

We now show that the average of these sums over all unordered pairs is one. Put $n=|\cX|=2^m-1$. A nonzero linear functional on $\mathbb{F}_2^m$ vanishes exactly on a hyperplane, which has $2^{m-1}$ elements, so it takes the value one at the remaining $2^{m-1}$ vectors, all of which are nonzero. Since $g_x(x)=1$, this gives $\sum_{z\ne x}g_x(z)=2^{m-1}-1=(n-1)/2$ for every $x\in\cX$. Summing over $x$, we obtain
\[
\sum_{\{x,z\}}\bigl(g_x(z)+g_z(x)\bigr)=\frac{n(n-1)}{2}=\binom n2,
\]
where the sum ranges over the $\binom n2$ unordered pairs of distinct points of $\cX$. Each term is at most one, so each term equals one.
\end{proof}

In other words, orienting every pair of distinct points $x,z$ from $x$ to $z$ when $g_x(z)=1$ gives a tournament on $\cX$. The contradiction comes from comparing ranks over $\mathbb{F}_2$. The tournament matrix with ones on the diagonal has rank at most $m$, since its rows record the values of the functionals $g_x$. Yet the sum of this matrix and its transpose has rank $2^m-2$.

Let $\Gamma=(g_x(z))_{x,z\in\cX}$, a square matrix of order $n$ with entries in $\{0,1\}$, and let $\mathbf{J}$ and $\mathbf{I}$ be the all-one and the identity matrices of order $n$. The diagonal entries of $\Gamma$ are $g_x(x)=1$, so \cref{cl:appA1b-tournament} gives
\[
\Gamma+\Gamma^{\top}=\mathbf{J}+\mathbf{I}
\]
over the integers, and hence over $\mathbb{F}_2$. All ranks below are over $\mathbb{F}_2$. Every row of $\Gamma$ is the vector of values on $\cX$ of a linear functional, so it lies in the image of the linear map $a\mapsto(a\cdot z)_{z\in\cX}$ from $\mathbb{F}_2^m$, and $\operatorname{rank}\Gamma\le m$. On the other hand, let $\mathbf{1}$ be the all-one vector. For $v\in\mathbb{F}_2^{\cX}$, we have $(\mathbf{J}+\mathbf{I})v=\bigl(\sum_zv_z\bigr)\mathbf{1}+v$, so $(\mathbf{J}+\mathbf{I})v=0$ forces $v=\bigl(\sum_zv_z\bigr)\mathbf{1}$, and $(\mathbf{J}+\mathbf{I})\mathbf{1}=(n+1)\mathbf{1}=0$ because $n$ is odd. Hence the kernel of $\mathbf{J}+\mathbf{I}$ is spanned by $\mathbf{1}$, and $\operatorname{rank}(\mathbf{J}+\mathbf{I})=n-1$. By the subadditivity of rank,
\[
2^m-2=\operatorname{rank}(\mathbf{J}+\mathbf{I})\le\operatorname{rank}\Gamma+\operatorname{rank}\Gamma^{\top}\le2m,
\]
which fails for $m\ge4$. This contradiction finishes the proof.
\end{proof}

The obstruction is due to properness, since without it $\mathcal{P}_m$ has a pure unlabeled scheme of the optimal size $m$. In particular, the example gives no superlinear lower bound for unrestricted sample compression.

\section{Recursive Teaching and Littlestone Dimension}\label{app:littlestone}

How large must the domain of a class as in \cref{thm:main} be? We prove that the recursive teaching dimension of a finite class is at most its VC dimension times a factor that is logarithmic in its Littlestone dimension (\cref{thm:littlestone}). It follows that if either the recursive teaching dimension or the non-clashing teaching dimension grows quadratically in the VC dimension, the Littlestone dimension must grow at least exponentially. On a finite domain, the number of points must then grow at least doubly exponentially (\cref{cor:littlestone}). The proof is elementary. Its main step counts the paths of a tree that nearly agree with members of a class of small Littlestone dimension, using Littlestone's Standard Optimal Algorithm (\cref{lem:path-count}).

Throughout this appendix, classes are finite, but the domain $\cX$ may be infinite. The definitions of \cref{sec:results} and the proof of \eqref{eq:nctd-rtd} do not use the finiteness of $\cX$, so they apply without change.

\paragraph{Littlestone dimension.}
We follow Littlestone \cite{Lit88}. A \emph{tree} of depth $n\ge0$ is a complete binary tree of depth $n$ whose internal nodes are labeled by points of $\cX$, and in which the two edges from every internal node to its children are labeled $0$ and $1$. A \emph{path} of the tree goes from the root to a leaf. If it visits the internal nodes labeled $x_1,\dots,x_n$ and follows the edges labeled $y_1,\dots,y_n$, in this order, we identify it with the sequence of examples $(x_1,y_1),\dots,(x_n,y_n)$. Informally, the tree first asks for the label of $x_1$, and each answer determines the next point to be asked.

A function $g$ \emph{disagrees} with a sequence $(x_1,y_1),\dots,(x_n,y_n)$ of examples at \emph{position}~$t$ if $g(x_t)\ne y_t$, and $g$ is consistent with the sequence if it disagrees with it at no position. A class $\cG$ \emph{shatters} a tree if every path of the tree is consistent with some member of $\cG$. The \emph{Littlestone dimension} $\Ldim(\cG)$ is the largest depth of a tree shattered by $\cG$. A tree of depth $0$ has a single path, the empty sequence, so it is shattered by every nonempty class. The empty class shatters no tree, and we set $\Ldim(\varnothing)=-1$.

For a set $S$ of examples, the \emph{version space} $\cG_S=\{g\in\cG:S\subseteq S_g\}$ is the set of members of $\cG$ consistent with $S$, and we write $\cG_{(x,b)}$ for $\cG_{\{(x,b)\}}$. A tree shattered by a subclass of $\cG$ is also shattered by $\cG$, so $\Ldim(\cG_S)\le\Ldim(\cG)$. We need two further basic properties of the Littlestone dimension \cite{Lit88}.

\begin{fact}\label{fact:appB-ldim}
Let $\cG$ be a nonempty class.
\begin{enumerate}[label=(\roman*)]
\item $2^{\Ldim(\cG)}\le|\cG|$. In particular, $\Ldim(\cG)$ is finite.
\item For every point $x\in\cX$, at least one of the classes $\cG_{(x,0)}$ and $\cG_{(x,1)}$ has Littlestone dimension smaller than $\Ldim(\cG)$.
\end{enumerate}
\end{fact}

\begin{proof}
(i) Let $\cG$ shatter a tree of depth $n$. Two distinct paths of the tree split at some node, labeled by a point $x$, and they give $x$ different labels there; hence no function is consistent with both paths. Thus, the $2^n$ paths of the tree are consistent with $2^n$ distinct members of $\cG$, and $2^n\le|\cG|$. Since $\cG$ shatters the tree of depth $0$, it follows that the largest depth of a tree shattered by $\cG$ exists and is at most $\log_2|\cG|$, which proves (i).

(ii) Let $D=\Ldim(\cG)$, which is nonnegative since $\cG$ is nonempty, and suppose that $\cG_{(x,0)}$ and $\cG_{(x,1)}$ both have Littlestone dimension $D$ (neither can have more, since $\Ldim(\cG_S)\le\Ldim(\cG)$ for every $S$). Then, for each $b\in\{0,1\}$, the class $\cG_{(x,b)}$ shatters a tree of depth $D$. Consider the tree of depth $D+1$ whose root is labeled $x$ and whose subtree below the edge labeled $b$ is a tree of depth $D$ shattered by $\cG_{(x,b)}$, for each $b\in\{0,1\}$. A path of this tree that starts with the edge labeled $b$ continues along a path of this subtree, which is consistent with a member of $\cG_{(x,b)}$. This member labels $x$ by $b$, so it is consistent with the whole path. Hence $\cG$ shatters a tree of depth $D+1$, a contradiction.
\end{proof}

We can now state the main result of this appendix.

\begin{theorem}\label{thm:littlestone}
There is a universal constant $C$ such that every finite class $\cH\subseteq\{0,1\}^{\cX}$ with $d=\VC(\cH)\ge1$ satisfies
\[
\RTD(\cH)\le Cd\log_2\bigl(1+\Ldim(\cH)/d\bigr).
\]
\end{theorem}

We first derive the consequence for classes with quadratic teaching dimensions, and then prove \cref{thm:littlestone}.

\begin{corollary}\label{cor:littlestone}
For every $c>0$ there are $c'>0$ and $d_0$, depending only on $c$, such that the following holds. Let $\cH\subseteq\{0,1\}^{\cX}$ be a finite class with $\VC(\cH)=d\ge d_0$, and suppose that $\RTD(\cH)\ge cd^2$ or $\NCTD(\cH)\ge cd^2$. Then $\Ldim(\cH)\ge2^{c'd}$, and if $\cX$ is finite, then $|\cX|\ge2^{2^{c'd}}$.
\end{corollary}

\begin{proof}
Let $C$ be the constant of \cref{thm:littlestone}, put $c'=c/(2C)$ and $d_0=\max\{3,2C/c\}$, and let $D=\Ldim(\cH)$. If $\NCTD(\cH)\ge cd^2$, then also $\RTD(\cH)\ge cd^2$, by \eqref{eq:nctd-rtd}. Thus, in both cases, \cref{thm:littlestone} gives $cd^2\le Cd\log_2(1+D/d)$, that is,
\[
\log_2(1+D/d)\ge cd/C=2c'd.
\]
Since $d\ge2C/c$, we have $2^{c'd}\ge2$, and since $u^2-1\ge u$ for every $u\ge2$, it follows that $D/d\ge2^{2c'd}-1\ge2^{c'd}$. In particular, $\Ldim(\cH)=D\ge2^{c'd}$.

Now let $\cX$ be finite. Since $\cH$ shatters a set of $d$ points, $|\cX|\ge d$, and the Sauer--Shelah bound \eqref{eq:sauer} with $Y=\cX$ gives $|\cH|\le(e|\cX|/d)^d$. Together with $2^D\le|\cH|$ (\cref{fact:appB-ldim}(i)), this gives $2^{D/d}\le e|\cX|/d$. Since $d\ge3>e$ and $D/d\ge2^{c'd}$, we conclude that
\[
|\cX|\ge\frac de\,2^{D/d}\ge2^{2^{c'd}}.
\qedhere
\]
\end{proof}

For comparison, consider the domain of $\cH_d$ in our construction. Write $n_i=\log_2|\cX_i|$. By \eqref{eq:parameters} and \eqref{eq:key}, a key takes $O(k^2)$ bits, so a whitelist of fewer than $p$ keys takes $O(pk^2)$ bits. Hence $\log_2 s_i=O(pk^2)$. Since $C_i^4\le q_i<q_0C_i^4$ and $|\cX_i|=2q_i^2|\cX_{i-1}|$, the definitions in \cref{sec:array} give
\[
1+9n_{i-1}\le n_i\le 9n_{i-1}+O(pk^2).
\]
Starting from $n_0=0$ and iterating gives $n_k=2^{\Theta(k)}$. Since $k=\Theta(d^2)$ and padding adds at most $d$ points, the domain of $\cH_d$ has $2^{2^{\Theta(d^2)}}$ points.

\paragraph{Teaching in rounds.}
We turn to the proof of \cref{thm:littlestone}. By \eqref{eq:intro-rtd}, we need to show that every nonempty subclass $\cG$ of $\cH$ has a member with a small teaching set in $\cG$. We can choose some of the examples before deciding which member to teach. If $S$ is a set of examples, $h\in\cG_S$, and $T$ is a teaching set for $h$ in $\cG_S$, then $S\cup T$ is a teaching set for $h$ in $\cG$. Indeed, $S\cup T\subseteq S_h$, and every member of $\cG$ consistent with $S\cup T$ lies in $\cG_S$ and is consistent with $T$, so it equals $h$.

We choose $S$ in rounds. Each round adds $O(d)$ examples to $S$, which halve the Littlestone dimension of $\cG_S$ while keeping $\cG_S$ nonempty (\cref{lem:halving} below). After $O(\log(1+\Ldim(\cH)/d))$ rounds, the Littlestone dimension of $\cG_S$ is at most $d$. Then the following observation, applied to $\cG_S$, provides a member $h$ of $\cG_S$ and a teaching set $T$ for $h$ in $\cG_S$ with at most $d$ examples.

\begin{observation}\label{obs:appB-teach}
Every nonempty class $\cG$ has a member $h$ with $\TD(h,\cG)\le\Ldim(\cG)$.
\end{observation}

\begin{proof}
We use induction on $|\cG|$. If $\cG=\{h\}$, then the empty set is a teaching set for $h$ in $\cG$. Otherwise, let $x$ be a point at which two members of $\cG$ differ. Then $\cG_{(x,0)}$ and $\cG_{(x,1)}$ are both nonempty, and by \cref{fact:appB-ldim}(ii), one of them, say $\cG_{(x,b)}$, has Littlestone dimension at most $\Ldim(\cG)-1$. Since $\cG_{(x,b)}$ is disjoint from the nonempty class $\cG_{(x,1-b)}$, it has fewer members than $\cG$, so by the induction hypothesis, some $h\in\cG_{(x,b)}$ has a teaching set $T$ in $\cG_{(x,b)}$ with $|T|\le\Ldim(\cG)-1$. As noted above, with $S=\{(x,b)\}$, the set $T\cup\{(x,b)\}$ is then a teaching set for $h$ in $\cG$. Hence $\TD(h,\cG)\le|T|+1\le\Ldim(\cG)$.
\end{proof}

The halving step is the main lemma of this appendix. We prove it after showing how it implies \cref{thm:littlestone}.

\begin{lemma}[Halving lemma]\label{lem:halving}
Let $d\ge1$ be an integer, and let $\cG$ be a class with $\VC(\cG)\le d$ and $D=\Ldim(\cG)\ge1$. Then there is a set $L$ of at most $16C_0d$ examples, where $C_0=512$, such that $\cG_L$ is nonempty and $\Ldim(\cG_L)\le\lfloor D/2\rfloor$.
\end{lemma}

\begin{proof}[Proof of \cref{thm:littlestone}]
Let $D=\Ldim(\cH)$, and let $\cG\subseteq\cH$ be nonempty. Put $L_0=\varnothing$. For $i=0,1,\dots$, as long as $\Ldim(\cG_{L_i})>d$, we apply \cref{lem:halving} to the nonempty class $\cG_{L_i}$; its VC dimension is at most $d$ since it is contained in $\cH$, and its Littlestone dimension is larger than $d\ge1$. This gives a set $L'$ of at most $16C_0d$ examples such that $\cG_{L_i\cup L'}$, the version space of $L'$ in $\cG_{L_i}$, is nonempty and has Littlestone dimension at most $\Ldim(\cG_{L_i})/2$, and we put $L_{i+1}=L_i\cup L'$. Since $\Ldim(\cG_{L_0})\le D$, we get $\Ldim(\cG_{L_i})\le D/2^i$ for every $i$ for which $L_i$ is defined. Hence the process stops after some number $m$ of rounds, where $m=0$ if $D\le d$, and $m\le\lceil\log_2(D/d)\rceil$ if $D>d$, since $D/2^i\le d$ for $i=\lceil\log_2(D/d)\rceil$.

The class $\cG_{L_m}$ is nonempty and has Littlestone dimension at most $d$. By \cref{obs:appB-teach}, some $h\in\cG_{L_m}$ has a teaching set $T$ in $\cG_{L_m}$ with $|T|\le d$. As noted before \cref{obs:appB-teach}, with $S=L_m$, the set $L_m\cup T$ is then a teaching set for $h$ in $\cG$, and hence
\[
\TD(h,\cG)\le|L_m|+|T|\le16C_0dm+d.
\]

It remains to bound $m$ in terms of $\log_2(1+D/d)$. Let $\{x_1,\dots,x_d\}$ be a set of size $d$ shattered by $\cH$. Then $\cH$ shatters the tree of depth $d$ whose internal nodes at depth $t-1$ are labeled $x_t$, for every $t\in[d]$, since every path of this tree labels each of the points $x_1,\dots,x_d$ once, and every such labeling agrees with some member of $\cH$. Hence $D\ge d$, and $\log_2(1+D/d)\ge1$. If $D>d$, it follows that
\[
m\le1+\log_2(D/d)\le2\log_2(1+D/d),
\]
and this bound also holds if $D\le d$, since then $m=0$. Using $\log_2(1+D/d)\ge1$ once more, we obtain $\TD(h,\cG)\le16C_0dm+d\le(32C_0+1)d\log_2(1+D/d)$. Since $\cG$ was an arbitrary nonempty subclass of $\cH$, the definition \eqref{eq:intro-rtd} gives the theorem with $C=32C_0+1$.
\end{proof}

\paragraph{Stacking shattered trees.}
We prove \cref{lem:halving} by contradiction. Let $\cG$ be as in the lemma. Suppose that every nonempty version space defined by at most $16C_0d$ examples has Littlestone dimension larger than $D/2$. We start with a tree of depth larger than $D/2$ shattered by $\cG$. At each leaf, \cref{fact:appB-agree} lets us keep at most $C_0d$ examples from the path to that leaf. Every member of the resulting version space disagrees with the path on at most a sixteenth of its positions. The version space is nonempty, so by assumption it shatters another tree of depth larger than $D/2$. We attach this tree at the leaf. We repeat this construction within each version space, keeping the examples from all previous stages.

After sixteen stages we obtain a tree of depth larger than $8D$ in which every path disagrees with some member of $\cG$ on at most a sixteenth of its positions. By \cref{lem:path-count} below, only a small fraction of the paths in a tree this deep can be this close to members of a class of Littlestone dimension $D$. The reason is that such a path is determined by the positions at which the member of $\cG$ disagrees with it, together with the at most $D$ times at which Littlestone's Standard Optimal Algorithm makes a mistake on the labels of this member.

We first show how to choose the examples that restrict the class. The following fact is standard, and we include the double-sampling proof of Vapnik and Chervonenkis \cite{VC71} to keep the constants explicit. Here $C_0=512$ is the constant of \cref{lem:halving}.

\begin{fact}\label{fact:appB-agree}
Let $d\ge1$ be an integer, and let $\cG$ be a class with $\VC(\cG)\le d$. For every sequence $(x_1,y_1),\dots,(x_n,y_n)$ of $n\ge1$ examples, there is a set $S'$ of at most $C_0d$ of these examples such that every member of $\cG$ consistent with $S'$ disagrees with the sequence on at most $n/16$ positions.
\end{fact}

\begin{proof}
Let $m=C_0d$, and for $g\in\cG$, let $E_g\subseteq[n]$ be the set of positions at which $g$ disagrees with the sequence. Draw positions $z_1,\dots,z_{2m}$ independently and uniformly from $[n]$; the set $S'$ will be formed from the first $m$ of them, and the other $m$ serve only in the analysis. Let $B$ be the event that some $g\in\cG$ with $|E_g|>n/16$ satisfies $z_t\notin E_g$ for all $t\le m$. If $B$ does not occur, then the set $S'$ of the examples at the positions $z_1,\dots,z_m$ has the required property. Indeed, it has at most $m$ elements, and every member $g$ of $\cG$ consistent with $S'$ satisfies $z_t\notin E_g$ for all $t\le m$, so $|E_g|\le n/16$. It therefore suffices to show that $\Pr(B)<1$. To this end, we compare $B$ with the event $B'$ that some $g\in\cG$ satisfies $z_t\notin E_g$ for all $t\le m$ and $z_t\in E_g$ for at least $16d$ indices $t>m$.

First, we show that $\Pr(B)\le2\Pr(B')$. On the event $B$, choose a witness $g$ to $B$ using only the draws $z_1,\dots,z_m$. We condition on $z_1,\dots,z_m$ in the following calculation. The number $X$ of indices $t>m$ with $z_t\in E_g$ is binomial with mean $\mathbb{E}X=m|E_g|/n>m/16=32d$ and variance at most $\mathbb{E}X$. By Chebyshev's inequality, the conditional probability that $X<16d$ is at most
\[
\Pr\bigl(|X-\mathbb{E}X|>\mathbb{E}X/2\bigr)\le\frac{4}{\mathbb{E}X}<\frac1{8d}\le\frac12.
\]
Since $B'$ occurs whenever $B$ occurs and $X\ge16d$, we get $\Pr(B')\ge\Pr(B)/2$.

Next, we show that $\Pr(B')\le(2eC_0)^d2^{-16d}$. We first draw all the positions and then divide them at random into two groups of equal size. Let $z'_1,\dots,z'_{2m}$ be independent uniform positions in $[n]$, and let $\theta$ be an independent uniformly random permutation of $[2m]$. Then $z'_{\theta(1)},\dots,z'_{\theta(2m)}$ are again independent uniform positions in $[n]$, so we may assume that $z_t=z'_{\theta(t)}$ for every $t$. Fix $z'_1,\dots,z'_{2m}$, and let $Y$ be the set of the points $x_{z'_t}$ for $t\in[2m]$, so that $|Y|\le2m$. For $g\in\cG$, the set $J_g=\{t\in[2m]:z'_t\in E_g\}$ is determined by the restriction of $g$ to $Y$. By the Sauer--Shelah lemma \cite{Sau72,She72}, the members of $\cG$ have at most $\sum_{j=0}^{d}\binom{|Y|}{j}\le\sum_{j=0}^{d}\binom{2m}{j}$ distinct restrictions to $Y$. Hence, by the second inequality of \eqref{eq:sauer}, with $2m$ in place of $|Y|$, the set $J_g$ takes at most $(2em/d)^d=(2eC_0)^d$ values as $g$ ranges over $\cG$.

Since $z_t\in E_g$ exactly when $t\in\theta^{-1}(J_g)$, the event $B'$ occurs only if some $J_g$ has at least $16d$ elements and $\theta^{-1}(J_g)$ is disjoint from $[m]$. For a fixed set $J\subseteq[2m]$ of size $a\ge16d$, the set $\theta^{-1}(J)$ is a uniformly random $a$-subset of $[2m]$, so it is disjoint from $[m]$ with probability
\[
\binom{m}{a}\Big/\binom{2m}{a}=\prod_{i=0}^{a-1}\frac{m-i}{2m-i}\le2^{-a}\le2^{-16d}.
\]
By a union bound over the values of $J_g$, the conditional probability of $B'$ given $z'_1,\dots,z'_{2m}$ is at most $(2eC_0)^d2^{-16d}$, and hence so is $\Pr(B')$.

Combining the two bounds, and using $2eC_0=1024e<3072$ and $2^{16}=65536$, we obtain
\[
\Pr(B)\le2(1024e)^d2^{-16d}<2\Bigl(\frac{3072}{65536}\Bigr)^d<1.
\qedhere
\]
\end{proof}

To count paths, we use the Standard Optimal Algorithm of Littlestone \cite{Lit88}. Given a class $\cG$ and a sequence $(x_1,y_1),\dots,(x_n,y_n)$ of examples, let $P_t=\{(x_1,y_1),\dots,(x_t,y_t)\}$ for $0\le t\le n$. At each time $t\in[n]$, the algorithm predicts the label $b\in\{0,1\}$ that maximizes $\Ldim(\cG_{P_{t-1}\cup\{(x_t,b)\}})$, breaking ties in favor of $0$, and it makes a \emph{mistake} at time $t$ if this label differs from $y_t$. Thus, its prediction at time $t$ depends only on $(x_1,y_1),\dots,(x_{t-1},y_{t-1})$ and $x_t$. Littlestone showed that it makes at most $\Ldim(\cG)$ mistakes on every sequence consistent with a member of $\cG$; we include the short proof for completeness.

\begin{fact}\label{fact:appB-soa}
If a sequence of examples is consistent with a member of $\cG$, then the Standard Optimal Algorithm for $\cG$ makes at most $\Ldim(\cG)$ mistakes on it.
\end{fact}

\begin{proof}
Let $h\in\cG$ be consistent with the sequence $(x_1,y_1),\dots,(x_n,y_n)$. The version spaces $\cG_{P_0}\supseteq\cG_{P_1}\supseteq\dots\supseteq\cG_{P_n}$ all contain $h$, so their Littlestone dimensions form a nonincreasing sequence of nonnegative integers that starts at $\Ldim(\cG_{P_0})=\Ldim(\cG)$. Suppose that the algorithm makes a mistake at time $t$. Then $\cG_{P_t}$ is the set of members of $\cG_{P_{t-1}}$ that label $x_t$ differently from the prediction. Since the algorithm predicts a label that maximizes the Littlestone dimension, $\Ldim(\cG_{P_t})$ is the minimum of the Littlestone dimensions of the two sets $\cG_{P_{t-1}\cup\{(x_t,b)\}}$, $b\in\{0,1\}$. By \cref{fact:appB-ldim}(ii), applied to $\cG_{P_{t-1}}$ and $x_t$, this minimum is strictly less than $\Ldim(\cG_{P_{t-1}})$. Thus, every mistake decreases the Littlestone dimension of the version space by at least one, and there are at most $\Ldim(\cG)$ mistakes.
\end{proof}

\begin{lemma}\label{lem:path-count}
Let $\cG$ be a class of Littlestone dimension $D$, and let $n\ge1$ and $\ell\ge0$ be integers. Every tree of depth $n$ has at most
\[
\sum_{j=0}^{D+\ell}\binom{2n}{j}
\]
paths with which some member of $\cG$ disagrees on at most $\ell$ positions.
\end{lemma}

\begin{proof}
We assign to each such path a set of at most $D+\ell$ elements of $[2n]$, and we show that the path can be recovered from this set. Since $[2n]$ has $\sum_{j=0}^{D+\ell}\binom{2n}{j}$ subsets of size at most $D+\ell$, this proves the lemma.

Let $(x_1,y_1),\dots,(x_n,y_n)$ be such a path, and choose $g\in\cG$ that disagrees with it on a set $E\subseteq[n]$ of at most $\ell$ positions. Run the Standard Optimal Algorithm for $\cG$ on the sequence $(x_1,g(x_1)),\dots,(x_n,g(x_n))$, and let $A\subseteq[n]$ be the set of times at which it makes a mistake. This sequence is consistent with $g$, so $|A|\le D$ by \cref{fact:appB-soa}. We assign to the path the set $A\cup\{n+t:t\in E\}$, which has at most $D+\ell$ elements.

The set determines both $A$ and $E$, since $A\subseteq[n]$ and the positions in $E$ have been shifted by $n$. We recover $x_t$, $g(x_t)$ and $y_t$, in this order, for each $t=1,\dots,n$. Let $t\in[n]$, and suppose that $x_{t'}$, $g(x_{t'})$ and $y_{t'}$ are known for all $t'<t$. The labels $y_1,\dots,y_{t-1}$ determine the node of the path at depth $t-1$, and $x_t$ is the label of this node. The prediction of the algorithm at time $t$ is determined by $(x_1,g(x_1)),\dots,(x_{t-1},g(x_{t-1}))$ and $x_t$. The prediction is $g(x_t)$ if $t\notin A$ and the opposite label if $t\in A$. This determines $g(x_t)$. Finally, $y_t=g(x_t)$ if $t\notin E$, and $y_t\ne g(x_t)$ if $t\in E$. Thus, the set determines the path.
\end{proof}

\begin{proof}[Proof of \cref{lem:halving}]
Let $s=\lfloor D/2\rfloor+1$, so that $D\le2s-1$. Suppose, for a contradiction, that $\Ldim(\cG_L)\ge s$ for every set $L$ of at most $16C_0d$ examples with $\cG_L\ne\varnothing$. We build a tree of depth $16s$ in sixteen stages of depth $s$. Along the way, we attach to every node $v$ at depth $is$, for $0\le i\le16$, a set $L(v)$ of at most $iC_0d$ examples such that $\cG_{L(v)}$ is nonempty. We start with the root, to which we attach the empty set.

Let $0\le i<16$, and let $v$ be a node at depth $is$. Since $\cG_{L(v)}$ is nonempty and $|L(v)|\le16C_0d$, our assumption gives $\Ldim(\cG_{L(v)})\ge s$. Hence $\cG_{L(v)}$ shatters a tree of depth $s$ (cut a shattered tree of depth $\Ldim(\cG_{L(v)})$ at depth $s$), and we place this tree with its root at $v$. Each path $Q$ of the placed tree ends at a node $w$ at depth $(i+1)s$, and since $\cG_{L(v)}$ shatters the placed tree, $Q$ is consistent with some $h\in\cG_{L(v)}$. Let $S'_Q$ be the set given by \cref{fact:appB-agree}, applied to $\cG$ and to the sequence of the $s$ examples of $Q$, and put $L(w)=L(v)\cup S'_Q$. Then $|L(w)|\le(i+1)C_0d$. The class $\cG_{L(w)}$ contains $h$, since $h$ is consistent with $L(v)$ and with $S'_Q$, which consists of examples of $Q$. Moreover, every member of $\cG_{L(w)}$ is consistent with $S'_Q$, so it disagrees with $Q$ on at most $s/16$ positions.

After the sixteenth stage, the tree has depth $16s$. Consider any of its $2^{16s}$ paths, and let $v_0,v_1,\dots,v_{16}$ be its nodes at depths $0,s,\dots,16s$. For $i<16$, the part of the path between $v_i$ and $v_{i+1}$ is a path $Q_i$ of the tree placed at $v_i$, and $L(v_{i+1})=L(v_i)\cup S'_{Q_i}$. Hence $L(v_{16})$ contains all sixteen sets $S'_{Q_0},\dots,S'_{Q_{15}}$. Each member of the nonempty class $\cG_{L(v_{16})}$ therefore disagrees with each $Q_i$ on at most $s/16$ positions, and with the whole path on at most $s$ positions. A point may be asked several times along the path, possibly with different labels. This causes no difficulty, since \cref{fact:appB-agree,lem:path-count} count positions, not points.

Thus, for every path of the tree, some member of $\cG$ disagrees with it on at most $s$ positions. By \cref{lem:path-count}, applied to $\cG$ with $n=16s$ and $\ell=s$, and since $D+s\le3s$,
\[
2^{16s}\le\sum_{j=0}^{D+s}\binom{32s}{j}\le\sum_{j=0}^{3s}\binom{32s}{j}\le\Bigl(\frac{32e}{3}\Bigr)^{3s}<32^{3s}=2^{15s},
\]
a contradiction. Here the third inequality is the second inequality of \eqref{eq:sauer}, with $32s$ in place of $|Y|$ and $3s$ in place of $d$, and the fourth uses $e<3$.
\end{proof}

\section{Additional Combinatorial Bounds}\label{app:additional}

In this appendix we extend the lower bounds of \cref{sec:main-bounds} in two directions. In \cref{app:variants}, we show that they carry over, up to a logarithmic factor, to fractional versions of the teaching parameters, in which a teacher may spread weight over the domain. We also record there that the positive and the average non-clashing teaching dimensions of $\cH_d$ are of order $d^2$, which follows from \cref{sec:main-bounds}. In \cref{app:dense}, we show that there is a universal constant $c>0$ such that the recursive and non-clashing lower bounds hold, up to a constant factor, in every subclass of $\cH_d$ with at least $2^{-cd^2}|\cH_d|$ members. Moreover, after an arbitrary deletion of concepts, all but at most $2^{-cd^2}|\cH_d|$ of the remaining concepts still need $\Omega(d^2)$ examples to be taught within the remaining class.

Throughout this appendix, $d$ is sufficiently large, and $\cH_d$ is the class of VC dimension $d$ that \cref{sec:vc-prescribe} builds from the class $\cH_r$ of an admissible tuple. Recall that $r$ is the largest power of two with $C_*r\le d$, where $C_*$ is the universal constant of \cref{thm:record}, so that $d/(2C_*)<r\le d/C_*$. In particular, $k=r^2=\Theta(d^2)$ and $\log r=\Theta(\log d)$.

\subsection{Variants of Teaching Dimension}\label{app:variants}

To define fractional versions of the teaching parameters, we first describe teaching sets by their points. A teaching set for $h\in\cH$ is a subset of $S_h$, so specifying its points determines their labels. The examples of $h$ on a set of points teach $h$ exactly when the points meet the \emph{disagreement set}
\[
\DIS(h,g)=\{x\in\cX:h(x)\neq g(x)\}
\]
for every $g\in\cH\setminus\{h\}$. A fractional teacher replaces this set of points by nonnegative weights. Formally, a \emph{fractional teacher} for $h$ in $\cH$ is a function $w\colon\cX\to[0,\infty)$ such that
\[
\sum_{x\in\DIS(h,g)}w(x)\ge1\qquad\text{for every }g\in\cH\setminus\{h\}.
\]
Its \emph{cost} is $\sum_{x\in\cX}w(x)$, and the \emph{fractional teaching dimension} $\fTD(h,\cH)$ is the minimum cost of a fractional teacher for $h$ in $\cH$. In analogy with \eqref{eq:intro-rtd}, the \emph{fractional recursive teaching dimension} is
\[
\fRTD(\cH)=\max_{\varnothing\neq\cG\subseteq\cH}\ \min_{h\in\cG}\fTD(h,\cG).
\]
In the same way, a map $h\mapsto T_h$ with $T_h\subseteq S_h$ is non-clashing exactly when, for all distinct $h,g\in\cH$, the points of $T_h\cup T_g$ meet $\DIS(h,g)$. A \emph{fractional non-clashing map} on $\cH$ assigns to each $h\in\cH$ a function $w_h\colon\cX\to[0,\infty)$ such that
\begin{equation}\label{eq:appC-fnc}
\sum_{x\in\DIS(h,g)}\bigl(w_h(x)+w_g(x)\bigr)\ge1\qquad\text{for all distinct }h,g\in\cH,
\end{equation}
and the \emph{cost} of $h$ under the map is $\sum_{x\in\cX}w_h(x)$. The \emph{fractional non-clashing teaching dimension} $\fNCTD(\cH)$ is the minimum, over all fractional non-clashing maps on $\cH$, of the largest cost, and the \emph{average fractional non-clashing teaching dimension} $\fNCTDavg(\cH)$ is the minimum of the average cost. Each of these minima is attained, since it is the optimal value of a feasible linear program whose objective is bounded below by zero.

The indicator function of the points of a teaching set for $h$ is a fractional teacher for $h$ whose cost is the size of the teaching set. In the same way, replacing each set $T_h$ of a non-clashing map by the indicator function of its points gives a fractional non-clashing map in which the cost of $h$ is $|T_h|$. Hence every fractional parameter is at most the corresponding integral one: $\fTD(h,\cH)\le\TD(h,\cH)$, $\fRTD(\cH)\le\RTD(\cH)$, $\fNCTD(\cH)\le\NCTD(\cH)$ and $\fNCTDavg(\cH)\le\NCTDavg(\cH)$.

We show that our quadratic lower bounds survive this relaxation, up to a logarithmic factor, when the tables satisfy one further condition. Let $\Lambda=8\log_2r$. We say that the tables satisfy the \emph{uniform load estimate} if, for every level $m$ and all $y,y'\in\F$, at most $M\Lambda$ letters $(j,c)$ with $j>m$ in the batch of $m$ satisfy $\mu((m,j,c),y)=1$ or $\mu((m,j,c),y')=1$. This is a condition on the mask alone, and a random mask satisfies it (\cref{lem:load} below). The next theorem also records the order of the positive and the average non-clashing teaching dimensions of $\cH_d$.

\begin{theorem}\label{thm:variants}
The class $\cH_d$ satisfies $\NCTDp(\cH_d)=\Theta(d^2)$ and $\NCTDavg(\cH_d)=\Theta(d^2)$. If, moreover, the tables of $\cH_r$ satisfy the uniform load estimate, then, with $k=r^2$,
\[
\fTD(h,\cH_d)\ge\frac{k}{1+\Lambda}\quad\text{for every }h\in\cH_d,\qquad\text{and}\qquad\fNCTDavg(\cH_d)\ge\frac{(1-\varepsilon)k}{2(1+\Lambda)}.
\]
In this case, $\fTD(h,\cH_d)=\Omega(d^2/\log d)$ for every $h\in\cH_d$, and $\fRTD(\cH_d)$, $\fNCTD(\cH_d)$ and $\fNCTDavg(\cH_d)$ are all $\Omega(d^2/\log d)$.
\end{theorem}

The integral bounds in \cref{thm:variants} follow from \cref{sec:vc-prescribe}, since $k=\Theta(d^2)$. We prove the fractional bounds first for $\cH_r$ and then for $\cH_d$.

\paragraph{Replacements.}
The lower bounds of \cref{sec:main-bounds} compare a concept with the concepts obtained from it by provider replacement. Let $f\in\cH_r$, let $i$ be a level and $c$ a color, and let $g$ be the lower row of $f$ at level $i$. To obtain an \emph{$(i,c)$-replacement} of $f$, keep the homes of $f$ above level $i$. At level $i$, replace the home of $f$ by an ordinary provider of $(g,c)$ to that home. Choose the new lower row arbitrarily. These are the concepts $f'$ of \cref{obs:replacement}, so each of them differs from $f$, and by \cref{lem:graph}(iii), $f$ has an $(i,c)$-replacement for every level $i$ and every color $c$.

In the proof of \cref{prop:td}, every set of fewer than $k$ examples of $f$ is consistent with some replacement of $f$. A fractional teacher, however, may put small weights on many points, and then every replacement may disagree with $f$ at some point of positive weight. Choose one replacement for each level and color. The disagreement set of $f$ with each chosen replacement must have weight at least one. We sum these $kM$ inequalities and ask how often the weight of a single point can occur. By \cref{obs:replacement}, a replacement at a level above the departure level of a point acts on the entry of $f$ at this point by a switch. Thus we need to bound, for every history and every point, the number of switches that turn the history into $\star$ at this point.

\paragraph{The uniform load estimate.}
Part (i) of the next lemma shows that the uniform load estimate gives such a bound, and part (ii) proves that a random mask satisfies the estimate. For a random mask and fixed $m$, $y$ and $y'$, the expected number of letters counted in the estimate is $O(M\log r)$, since the rates $\nu(g)$ add up to $O(\log r)$. This factor $\log r$ is the source of the logarithmic loss in \cref{thm:variants}.

\begin{lemma}[Uniform load]\label{lem:load}
\leavevmode
\begin{enumerate}[label=(\roman*)]
\item If the tables satisfy the uniform load estimate, then for every history $\omega$ and every $x\in\cX$, at most $M\Lambda$ letters $(j,c)$ with $j$ above the birth level and the letters of $\omega$ satisfy $\sigma_{j,c}(\omega;x)=\star$.
\item If the mask is chosen at random as in \cref{lem:preservation}, then the uniform load estimate holds with probability tending to one as $r\to\infty$.
\end{enumerate}
\end{lemma}

\begin{proof}
(i) Let $\omega$ be a history and $x\in\cX$. If $\omega$ has no letter, then no switch makes a test on $\omega$, and there is nothing to prove. Otherwise, let $m$ be the level of the last letter of $\omega$. The proof of \cref{lem:preservation} shows that a letter $(j,c)$ with $j$ above the birth level and the letters of $\omega$ can satisfy $\sigma_{j,c}(\omega;x)=\star$ only if $j>m$ lies in the batch of $m$. It also gives a set $B_{\omega,x}\subseteq\F$ of at most two elements such that for every level $j>m$ in the batch of $m$ and every color $c$,
\[
\sigma_{j,c}(\omega;x)=\star\quad\Longleftrightarrow\quad\mu\bigl((m,j,c),y\bigr)=1\ \text{for some}\ y\in B_{\omega,x}.
\]
Choose $y,y'\in\F$ with $B_{\omega,x}\subseteq\{y,y'\}$. Then every letter $(j,c)$ with $j$ above the birth level and the letters of $\omega$ and with $\sigma_{j,c}(\omega;x)=\star$ has $j>m$ in the batch of $m$, and satisfies $\mu((m,j,c),y)=1$ or $\mu((m,j,c),y')=1$. By the uniform load estimate, there are at most $M\Lambda$ such letters.

(ii) Fix a level $m$ and $y,y'\in\F$, and let $n(m,y,y')$ be the number of letters $(j,c)$ with $j>m$ in the batch of $m$ such that $\mu((m,j,c),y)=1$ or $\mu((m,j,c),y')=1$. Distinct such letters give distinct queries $(m,j,c)$, so the events counted by $n(m,y,y')$ depend on disjoint sets of entries of the mask, and they are independent. By the union bound over $y$ and $y'$, the event for the letter $(j,c)$ has probability at most $2(1-e^{-\nu(j-m)})\le2\nu(j-m)$. Every gap $g\in\{1,\ldots,r-1\}$ is the gap $j-m$ of at most $M$ of these letters, and $\sum_{g=1}^{r-1}\nu(g)\le2\log r$ by the proof of \cref{lem:preservation}. To compute $\mathbb{E}\,2^{n(m,y,y')}$, write the random variable as a product with one factor per letter. This factor is two if the event occurs and one otherwise, so its expectation is one plus the probability of the event. Hence, by independence and $1+t\le e^t$,
\[
\mathbb{E}\,2^{n(m,y,y')}\le\prod_{(j,c)}\bigl(1+2\nu(j-m)\bigr)\le\exp\Bigl(2M\sum_{g=1}^{r-1}\nu(g)\Bigr)\le r^{4M}.
\]
Since $2^{M\Lambda}=r^{8M}$, Markov's inequality, applied to $2^{n(m,y,y')}$, gives $\Pr\{n(m,y,y')>M\Lambda\}\le r^{4M}/r^{8M}=r^{-4M}$. There are $k|\F|^2=r^{514}$ triples $(m,y,y')$, so by the union bound, the uniform load estimate fails with probability at most $r^{514-4M}$, which tends to zero.
\end{proof}

The uniform load estimate is a finitely checkable condition on the mask, and by \cref{lem:load}(ii), it holds with probability tending to one for the random choice of the tables in \cref{sec:admissible}. Hence, as explained there, it can be imposed together with the conditions of admissibility: the first tuple of the search that satisfies all seven conditions is admissible, so its class is constructed deterministically and satisfies every result of \cref{sec:main-bounds}. In the rest of this subsection, we assume that the tables satisfy the uniform load estimate.

\paragraph{Fractional bounds for $\cH_r$.}
We first show that, at every point, only a few pairs of a level and a color give replacements of a concept that disagree with it at this point.

\begin{lemma}\label{lem:appC-pairs}
Let $f\in\cH_r$ and $x\in\cX$. Then at most $M(1+\Lambda)$ pairs $(i,c)\in[k]\times[M]$ admit an $(i,c)$-replacement $f'$ of $f$ with $f'(x)\neq f(x)$.
\end{lemma}

\begin{proof}
Let $j$ be the departure level of $x$ with respect to $f$, put $\omega=A_k(f,x)$, and let $f'$ be an $(i,c)$-replacement of $f$. If $i<j$, then $A_k(f',x)=\omega$ by \cref{obs:replacement}(a), so $f'(x)=f(x)$. At most $M$ pairs $(i,c)$ have $i=j$. If $i>j$, then $A_k(f',x)=\sigma_{i,c}(\omega;x)$ by \cref{obs:replacement}(b). Since switches fix $\star$, it follows that $f'(x)\neq f(x)$ only if $\omega$ is a history and $\sigma_{i,c}(\omega;x)=\star$. The birth level and the letters of such a history are at most $j$ (\cref{sec:td}), so $i$ is above them, and by \cref{lem:load}(i), at most $M\Lambda$ pairs $(i,c)$ with $i>j$ satisfy $\sigma_{i,c}(\omega;x)=\star$. Altogether, at most $M+M\Lambda$ pairs $(i,c)$ admit an $(i,c)$-replacement that disagrees with $f$ at $x$.
\end{proof}

We can now prove the two fractional bounds for $\cH_r$.

\begin{proposition}\label{prop:appC-fractional}
Every $f\in\cH_r$ satisfies $\fTD(f,\cH_r)\ge k/(1+\Lambda)$. Moreover, $\fNCTDavg(\cH_r)\ge(1-\varepsilon)k/(2(1+\Lambda))$.
\end{proposition}

\begin{proof}
\emph{Fractional teaching.} Let $w$ be a fractional teacher for $f$ in $\cH_r$, and choose an $(i,c)$-replacement $f_{i,c}$ of $f$ for each of the $kM$ pairs $(i,c)$. Since $f_{i,c}\neq f$, the weight of $w$ on $\DIS(f,f_{i,c})$ is at least one. By \cref{lem:appC-pairs}, every point $x$ belongs to $\DIS(f,f_{i,c})$ for at most $M(1+\Lambda)$ pairs $(i,c)$. Hence
\[
kM\le\sum_{(i,c)}\ \sum_{x\in\DIS(f,f_{i,c})}w(x)\le M(1+\Lambda)\sum_{x\in\cX}w(x),
\]
so the cost of $w$ is at least $k/(1+\Lambda)$. As $w$ was arbitrary, this proves the first bound.

\emph{Average fractional non-clashing teaching.} Let $f\mapsto w_f$ be a fractional non-clashing map on $\cH_r$. We again want to sum many inequalities of the form \eqref{eq:appC-fnc} while controlling how often each weight occurs. For this we use maximal matchings in bipartite graphs whose vertices are pairs of a concept and a color. The reciprocal edges of \cref{obs:reciprocal} ensure that the matchings cover almost all vertices. Since a pair occurs at most once in each matching, \cref{lem:appC-pairs} bounds the coefficient of each $w_f(x)$ in the sum.

Fix a level $i$ and a higher home prefix at level $i$. Consider the graph whose vertices are the pairs $(f,c)$ of a concept $f$ with this higher home prefix and a color $c$. Two pairs $(f,c)$ and $(f',c')$ are adjacent if $f'$ is an $(i,c)$-replacement of $f$ and $f$ is an $(i,c')$-replacement of $f'$. A provider of a vertex of $G_i$ is one of its neighbors, so the concepts of two adjacent pairs have their homes at level $i$ on opposite sides of $G_i$. Hence the graph is bipartite: the pairs $(f,c)$ for which the home of $f$ at level $i$ is a point form one side, and the other pairs form the other side. Half of the $|\cX_i|$ concepts with this prefix have their home at level $i$ on each side of $G_i$ (\cref{sec:nctd}), so each side consists of $M|\cX_i|/2$ pairs.

Take a maximal matching in this graph. We claim that it has more than $(1-\varepsilon)M|\cX_i|/2$ edges. Otherwise, at least $\varepsilon M|\cX_i|/2$ pairs on each side are unmatched. Since each concept belongs to $M$ pairs, on each side at least $\varepsilon|\cX_i|/2$ concepts $f$ have a color $c_f$ for which $(f,c_f)$ is unmatched. Fix one such color for each of these concepts. Let $\mathcal{P}$ and $\mathcal{L}$ be the sets of local rows of these concepts whose homes at level $i$ are points and lines, respectively.

By \cref{obs:reciprocal}, applied to $\mathcal{P}$, $\mathcal{L}$ and these colors, some edge $uv$ of $G_i$, with $u$ a point, is reciprocal. Thus there are local rows $f=(u,g)\in\mathcal{P}$ and $f'=(v,h)\in\mathcal{L}$ such that $v$ is an ordinary provider of $(g,c_f)$ to $u$ and $u$ is an ordinary provider of $(h,c_{f'})$ to $v$. Then $f'$ is an $(i,c_f)$-replacement of $f$ and $f$ is an $(i,c_{f'})$-replacement of $f'$, so the unmatched pairs $(f,c_f)$ and $(f',c_{f'})$ are adjacent, which contradicts the maximality of the matching. Therefore, on one of the two sides, fewer than $\varepsilon M|\cX_i|/2$ pairs are unmatched. Every edge of the matching contains exactly one pair of this side, so the matching has more than $(1-\varepsilon)M|\cX_i|/2$ edges.

Choose such a matching for every level $i$ and every higher home prefix at level $i$. At each level $i$, the higher home prefixes partition $\cH_r$ into $|\cH_r|/|\cX_i|$ blocks of $|\cX_i|$ concepts, so the matchings at level $i$ have more than $(1-\varepsilon)M|\cH_r|/2$ edges in total. Summing over the $k$ levels, all the matchings together have more than $(1-\varepsilon)kM|\cH_r|/2$ edges.

Every edge joins pairs $(f,c)$ and $(f',c')$ of distinct concepts $f$ and $f'$, and we apply \eqref{eq:appC-fnc} to $f$ and $f'$. Summing over all edges, the right-hand sides add up to the number of edges. In the sum of the left-hand sides, the coefficient of $w_f(x)$ is the number of edges that join a pair $(f,c)$ to a pair $(f',c')$ with $f'(x)\neq f(x)$. For every level $i$ and color $c$, at most one edge of the matchings at level $i$ contains the pair $(f,c)$, and the concept $f'$ at the other end of this edge is an $(i,c)$-replacement of $f$. By \cref{lem:appC-pairs}, this coefficient is at most $M(1+\Lambda)$. Since there are more than $(1-\varepsilon)kM|\cH_r|/2$ edges, it follows that
\[
\frac{(1-\varepsilon)kM}{2}\,|\cH_r|<M(1+\Lambda)\sum_{f\in\cH_r}\sum_{x\in\cX}w_f(x).
\]
Thus the average cost of the map is greater than $(1-\varepsilon)k/(2(1+\Lambda))$. As the map was arbitrary, this proves the second bound.
\end{proof}

It remains to pass from $\cH_r$ to $\cH_d$, which we do by restricting to fibers, as in \cref{sec:vc-prescribe}.

\begin{proof}[Proof of the fractional bounds in \cref{thm:variants}]
The members of $\cH_d$ are the functions $(f,\chi)$ with $f\in\cH_r$ and $\chi\in\{0,1\}^Y$, and two members of the same fiber disagree only on $\cX$ (\cref{sec:vc-prescribe}). Let $w$ be a fractional teacher for $(f,\chi)$ in $\cH_d$. For every $f'\in\cH_r\setminus\{f\}$, we have $\DIS((f,\chi),(f',\chi))=\DIS(f,f')$, so the restriction of $w$ to $\cX$ is a fractional teacher for $f$ in $\cH_r$, and its cost is at most that of $w$. Hence $\fTD((f,\chi),\cH_d)\ge\fTD(f,\cH_r)$, which is at least $k/(1+\Lambda)$ by \cref{prop:appC-fractional}. Similarly, restricting a fractional non-clashing map on $\cH_d$ to the members of one fiber, and each of its functions to $\cX$, gives a fractional non-clashing map on $\cH_r$ with no larger costs. By \cref{prop:appC-fractional}, the average cost of the map over every fiber is at least $(1-\varepsilon)k/(2(1+\Lambda))$, and since all fibers have $|\cH_r|$ members, so is its average cost over $\cH_d$. This proves the two bounds displayed in \cref{thm:variants}.

For the remaining bounds, taking $\cG=\cH_d$ in the definition of $\fRTD$ gives $\fRTD(\cH_d)\ge\min_{h\in\cH_d}\fTD(h,\cH_d)$, and $\fNCTD(\cH_d)\ge\fNCTDavg(\cH_d)$, since a maximum is at least an average. Finally, $k=\Theta(d^2)$ and $1+\Lambda=\Theta(\log d)$, so all four fractional parameters are $\Omega(d^2/\log d)$.
\end{proof}

\subsection{Dense Subclasses}\label{app:dense}

Deleting concepts from a class can only decrease its recursive and non-clashing teaching dimensions. Indeed, every nonempty subclass of a subclass $\cG\subseteq\cH$ is a nonempty subclass of $\cH$, so $\RTD(\cG)\le\RTD(\cH)$ by \eqref{eq:intro-rtd}, and a non-clashing map on $\cH$ restricts to one on $\cG$, so $\NCTD(\cG)\le\NCTD(\cH)$. In this subsection we show that for $\cH_d$, deletions decrease these parameters by at most a constant factor unless they remove all but an exponentially small fraction of the concepts. \Cref{app:compression} uses this to show that compression schemes retaining $O(d)$ examples are locally unstable at all but an exponentially small fraction of the full samples (\cref{cor:local-instability}), and to bound preference-based reconstruction (\cref{thm:orders,cor:random-orders}).

The main step strengthens the count in the proof of \cref{thm:nctd}. That proof shows that the sets of a non-clashing map on $\cH_r$ are large on average. In fact, under every non-clashing map, even one defined only on a subclass, the concepts that receive small sets form an exponentially small fraction of the whole class.

\begin{lemma}\label{lem:few-small-codes}
Let $\cG\subseteq\cH_r$, and let $f\mapsto T_f$ be a non-clashing map on $\cG$. Then at most $2e^{-k/8}|\cH_r|$ members $f$ of $\cG$ satisfy $|T_f|<k/4$. The same holds for every subclass of $\cH_d$ and every non-clashing map on it, with $|\cH_d|$ in place of $|\cH_r|$.
\end{lemma}

\begin{proof}
We first consider $\cH_r$, and we apply the definitions of \cref{sec:nctd} to $\cG$ and the map $f\mapsto T_f$; thus $f\in\cH_r$ is active if $f\in\cG$ and $|T_f|\le k$. By \eqref{eq:good-levels}, if $|T_f|<k/4$, then more than $3k/4$ levels are good for $T_f$. Now fix a level $i$ and a higher home prefix. Among the concepts with this prefix, the active ones for which $i$ is good are rare on one side of $G_i$ (\cref{lem:sparse-good-side}). This side may depend on the prefix, yet a uniformly random concept typically has its home on the corresponding side at about half the levels. Hence it is unlikely that a random concept belongs to $\cG$ and receives a small set.

For each level $i$ and higher home prefix, fix a side of $G_i$ as in \cref{lem:sparse-good-side}. Among the concepts with this prefix and home at level $i$ on this \emph{chosen side}, fewer than $\varepsilon|\cX_i|/2$ are active and have $i$ as a good level for their sets. Choose a concept $f=(u_k,\ldots,u_1)$ uniformly at random from $\cH_r$ (see \eqref{eq:class-size}). The homes of $f$ are independent, and $u_i$ is uniform on the vertices of $G_i$. We define two events of small probability that together contain every member $f$ of $\cG$ with $|T_f|<k/4$.

Let $b_i$ indicate whether $u_i$ lies on the chosen side for the prefix $(u_k,\ldots,u_{i+1})$. The first event is that fewer than $k/4$ of these indicators equal one. Reveal the homes from the highest level down. Given $u_k,\ldots,u_{i+1}$, the chosen side at level $i$ is fixed, but $u_i$ is still uniform. Thus $b_i$ is a fair bit even conditional on these homes. These homes determine $b_k,\ldots,b_{i+1}$, so the bits $b_1,\ldots,b_k$ are independent. Since $\mathbb{E}\,e^{1/2-b_i}=\cosh(1/2)\le e^{1/8}$ (as $\cosh t\le e^{t^2/2}$), Markov's inequality, applied to $e^{k/2-\sum_ib_i}$, gives
\[
\Pr\Bigl\{\sum_{i=1}^kb_i<\frac k4\Bigr\}\le e^{-k/4}\,\mathbb{E}\,e^{k/2-\sum_ib_i}=e^{-k/4}\cosh(1/2)^k\le e^{-k/8}.
\]

The second event is that for some level $i$, the home $u_i$ lies on the chosen side, $f$ is active, and $i$ is good for $T_f$. Given $u_k,\ldots,u_{i+1}$, the concept $f$ is uniform among the $|\cX_i|$ concepts with this prefix. By the defining property of the chosen side, the probability at level $i$ is less than $\varepsilon/2$. A union bound over the $k$ levels gives probability less than $k\varepsilon/2$ for the second event.

Now let $f\in\cG$ with $|T_f|<k/4$. Then $f$ is active. If $f$ lies in neither event, then for at least $k/4$ levels $i$, the home $u_i$ lies on the chosen side, and none of these levels is good for $T_f$. By \eqref{eq:good-levels}, $|T_f|\ge k/4$, a contradiction. Therefore the number of such concepts $f$ is at most
\[
\Bigl(e^{-k/8}+\frac{k\varepsilon}{2}\Bigr)|\cH_r|\le2e^{-k/8}|\cH_r|,
\]
where we used $\varepsilon=2^{-3k}$ from \eqref{eq:parameters}.

For a subclass of $\cH_d$, restrict the map to the members of the subclass in one fiber, and remove from each set its examples outside $\cX$. Since two members of a fiber disagree only on $\cX$, this gives a non-clashing map on a subclass of $\cH_r$, and no set becomes larger. Thus every fiber contains at most $2e^{-k/8}|\cH_r|$ members of the subclass whose sets have fewer than $k/4$ examples. Summing over the $|\cH_d|/|\cH_r|$ fibers proves the bound with $|\cH_d|$.
\end{proof}

The bound of \cref{lem:few-small-codes} does not depend on the subclass. Hence, under every non-clashing map on a subclass that is not too small, most members receive sets of at least $k/4$ examples, which gives the following theorem.

\begin{theorem}\label{thm:dense}
There are universal constants $a,c>0$ such that, for every sufficiently large $d$ and every admissible tuple, the class $\cH_d$ built from this tuple in \cref{sec:vc-prescribe} has the following properties. Every subclass $\cG\subseteq\cH_d$ with $|\cG|\ge2^{-cd^2}|\cH_d|$ satisfies
\[
\RTD(\cG)\ge\NCTD(\cG)\ge\NCTDavg(\cG)\ge ad^2.
\]
Moreover, for every subclass $\cG\subseteq\cH_d$, all but at most $2^{-cd^2}|\cH_d|$ members $h$ of $\cG$ satisfy $\TD(h,\cG)\ge ad^2$.
\end{theorem}

The number of exceptions in the second assertion is measured against $|\cH_d|$, not against $|\cG|$. Thus the assertion says nothing about subclasses with at most $2^{-cd^2}|\cH_d|$ members, while in a larger subclass, the fraction of members $h$ with $\TD(h,\cG)<ad^2$ is at most $2^{-cd^2}|\cH_d|/|\cG|$.

\begin{proof}
Since $r>d/(2C_*)$, we have $k=r^2>d^2/(4C_*^2)$. Put $a=1/(32C_*^2)$ and $c=1/(64C_*^2)$. Then $ad^2<k/8$, and since $\log2<1$, also $2^{-cd^2}>e^{-cd^2}>e^{-k/16}$.

Let $\cG\subseteq\cH_d$ with $|\cG|\ge2^{-cd^2}|\cH_d|$, and let $h\mapsto T_h$ be a non-clashing map on $\cG$. By \cref{lem:few-small-codes}, at most $2e^{-k/8}|\cH_d|$ members $h$ of $\cG$ satisfy $|T_h|<k/4$. For sufficiently large $d$, we have $2e^{-k/8}\le e^{-k/16}/2$, so this number is less than $2^{-cd^2}|\cH_d|/2\le|\cG|/2$. Hence more than half of the members of $\cG$ satisfy $|T_h|\ge k/4$, and the average of $|T_h|$ over $\cG$ is greater than $k/8>ad^2$. As the map was arbitrary, $\NCTDavg(\cG)\ge ad^2$, and the other two inequalities hold by \eqref{eq:nctd-rtd}.

For the second assertion, let $\cG\subseteq\cH_d$ be arbitrary and assign to each $h\in\cG$ a smallest teaching set for $h$ in $\cG$. This map is non-clashing, since each teaching set distinguishes its concept from every other member of $\cG$. As $ad^2<k/4$, \cref{lem:few-small-codes} gives at most $2e^{-k/8}|\cH_d|<2^{-cd^2}|\cH_d|$ exceptions.
\end{proof}

\end{document}